\documentclass{article}
\usepackage{iclr2027_conference,times}
\usepackage{amsmath,amsfonts,bm}

\def\eqref#1{equation~\ref{#1}}
\def\1{\bm{1}}

\DeclareMathAlphabet{\mathsfit}{\encodingdefault}{\sfdefault}{m}{sl}
\SetMathAlphabet{\mathsfit}{bold}{\encodingdefault}{\sfdefault}{bx}{n}

\newcommand{\softmax}{\mathrm{softmax}}

\renewcommand{\eqref}[1]{(\ref{#1})}

\usepackage{amsmath,amssymb,amsthm,mathtools,bm}
\usepackage{graphicx}
\usepackage{booktabs,multirow,makecell,array,threeparttable}
\usepackage{algorithm}
\usepackage{algpseudocode}
\usepackage{tikz}
\usetikzlibrary{arrows.meta,positioning,fit,calc}
\usepackage{xcolor}
\usepackage{xspace}
\usepackage{microtype}
\usepackage{url}
\usepackage{hyperref}
\usepackage{enumitem}
\usepackage{placeins}
\usepackage{float}

\hypersetup{
  pdftitle={Self-Supervised Variational Diffusion with Temporal Tucker Modeling for Hyperspectral Image Restoration},
  pdfauthor={Li Pang, Suyuan Liu, Deyu Meng, Xiangyong Cao},
  pdfkeywords={Hyperspectral Image Restoration, Remote Sensing, Diffusion Model},
  colorlinks=true,citecolor=blue,linkcolor=blue,urlcolor=blue
}

\newcommand{\ind}{\mathbb{I}}
\newcommand{\ones}{\mathbf{1}}

\newcommand{\Normal}{\mathcal{N}}
\newcommand{\GammaDist}{\mathrm{Gamma}}
\newcommand{\InvGamma}{\mathrm{InvGamma}}
\DeclareMathOperator{\vecop}{vec}
\renewcommand{\softmax}{\operatorname{softmax}}

\DeclareMathOperator{\diagop}{diag}
\DeclareMathOperator{\tr}{tr}

\DeclareMathOperator{\argminop}{arg\,min}

\newtheorem{proposition}{Proposition}

\title{Self-Supervised Variational Diffusion with Temporal Tucker Modeling for Hyperspectral Image Restoration}

\author{%
  Li Pang \quad Suyuan Liu \quad Deyu Meng \quad Xiangyong Cao\\
  \normalfont Xi'an Jiaotong University, China%
}

\iclrfinalcopy

\begin{document}
\maketitle
\lhead{}

\begin{abstract}
Hyperspectral image (HSI) restoration aims to recover spatial structures and spectrally faithful signatures from measurements affected by noise, missing observations, and spatial degradation. Existing supervised methods often generalize poorly across sensors and corruption distributions, while model-based approaches rely heavily on manually designed priors with limited expressive ability.
Diffusion-based HSI restoration provides a promising alternative, but existing methods remain limited in modeling complex hyperspectral corruption and in fully exploiting the regularization imposed by diffusion sampling and HSI-specific priors. To address these limitations, we propose VITTA, a self-supervised \underline{v}ariational d\underline{i}ffusion framework with \underline{t}emporal \underline{T}ucker modeling for HSI restor\underline{a}tion. Specifically, VITTA couples a likelihood step and a prior step within the reverse diffusion process. In the likelihood step, a two-factor probabilistic model characterizes complex HSI corruption, and the inferred non-Gaussian uncertainty is projected into Gaussian observation channels to provide reliability-aware measurement conditioning. Complementarily, the prior step employs a Temporal Tucker Prior Module to estimate the clean endpoint under joint spatial, spectral, and reverse-step regularization. The resulting likelihood and prior information are then integrated through reliability-guided conditional diffusion sampling to progressively restore the HSI. Theoretically, we establish moment-preserving approximation guarantees and recursive error bounds, verifying the feasibility of the proposed progressive recovery process. Extensive experiments demonstrate that our proposed method outperforms state-of-the-art methods on various tasks including HSI denoising, band completion and pansharpening.
Code is available at \url{https://github.com/LiPang/VITTA}.
\end{abstract}

\section{Introduction}
Hyperspectral imaging records a scene over tens or hundreds of contiguous spectral bands, providing material-discriminative information that is unavailable to conventional RGB imagery \citep{BioucasDias2013,BioucasDias2012}. This capability is central to remote sensing, environmental monitoring, precision agriculture, mineral exploration, and target analysis \citep{Govender2007,Dale2013Agriculture, BioucasDias2013}. However, due to the inherent trade-off between acquisition efficiency and imaging quality, as well as hardware limitations and atmospheric interference, acquired HSIs often exhibit degraded quality, including noise contamination and limited spatial resolution \citep{Xiong2019LRTFL0,Sidorov2019DHP,Yokoya2017Fusion}. Hyperspectral restoration is therefore an essential step for preserving both spatial structures and spectral signatures \citep{Wang2018LRTDTV}. Related spectral reconstruction methods also exploit cross-channel clues and metamerism-aware learning to improve spectral fidelity \citep{Yang2024Combinatorial,Yang2025Metameric}.

\begin{figure*}[t]
    \centering
    \includegraphics[width=\textwidth]{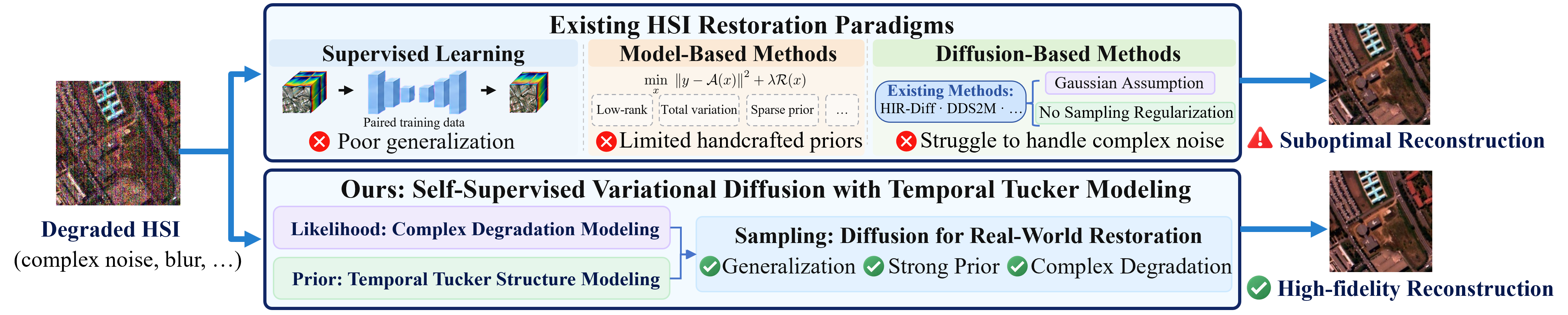}
    \caption{Comparison between existing HSI restoration paradigms and our proposed approach.}
    \label{fig:overview}
\end{figure*}

Existing restoration paradigms exhibit distinct limitations. Supervised convolutional and transformer models can learn expressive degradation-to-clean mappings \citep{Yu2023DSTrans,Yu2025VolFormer}. However, their performance depends heavily on whether the training corpus adequately covers the scene statistics and degradation distributions encountered at test time, which limits cross-sensor and cross-corruption generalization \citep{Miao2023DDS2M,Li2023SST,Li2023SERT}. By contrast, model-based and self-supervised methods reduce the dependence on paired training data, but their performance is still strongly shaped by hand-crafted or architecture-induced priors, such as low-rankness, total variation, and deep image priors \citep{Zhang2014LRMR,Wang2018LRTDTV,Peng2020E3DTV,Luo2022HLRTF,Ulyanov2018DIP}.
Although these priors are interpretable, they can be insufficiently expressive for complex HSI structures, leading to oversmoothing or artifacts \citep{Ulyanov2018DIP,Miao2022DSSDP}.

Recently, diffusion models have emerged as a promising alternative for image restoration, owing to the strong image priors encoded in their iterative denoising process \citep{Ho2020,Song2021DDIM,Song2021SDE}. HSI-specific latent diffusion has also been explored within rectangle Transformer architectures \citep{Li2025LatentDiffusion}.
Methods such as SNIPS, DDRM, and DDNM \citep{Kawar2021SNIPS,Kawar2022DDRM,Wang2022DDNM} enable diffusion priors to be conditioned on inverse-problem measurements at inference time without task-specific retraining. More recent studies extend diffusion-based restoration to general or complex observation models through likelihood guidance, variational inference, or learned noise distributions \citep{Chung2023DPS,Tang2024DPG,Cheng2023ScoreDVI,Cheng2024DiffusionVI,Legin2023SLIC,Stevens2025StructuredNoise}. \textit{Nevertheless, directly applying these approaches to HSI restoration remains challenging for three reasons. First, existing models often rely on oversimplified likelihood assumptions, such as Gaussian or Poisson distributions, which fail to characterize the complex corruptions encountered in HSIs. Secondly, learned noise models require representative noise samples or additional training distributions, which are difficult to obtain in hyperspectral imaging, where noise characteristics vary significantly across sensors and scenes, and matched training data are often scarce \citep{Zhang2014LRMR,Xiong2019LRTFL0,Tan2025GNRSR}.
Finally, general diffusion inverse solvers rely on pretrained conventional-image priors with fixed low-dimensional channel representations. However, HSIs exhibit sensor-dependent spatial and spectral dimensions, with substantially more spectral channels than natural images, making pretrained generative priors difficult to apply directly. While recent studies attempt to adapt diffusion models to HSI restoration \citep{Pang2024HIRDiff,Miao2023DDS2M}, they are still limited to Gaussian noise assumptions and cannot be adapted to complex noise easily.
}

To alleviate these issues, we propose a self-supervised variational diffusion framework namely VITTA for HSI restoration with complex degradations. The core idea is to make diffusion restoration applicable to complex HSI corruption through probabilistic noise modeling and Gaussian projection, while providing a stronger scene prior through joint spatial–spectral–temporal regularization. Specifically, we introduce a two-factor variational model to characterize band-dependent dense noise and sparse heavy-tailed corruption. The inferred non-Gaussian uncertainty is then projected into Gaussian observation channels, enabling conditional diffusion sampling under complex noise. Meanwhile, we develop a Temporal Tucker Prior Module to exploit spatial, spectral, and reverse-step dependencies for clean-endpoint estimation. The resulting observation statistics and structural prior are integrated into the reverse transition for progressive restoration along the entire reverse trajectory. Theoretically, we show that Gaussian projection preserves key restoration statistics with residual errors further attenuated by diffusion, while recursive endpoint-error analysis characterizes the stability of progressive HSI recovery. The framework comparison is shown in Figure~\ref{fig:overview}.

The main contributions are summarized as follows:
\begin{itemize}
    \item We propose VITTA, a self-supervised variational diffusion framework that bridges complex degradations with diffusion sampling, achieving state-of-the-art performance across multiple HSI restoration tasks. Theoretically, we derive recursive endpoint error bounds that formally verify the stability and progressive convergence of our recovery dynamics.

    \item We develop a variational likelihood and Gaussian projection scheme to enable principled diffusion conditioning under complex HSI noise. Additionally, we prove that this projection preserves the quadratic restoration risk while diffusion contracts higher-order discrepancies, thereby providing theoretical support for reliable recovery.

    \item We develop a Temporal Tucker Prior Module (TTPM) that jointly models scene structure and reverse-step evolution, providing trajectory-aware regularization for clean-endpoint estimation throughout the reverse process.

\end{itemize}

\section{Background}
\label{sec:background}

Let $X_0\in[0,1]^{N_h\times N_w\times B}$ be the unknown hyperspectral image (HSI), $x_0=\vecop(X_0)\in\mathbb R^n$, and $n=N_hN_wB$. We consider a single degraded observation
\begin{equation}
 y=Hx_0+z,\qquad H\in\mathbb R^{m\times n},
 \label{eq:unified-degradation}
\end{equation}
where the known operator $H$ describes the structural degradation and $z$ denotes additive measurement corruption. The goal is to recover $x_0$ from $y$.

DDS2M~\citep{Miao2023DDS2M} addresses such inverse problems through measurement-conditioned diffusion sampling. Let $u_0=2x_0-\ones_n$ denote the clean image rescaled to the diffusion domain. Starting from $u_0$, each forward diffusion step applies a Gaussian perturbation
\begin{equation}
 q(u_t\mid u_{t-1})
 =\Normal\!\left(\sqrt{1-\beta_t}\,u_{t-1},\beta_t I_n\right),
 \qquad 0<\beta_t<1,
 \label{eq:forward-step}
\end{equation}
which yields the closed-form marginal
\begin{equation}
 q^{\mathrm{fwd}}(u_t\mid u_0)
 =\Normal\!\left(
 \sqrt{\bar\alpha_t}\,u_0,(1-\bar\alpha_t)I_n
 \right),
 \qquad
 \bar\alpha_t=\prod_{s=1}^{t}(1-\beta_s).
 \label{eq:forward}
\end{equation}
Restoration is then formulated as a conditional reverse process. For a fixed observation model, let $q(u_{1:T}\mid u_0,y,H)$ denote an ideal reference path with initial law $q_T$ and reverse kernels
$q_t=q(u_{t-1}\mid u_t,u_0,y,H)$ for $t=2,\ldots,T$. The corresponding implementable process, parameterized by $\Theta$, consists of an initial distribution $p_T$ and transition kernels $p_{\Theta,t}$. If the clean endpoint $u_0$ were available, a natural objective would be to maximize the conditional log-likelihood $\log p_\Theta(u_0\mid y,H)$, thereby encouraging the reverse process to assign high probability to the desired clean reconstruction. However, marginalizing the latent intermediate states is intractable. Introducing $q$ as an auxiliary distribution and applying Jensen's inequality gives
\begin{equation}
\begin{split}
 \log p_\Theta(u_0\mid y,H)\geq\,
 &\mathbb E_q\log p_{\Theta,0}(u_0\mid u_1,y,H)\\
 &-D_{\mathrm{KL}}(q_T\Vert p_T)
 -\sum_{t=2}^{T}\mathbb E_q
 D_{\mathrm{KL}}(q_t\Vert p_{\Theta,t}).
\end{split}
\label{eq:conditional-elbo}
\end{equation}
With $q$ and $p_T$ fixed, the initial KL term is constant with respect to $\Theta$. The reconstruction term encourages recovery of the clean endpoint $u_0$, while the transition KL terms encourage $p_{\Theta,t}$ to approximate the ideal reverse kernels $q_t$. Since these kernels depend on the unknown $u_0$, DDS2M, inspired by deep image prior \citep{Ulyanov2018DIP} and self-supervised learning, constructs $p_{\Theta,t}$ within the same Gaussian transition family as $q_t$ but replaces $u_0$ with its timestep-dependent estimate $\widehat u_t(\Theta)$. Accordingly, motivated by the Gaussian transition KL, we use the following observable timestep-wise endpoint-fitting objective:
\begin{equation}
 \mathcal L_{\mathrm{diff},t}(\Theta)
 =
 \frac{
 \left\|u_t-\sqrt{\bar\alpha_t}\widehat u_t(\Theta)\right\|^2
 }
 {n(1-\bar\alpha_t)}.
 \label{eq:diff-loss}
\end{equation}

After fitting $\widehat u_t$ with this observable surrogate at timestep $t$, it is substituted into $p_{\Theta,t}$, which is combined with the observation model to sample $u_{t-1}$. The sampled state then serves as the input for endpoint estimation at the next reverse step. DDS2M thus alternates between scene-specific endpoint estimation and measurement-conditioned reverse sampling, progressively evolving from a noisy diffusion state toward the final clean reconstruction. Appendix~\ref{app:diffusion-elbo} provides the complete conditional-path factorization. However, this framework remains limited in handling complex real-world HSI observations, as its simplified Gaussian assumption cannot adequately characterize heterogeneous noise patterns. While DDS2M exploits spatial-spectral structure through untrained networks, it does not explicitly regularize the temporal evolution of endpoint representations across reverse diffusion steps, which motivates our Temporal Tucker Prior Module.

\begin{figure*}[t]
\centering
\includegraphics[width=\textwidth]{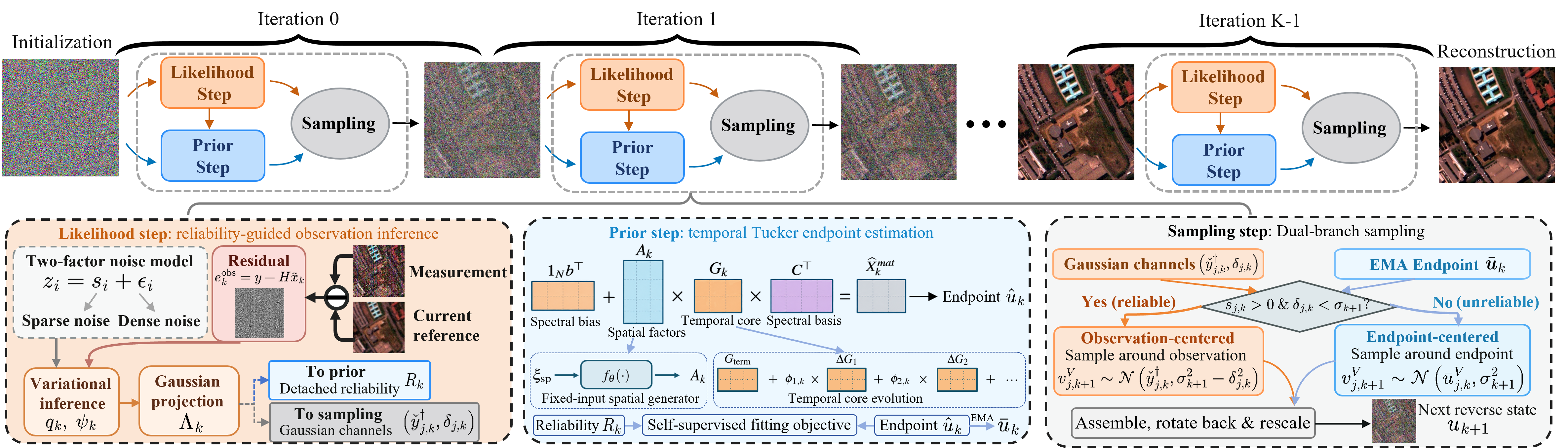}
\caption{Overview of the proposed framework. The likelihood step infers complex corruption and Gaussian observation statistics with associated reliability, while the prior step estimates the clean endpoint  using the temporal Tucker model. These two sources of information are then integrated through reliability-guided conditional sampling to generate the next reverse state.}
\label{fig:framework}
\end{figure*}

\section{Method}
\label{sec:method}

\subsection{Overall Framework}
\label{sec:overall-framework}
To address limitations of existing approaches, we propose a self-supervised variational diffusion framework for HSI restoration under complex degradations. The proposed framework comprises three coordinated stages, referred to as the likelihood, prior, and sampling steps. At each reverse timestep $t$, the \emph{likelihood step} infers the statistics of complex corruption from the current residual and projects them into a Gaussian representation compatible with diffusion conditioning. In parallel, the \emph{prior step} employs a temporal Tucker prior to estimate the clean endpoint $\widehat u_t$ from the current diffusion state $u_t$ by exploiting the spatial, spectral, and reverse-time structure of the HSI. The \emph{sampling step} then combines the projected observation information and the estimated endpoint to construct the conditional transition from $u_t$ to $u_{t-1}$. Repeating these three steps along the reverse trajectory progressively refines both the observation characterization and the underlying clean-scene estimate. An overview of the proposed framework is shown in Figure~\ref{fig:framework}. The complete algorithmic flow is provided in Appendix~\ref{app:algorithm}. The following subsections describe each component in detail.

\subsection{Likelihood Step: Variational Corruption Modeling}
\label{sec:likelihood}
\label{sec:noise-inference}
\label{sec:projection}

\paragraph{Corruption inference.}
To model the complex corruption in HSI observations beyond the conventional Gaussian assumption, we decompose the observation residual into band-dependent dense noise and sparse heavy-tailed corruption. Specifically, the noise of acquired measurement $i$ is modeled as
\begin{equation}
 z_i=s_i+\epsilon_i,\qquad
 \epsilon_i\mid\tau_{b(i)}
 \sim\Normal(0,\tau_{b(i)}^{-1}),\qquad
 c_i\sim\operatorname{Categorical}(\pi_n,\pi_s).
 \label{eq:two-factor}
\end{equation}
Here $b(i)$ denotes the spectral band, $\tau_b$ is the corresponding dense-noise precision, and $c_i$ indicates whether the measurement belongs to the ordinary or sparse state. In the ordinary state, $s_i=0$. In contrast, the sparse state is modeled as
\begin{equation}
 \omega_i\sim\GammaDist(\nu/2,\nu/2),\qquad
 s_i\mid\omega_i,c_i=s
 \sim\Normal(0,v_{b(i)}/\omega_i).
 \label{eq:sparse-noise}
\end{equation}
This scale-mixture construction yields a Student-$t$ distribution for the sparse amplitude~\citep{AndrewsMallows1974}, where $v_b>0$ controls its scale. We use shape--rate Gamma distributions with $\nu>1$. Let $\widetilde x_t$ be the detached radiometric reference, let $e_{i,t}^{\mathrm{obs}}=y_i-h_i^\top\widetilde x_t$, and define $\psi=\{\pi,\tau_{1:B},v_{1:B}\}$. The inference target is the latent posterior $p_\psi(\zeta\mid y,H\widetilde x_t)$, where $\zeta$ collects the state variables together with the active sparse amplitudes and scales. For fixed $\psi$, the mean-field inference objective is
\begin{equation}
 \min_{q\in\mathcal Q}
 D_{\mathrm{KL}}\!\left(
 q(\zeta)\Vert p_\psi(\zeta\mid y,H\widetilde x_t)
 \right).
 \label{eq:latent-original-objective}
\end{equation}
Using the mean-field factors
$q(c_i=s)=r_{is}$,
$q(s_i\mid c_i=s)=\Normal(m_i,V_i)$, and
$q(\omega_i\mid c_i=s)=\GammaDist(a_\omega,b_{\omega i})$,
coordinate optimization of Eq.~\eqref{eq:latent-original-objective} yields
\begin{equation} \begin{gathered} V_i=(\tau_b+\bar\omega_i/v_b)^{-1},\qquad m_i=V_i\tau_b e_{i,t}^{\mathrm{obs}},\\ a_\omega=(\nu+1)/2,\qquad b_{\omega i}=\tfrac12\{\nu+(m_i^2+V_i)/v_b\},\\ r_{ij}=\softmax_j(\log\pi_j+A_{ij}),\qquad \bar\omega_i=a_\omega/b_{\omega i}. \end{gathered} \label{eq:local-updates} \end{equation}
Here $b=b(i)$, and $A_{ij}$ denotes the state evidence. Iterating these updates yields the variational corruption distribution $q_t^{\mathrm{obs}}$, which characterizes the sparse-state probability and noise-scale statistics required by the subsequent Gaussian projection. The derivation and conjugate nuisance-parameter updates are provided in Appendix~\ref{app:vem}.

\paragraph{Gaussian projection.}
To adapt the non-Gaussian observation residual for Gaussian-formulated conditional diffusion, we project its inferred distribution onto a Gaussian distribution. At reverse timestep $t$, for acquired measurement $i$, averaging the zero-centered conditional noise model over the inferred corruption state and scale defines the auxiliary residual density
\begin{equation}
 f_{i,t}^q(e)
 =
 (1-r_{is})\Normal(e\mid 0,s_{n,i})
 +
 r_{is}\mathbb E_{q_i(\omega\mid c_i=s)}
 \Normal(e\mid 0,s_i(\omega)),
 \label{eq:residual-reference}
\end{equation}
where
\[
 s_{n,i}=\tau_{b(i)}^{-1},\qquad
 s_i(\omega)=s_{n,i}+v_{b(i)}/\omega.
\]
Thus, $f_{i,t}^q$ summarizes the residual noise distribution implied by the variational inference at the current reverse timestep. We obtain its Gaussian representation by minimizing the forward KL divergence
\begin{equation}
 (\mu_{i,t}^{\mathrm G},S_{i,t}^{\mathrm G})
 =
 \argminop_{\mu\in\mathbb R,\ S>0}
 D_{\mathrm{KL}}\!\left(
 f_{i,t}^q\Vert\Normal(\mu,S)
 \right).
 \label{eq:projection-objective}
\end{equation}
Under the Gaussian projection in Eq.~\eqref{eq:projection-objective}, the forward-KL optimum is the moment-matched Gaussian. Since $f_{i,t}^q$ is zero centered, the optimal projected mean, variance, and precision are
\begin{equation}
 \mu_{i,t}^{\mathrm G}=0,\qquad
 S_{i,t}^{\mathrm G}
 =
 \tau_{b(i)}^{-1}
 +r_{is}v_{b(i)}\mathbb E_q[\omega_i^{-1}],
 \qquad
 \Lambda_{i,t}=(S_{i,t}^{\mathrm G})^{-1}.
 \label{eq:information}
\end{equation}

Incorporating the degradation operator $H$, we normalize the measurement as
$y^u=2y-H\ones_n=Hu_0+2z$ and define
\begin{equation}
 \mathsf W_t=\diagop(\Lambda_t)/4,\qquad
 \mathsf W_t^{1/2}H=U_t\Sigma_tV_t^\top,\qquad
 \check y_t=U_t^\top\mathsf W_t^{1/2}y^u.
 \label{eq:weighted-svd}
\end{equation}
For each positive singular value $s_{j,t}$, this yields the independent Gaussian observation channel
\[
 \check y_{j,t}^{\dagger}
 =u_{0,j}^V+\delta_{j,t}\epsilon_j,
 \qquad
 \check y_{j,t}^{\dagger}=\check y_{j,t}/s_{j,t},
 \qquad
 \delta_{j,t}=s_{j,t}^{-1},
\]
where $\epsilon_j\sim\Normal(0,1)$. Thus, the likelihood step converts the inferred complex corruption into Gaussian observation channels directly usable by the conditional sampler. While higher-order distributional shape is not retained, its effect is limited within the proposed diffusion framework and the projection does more than select a Gaussian approximation, as will be detailed in Section~\ref{sec:path-recovery}.

\subsection{Prior Step: Temporal Tucker Endpoint Modeling}
\label{sec:tucker}

The prior step estimates the clean endpoint required by conditional reverse diffusion, particularly in directions that are insufficiently constrained by the observation. To regularize this estimation in the self-supervised setting, we introduce the Temporal Tucker Prior Module (TTPM), which exploits both the spatial--spectral structure of HSIs and the dependence among endpoint estimates across reverse diffusion steps. Let $N=N_hN_w$, and let $\mathcal V$ reshape an HSI into an $N\times B$ matrix. At reverse timestep $t$, the estimated clean HSI is represented as
\begin{equation}
 \widehat X_t^{\mathrm{mat}}
 =
 \ones_N\bm b^\top+A_tG_tC^\top,\qquad
 \widehat u_t
 =
 2\vecop\!\left(
 \mathcal V^{-1}(\widehat X_t^{\mathrm{mat}})
 \right)-\ones_n.
 \label{eq:reconstruction}
\end{equation}
Here $A_t\in\mathbb R^{N\times R_s}$ represents spatial patterns, $C\in\mathbb R^{B\times R_\lambda}$ provides shared spectral coordinates, $G_t\in\mathbb R^{R_s\times R_\lambda}$ couples the spatial and spectral factors, and $\bm b\in\mathbb R^B$ is a spectral bias. To further impose an implicit spatial prior, the columns of $A_t$ are generated from fixed random inputs as
\begin{equation}
 A_t=
 [\vecop(f_{\theta_1}(\xi_{\mathrm{sp}})),\ldots,
  \vecop(f_{\theta_{R_s}}(\xi_{\mathrm{sp}}))],
 \label{eq:spatial-factor}
\end{equation}
where $\xi_{\mathrm{sp}}$ is sampled once and kept fixed throughout restoration. The generator parameters, $C$, and $\bm b$ are jointly optimized across reverse timesteps, providing a scene-specific deep image prior~\citep{Ulyanov2018DIP,Miao2023DDS2M}. Since all reverse timesteps estimate the same underlying scene at different diffusion noise levels, we constrain the Tucker cores to evolve along a shared low-dimensional cosine trajectory. For $t=T,\ldots,1$ and $1\leq R_{\mathrm{temp}}\leq T$, we define
\begin{equation}
\begin{gathered}
T_{t\ell}
=
\sqrt2\cos\!\left(
\frac{(T-t+1/2)\ell\pi}{T}
\right),\qquad
\phi_{\ell,t}=T_{t\ell}-T_{1,\ell},\\
G_t
=
G_{\mathrm{term}}
+
\sum_{\ell=1}^{R_{\mathrm{temp}}-1}
\phi_{\ell,t}\Delta G_\ell .
\end{gathered}
\label{eq:temporal-core}
\end{equation}
This parameterization allows timestep-dependent adaptation while encouraging smooth evolution along the reverse trajectory, with the final stage anchored at $G_1=G_{\mathrm{term}}$.

With the inferred observation statistics fixed, TTPM estimates the clean endpoint by minimizing
\begin{equation}
\mathcal J_t=
\mathcal L_{\mathrm{diff},t}
+\lambda_{\mathrm{spec}}\mathcal L_{\mathrm{spec}}
+\lambda_{\mathrm{rel},t}\mathcal L_{\mathrm{rel},t}
+\lambda_{\mathrm{traj}}\mathcal L_{\mathrm{traj}}
+\mathcal L_{\mathrm{phys},t}.
\label{eq:scene-objective}
\end{equation}
The auxiliary terms constrain spectral smoothness, reliability-aware fitting, temporal core variation, and physical consistency, respectively. Their definitions and optimization details are provided in Appendix~\ref{app:tucker-details}. The resulting endpoint estimate is then passed to the sampling step.

\subsection{Sampling Step: Reliability-Guided Conditional Diffusion}
\label{sec:conditioning}

The sampling step combines the Gaussian observation channels from Section~\ref{sec:likelihood} with the clean-endpoint estimate from Section~\ref{sec:tucker}. Following the measurement-conditioned sampling of DDRM~\citep{Kawar2022DDRM} and DDS2M~\citep{Miao2023DDS2M}, we construct the reverse transition in the singular-vector space of the observation model. In contrast to the predefined, globally shared Gaussian noise level used in DDRM and DDS2M, our transition uses the channel-wise uncertainty inferred from complex corruption to determine whether each direction should rely on the observation or the estimated endpoint.

Let $\sigma_t^2=(1-\bar\alpha_t)/\bar\alpha_t$ denote the diffusion variance on the clean-image scale, let $\bar{u}_t$ denote the running average of the fitted endpoints $\hat{u}_t$, and let
$\overline u_t^V=V_t^\top\overline u_t$.
For each singular direction, the next reverse state is sampled as
\begin{equation}
 \frac{(V_t^\top u_{t-1})_j}
 {\sqrt{\bar\alpha_{t-1}}}
 =
 \begin{cases}
 \check y_{j,t}^{\dagger}
 +\sqrt{\sigma_{t-1}^2-\delta_{j,t}^2}\,\xi_{j,t},
 &s_{j,t}>0,\ \delta_{j,t}<\sigma_{t-1},\\
 \overline u_{j,t}^{V}
 +\sigma_{t-1}\xi_{j,t},
 &\text{otherwise},
 \end{cases}
 \qquad
 \xi_t\sim\Normal(0,I_n).
 \label{eq:reliability-transition}
\end{equation}
Reliable observation channels are centered at the projected measurements, whereas unreliable or unobserved directions rely on the TTPM endpoint estimate. The variance assigned to the two branches follows from matching the target diffusion distribution, as formalized below.

\begin{proposition}[KL-optimal variance completion]
\label{prop:variance-completion}
Let $Y=u+\delta Z$ with $Z\sim\Normal(0,1)$ be a Gaussian observation channel, and let $\xi\sim\Normal(0,1)$ be independent. For
$T=Y+\sqrt{c}\,\xi$, $c\geq0$, and a target scale $\sigma>0$,
\begin{equation}
 \argminop_{c\geq0}
 D_{\mathrm{KL}}\!\left(
 \Normal(u,\delta^2+c)
 \Vert
 \Normal(u,\sigma^2)
 \right)
 =
 (\sigma^2-\delta^2)_+ .
 \label{eq:variance-kl}
\end{equation}
Moreover, for a fixed endpoint mean $m$, the variance minimizing
$D_{\mathrm{KL}}(\Normal(m,c)\Vert\Normal(u,\sigma^2))$
over $c>0$ is $c=\sigma^2$.
\end{proposition}

Proposition~\ref{prop:variance-completion} directly justifies the two branches in Eq.~\eqref{eq:reliability-transition}. When $\delta_{j,t}<\sigma_{t-1}$, the observation channel already contains variance $\delta_{j,t}^2$, and adding
$\sigma_{t-1}^2-\delta_{j,t}^2$
exactly matches the target diffusion variance and achieves zero KL mismatch. When $\delta_{j,t}>\sigma_{t-1}$, this mismatch cannot be corrected by adding nonnegative Gaussian noise, motivating the endpoint-centered branch with target variance $\sigma_{t-1}^2$. Unobserved directions follow the same branch since no measurement channel is available. The proof is provided in Appendix~\ref{app:bridge-proof}. The sampled coordinates are finally rotated back and rescaled to obtain $u_{t-1}$.

\subsection{Analysis: Approximation and Restoration Guarantees}
\label{sec:path-recovery}
\paragraph{Gaussian-projection approximation.}
We characterize the influence of Gaussian projection through moment preservation, bounded higher-order discrepancy, and diffusion-induced attenuation.

At a fixed inference snapshot, Eq.~\eqref{eq:projection-objective} gives the moment-matched Gaussian
$G_t^q=\prod_i\Normal(0,S_{i,t}^{\mathrm G})$
for the inferred residual distribution
$F_t^q=\prod_i f_{i,t}^q$.
The following result establishes that the second-order information relevant to Gaussian conditional sampling is preserved exactly.

\begin{proposition}[Second-order invariance under Gaussian projection]
\label{prop:second-order-invariance}
Assume finite positive scales and $\nu>1$. Let
$E\sim F_t^q$, $E_{\mathrm G}\sim G_t^q$, and let $\xi$ be independent standard Gaussian noise. For any fixed affine transition
$\mathcal A(e,\xi)=a+Le+C\xi$,
$\mathcal A(E,\xi)$ and $\mathcal A(E_{\mathrm G},\xi)$ have identical means and covariances. Moreover, for any fixed target $u$,
\begin{equation}
\mathbb E\|\mathcal A(E,\xi)-u\|^2
=
\mathbb E\|\mathcal A(E_{\mathrm G},\xi)-u\|^2.
\label{eq:second-order-invariance}
\end{equation}
\end{proposition}
With the inferred statistics and channel construction fixed, the conditional transition is affine in the observation residual with additive Gaussian innovation. Proposition~\ref{prop:second-order-invariance} therefore implies that replacing the non-Gaussian residual by its projection does not alter the transition mean, covariance, or quadratic restoration risk, which are the dominant quantities governing the conditional transition. In addition, the discarded higher-order information can also be quantified explicitly and admits a stagewise upper bound, as summarized below.

\begin{proposition}[Bounded projection discrepancy]
\label{prop:projection-bound}
Let
$\varepsilon_{i,t}:=
D_{\mathrm{KL}}\!\left(f_{i,t}^q\Vert\Normal(0,S_{i,t}^{\mathrm G})\right)$.
Then
\begin{equation}
0\leq\varepsilon_{i,t}\leq
\mathcal B_{i,t}:=
\tfrac12\!\left[
\log S_{i,t}^{\mathrm G}
-(1-r_{is})\log s_{n,i}
-r_{is}\mathbb E_q\log s_i(\omega)
\right],
\quad
D_{\mathrm{KL}}(F_t^q\Vert G_t^q)
\leq\sum_i\mathcal B_{i,t}.
\label{eq:projection-error-bound}
\end{equation}
\end{proposition}

Finally, the remaining discrepancy is further reduced once the projected observation enters the diffusion transition.

\begin{proposition}[Diffusion attenuation of projection discrepancy]
\label{prop:shape-attenuation}
Let $E$ be a centered scalar residual with
$\operatorname{Var}(E)=\delta^2<\sigma^2$ and
\[
\varepsilon_{\mathrm{in}}
=
D_{\mathrm{KL}}\!\left(
\mathcal L(E)\Vert\Normal(0,\delta^2)
\right).
\]
For independent $\xi\sim\Normal(0,1)$,
\begin{equation}
\varepsilon_{\mathrm{out}}
:=
D_{\mathrm{KL}}\!\left(
\mathcal L\!\left(
u+E+\sqrt{\sigma^2-\delta^2}\,\xi
\right)
\Vert
\Normal(u,\sigma^2)
\right)
\leq
\frac{\delta^2}{\sigma^2}\varepsilon_{\mathrm{in}}.
\label{eq:shape-attenuation}
\end{equation}
\end{proposition}

Since $\delta^2/\sigma^2<1$, Proposition~\ref{prop:shape-attenuation} shows that variance-completing Gaussian noise contracts the residual shape discrepancy in every observation-centered channel. This attenuation is generally stronger at early reverse timesteps, where the target diffusion variance is relatively large. As the reverse trajectory approaches the clean endpoint, $\sigma_{t-1}$ decreases and the condition
$\delta_{j,t}<\sigma_{t-1}$
becomes increasingly restrictive, so only sufficiently reliable channels continue to inject the projected observation directly. Together, these results show that Gaussian projection has limited influence on restoration because the second-order information governing conditional sampling is preserved exactly, the remaining higher-order discrepancy is bounded, and the diffusion transition further attenuates this discrepancy. The corresponding proofs and details are provided in Appendices~\ref{app:information-proof}, \ref{app:bridge-proof}, \ref{app:fitting-proof}, and~\ref{app:recovery}.

\paragraph{Restoration mechanism.}
We next examine how the reverse transition generates the fitting signal for clean-endpoint estimation at the subsequent timestep. Let
$\mathcal A_t=\{j:s_{j,t}>0,\delta_{j,t}<\sigma_{t-1}\}$
denote the observation-centered directions,
$F=\widehat u_{t-1}(\Theta)$,
$F^V=V_t^\top F$, and
$\mathcal P_{t-1}=\mathcal J_{t-1}-\mathcal L_{\mathrm{diff},t-1}$.

\begin{proposition}[Sampled fitting-objective decomposition]
\label{prop:fitting-decomposition}
Up to a positive scaling that preserves the minimizer, the expected fitting objective induced by Eq.~\eqref{eq:reliability-transition} satisfies
\begin{equation}
\begin{aligned}
&\mathbb E_{\xi_t}\!\left[
\tfrac12\left\|F-\frac{u_{t-1}}{\sqrt{\bar\alpha_{t-1}}}\right\|^2
+\lambda_{t-1}^{\mathrm{fit}}\mathcal P_{t-1}(\Theta)
\right]
=
\underbrace{\tfrac12\sum_{j\in\mathcal A_t}
\left(F_j^V-\check y_{j,t}^{\dagger}\right)^2}_{\text{measurement consistency}}
+
\underbrace{\tfrac12\sum_{j\notin\mathcal A_t}
\left(F_j^V-\overline u_{j,t}^{V}\right)^2}_{\text{endpoint continuity}}
\\
&\qquad+
\underbrace{\lambda_{t-1}^{\mathrm{fit}}\mathcal P_{t-1}(\Theta)}
_{\text{structural and physical regularization}}
+
\underbrace{
\tfrac12\sum_{j\in\mathcal A_t}\left(\sigma_{t-1}^2-\delta_{j,t}^2\right)
+\tfrac12\sum_{j\notin\mathcal A_t}\sigma_{t-1}^2
}_{\text{sampling variance}},
\end{aligned}
\label{eq:observable-objective}
\end{equation}
where $\lambda_{t-1}^{\mathrm{fit}}=n\sigma_{t-1}^2/2$.
\end{proposition}

Proposition~\ref{prop:fitting-decomposition} shows that reliable directions are corrected by the observations, while unreliable or unobserved directions inherit the preceding endpoint and are further regularized by TTPM.
Under the observation--regularization complementarity and finite-fitting conditions, the endpoint error further satisfies
\begin{equation}
\mathcal E_{t-1}
\leq
\rho_t\mathcal E_t+\eta_t,
\qquad
0\leq\rho_t<1,
\label{eq:endpoint-error-recurrence}
\end{equation}
where
$\mathcal E_t=(\mathbb E\|\overline u_t-u_0\|^2)^{1/2}$
and $\eta_t$ collects the accumulated perturbation terms. Thus, repeated sampling and fitting suppress inherited endpoint errors while keeping newly introduced errors explicit. The corresponding derivations and finite-horizon bound are provided in Appendices~\ref{app:fitting-proof} and~\ref{app:recovery}.

\section{Experiments}
\label{sec:experiments}

\begingroup
\setlength{\floatsep}{6pt plus 1pt minus 1pt}
\setlength{\textfloatsep}{8pt plus 1pt minus 1pt}
\setlength{\intextsep}{4pt plus 1pt minus 1pt}
\setlength{\parskip}{2pt}
\setlength{\abovecaptionskip}{2pt}
\setlength{\belowcaptionskip}{1pt}

\subsection{Experimental Setup}
We evaluate complex-noise denoising, missing-band completion, and noisy pansharpening on Chikusei, Pavia University, and Houston 2018~\citep{Yokoya2016Chikusei,Huang2009Pavia,Xu2019Houston} using PSNR, SSIM, and SAM~\citep{Wang2004SSIM,Kruse1993SAM}. Preprocessing, degradations, and optimization settings are detailed in Appendices~\ref{app:protocol} and~\ref{app:implementation}.

\subsection{Main Results}
Tables~\ref{tab:denoising}--\ref{tab:pansharpening} show that VITTA achieves consistently strong performance across all three restoration tasks, validating the effectiveness of the proposed unified framework for diverse HSI degradations. Figures~\ref{fig:qualitative-results}--\ref{fig:noref-real-denoise} illustrate restoration on synthetic and real data, which demonstrates that VITTA preserves spatial structures and spectral details while effectively suppressing complex degradations. These consistent improvements can be attributed to the coordinated interaction between reliability-aware corruption modeling and Temporal Tucker-regularized diffusion sampling, which enables VITTA to adapt to complex degradations while preserving image fidelity. More results such as spectra visualization and complexity comparison are provided in Appendix~\ref{app:additional_results}.

\begin{table}[H]
\centering
\small
\setlength{\tabcolsep}{1.5pt}
\renewcommand{\arraystretch}{0.88}
\setlength{\aboverulesep}{1.0pt}
\setlength{\belowrulesep}{1.5pt}
\caption{Quantitative comparison for complex-noise HSI denoising.}
\label{tab:denoising}
\resizebox{.8\textwidth}{!}{%
\begin{tabular*}{\textwidth}{@{\extracolsep{\fill}}l*{9}{r}@{}}
\toprule
& \multicolumn{3}{c}{Chikusei} & \multicolumn{3}{c}{Pavia University} & \multicolumn{3}{c}{Houston 2018} \\
\cmidrule(lr){2-4}\cmidrule(lr){5-7}\cmidrule(lr){8-10}
Method & PSNR $\uparrow$ & SSIM $\uparrow$ & SAM $\downarrow$
& PSNR $\uparrow$ & SSIM $\uparrow$ & SAM $\downarrow$
& PSNR $\uparrow$ & SSIM $\uparrow$ & SAM $\downarrow$ \\
\midrule
\multicolumn{10}{l}{\textit{Supervised methods}} \\
SST \citeyearpar{Li2023SST}
& 29.288 & 0.8655 & 0.1533
& 28.906 & \underline{0.8631} & 0.2111
& 29.501 & 0.8156 & 0.2652 \\
SERT \citeyearpar{Li2023SERT}
& 29.537 & 0.8642 & 0.1485
& 28.934 & 0.8581 & 0.2077
& 29.730 & 0.8278 & 0.2544 \\
MP-HSIR \citeyearpar{Wu2025MPHSIR}
& 29.493 & 0.8405 & 0.1358
& 29.127 & 0.8537 & 0.1595
& 30.174 & 0.8320 & 0.2199 \\

\midrule
\multicolumn{10}{l}{\textit{Unsupervised methods}} \\
NGMeet \citeyearpar{He2019NGMeet}
& 27.073 & 0.7725 & 0.1763
& 25.189 & 0.7622 & 0.2368
& 25.541 & 0.6185 & 0.3767 \\
HLRTF \citeyearpar{Luo2022HLRTF}
& 32.111 & 0.8463 & \underline{0.0700}
& 30.620 & 0.8303 & 0.1143
& \underline{33.373} & 0.8347 & \underline{0.1483} \\
DDS2M \citeyearpar{Miao2023DDS2M}
& 30.013 & 0.8408 & 0.1404
& 28.204 & 0.8255 & 0.2206
& 29.292 & 0.7635 & 0.3668 \\
HIR-Diff \citeyearpar{Pang2024HIRDiff}
& 27.407 & 0.8004 & 0.1429
& 25.287 & 0.7749 & 0.2177
& 25.959 & 0.6433 & 0.3750 \\
ATNN \citeyearpar{Peng2025ATNN}
& 30.554 & 0.8016 & 0.1045
& 29.800 & 0.7883 & 0.1338
& 31.898 & 0.7985 & 0.1650 \\
GNRSR \citeyearpar{Tan2025GNRSR}
& \underline{32.446} & \underline{0.8664} & 0.0731
& \underline{31.338} & 0.8574 & \underline{0.1089}
& 32.972 & \underline{0.8420} & 0.1552 \\
LMELTV \citeyearpar{Hu2026LMELTV}
& 31.073 & 0.8222 & 0.1463
& 30.475 & 0.8179 & 0.2901
& 32.778 & 0.8294 & 0.3424 \\
\midrule
Ours
& \textbf{33.690} & \textbf{0.9084} & \textbf{0.0614}
& \textbf{31.517} & \textbf{0.8871} & \textbf{0.1062}
& \textbf{34.208} & \textbf{0.8779} & \textbf{0.1194} \\
\bottomrule
\end{tabular*}
}
\end{table}

\begin{table}[H]
\centering
\small
\setlength{\tabcolsep}{1.5pt}
\renewcommand{\arraystretch}{0.88}
\setlength{\aboverulesep}{1.0pt}
\setlength{\belowrulesep}{1.5pt}
\caption{Quantitative comparison for missing-band completion.}
\label{tab:bandmiss}
\resizebox{.8\textwidth}{!}{%
\begin{tabular*}{\textwidth}{@{\extracolsep{\fill}}l*{9}{r}@{}}
\toprule
& \multicolumn{3}{c}{Chikusei}
& \multicolumn{3}{c}{Pavia University}
& \multicolumn{3}{c}{Houston 2018} \\
\cmidrule(lr){2-4}\cmidrule(lr){5-7}\cmidrule(lr){8-10}
Method
& PSNR $\uparrow$ & SSIM $\uparrow$ & SAM $\downarrow$
& PSNR $\uparrow$ & SSIM $\uparrow$ & SAM $\downarrow$
& PSNR $\uparrow$ & SSIM $\uparrow$ & SAM $\downarrow$ \\
\midrule
DIP2D \citeyearpar{Ulyanov2018DIP}
& 23.382 & 0.6311 & 0.5431
& 22.495 & 0.6315 & 0.5575
& 22.979 & 0.5715 & 0.7259 \\
DIP3D \citeyearpar{Ulyanov2018DIP}
& 26.317 & 0.6844 & 0.1712
& 25.175 & 0.6790 & 0.2363
& 25.810 & 0.5870 & 0.3807 \\
HLRTF \citeyearpar{Luo2022HLRTF}
& 31.053 & 0.8253 & \underline{0.0784}
& 29.925 & 0.8088 & \underline{0.1188}
& \underline{32.440} & \underline{0.8052} & \underline{0.1662} \\
DDS2M \citeyearpar{Miao2023DDS2M}
& 27.628 & 0.7624 & 0.1969
& 25.982 & 0.7307 & 0.2642
& 27.784 & 0.7123 & 0.4251 \\
ATNN \citeyearpar{Peng2025ATNN}
& 29.645 & 0.7813 & 0.0879
& 27.891 & 0.7179 & 0.1694
& 30.731 & 0.7406 & 0.1971 \\
GNRSR \citeyearpar{Tan2025GNRSR}
& \underline{31.311} & \underline{0.8338} & 0.0789
& \underline{29.979} & \underline{0.8132} & 0.1248
& 31.818 & 0.8017 & 0.1697 \\
ScoreTR \citeyearpar{Cheng2026ScoreTR}
& 27.774 & 0.7492 & 0.2092
& 27.448 & 0.7589 & 0.2003
& 28.211 & 0.7001 & 0.2643 \\
3DeepRep \citeyearpar{Li2026ThreeDeepRep}
& 24.127 & 0.5386 & 0.4487
& 23.432 & 0.5614 & 0.5154
& 24.920 & 0.5147 & 0.5949 \\
LMELTV \citeyearpar{Hu2026LMELTV}
& 30.650 & 0.8136 & 0.2206
& 29.108 & 0.7724 & 0.1250
& 30.926 & 0.7684 & 0.3524 \\
SHARE \citeyearpar{Xie2026SHARE}
& 24.878 & 0.5658 & 0.4779
& 24.680 & 0.6197 & 0.5389
& 23.730 & 0.4359 & 0.8533 \\
\midrule
Ours
& \textbf{33.148} & \textbf{0.8981} & \textbf{0.0648}
& \textbf{31.045} & \textbf{0.8742} & \textbf{0.0964}
& \textbf{33.558} & \textbf{0.8587} & \textbf{0.1375} \\
\bottomrule
\end{tabular*}
}
\end{table}

\begin{table}[H]
\centering
\small
\setlength{\tabcolsep}{1.5pt}
\renewcommand{\arraystretch}{0.88}
\setlength{\aboverulesep}{1.0pt}
\setlength{\belowrulesep}{1.5pt}
\caption{Quantitative comparison for noisy pansharpening.}
\label{tab:pansharpening}
\resizebox{.8\textwidth}{!}{%
\begin{tabular*}{\textwidth}{@{\extracolsep{\fill}}l*{9}{r}@{}}
\toprule
& \multicolumn{3}{c}{Chikusei} & \multicolumn{3}{c}{Pavia University} & \multicolumn{3}{c}{Houston 2018} \\
\cmidrule(lr){2-4}\cmidrule(lr){5-7}\cmidrule(lr){8-10}
Method & PSNR $\uparrow$ & SSIM $\uparrow$ & SAM $\downarrow$ & PSNR $\uparrow$ & SSIM $\uparrow$ & SAM $\downarrow$ & PSNR $\uparrow$ & SSIM $\uparrow$ & SAM $\downarrow$ \\
\midrule
SERT$\rightarrow$PLRD \citeyearpar{Li2023SERT,Rui2024PLRD}
& 26.559 & 0.6814 & 0.1588
& 27.384 & 0.7928 & \underline{0.1901}
& \underline{29.803} & 0.7921 & 0.2622 \\
SERT$\rightarrow$RPNN \citeyearpar{Li2023SERT,Guarino2024RPNN}
& 23.644 & 0.6321 & 0.1836
& 23.994 & 0.6913 & 0.2245
& 27.124 & 0.7499 & \textbf{0.2570} \\
MP-HSIR$\rightarrow$PLRD \citeyearpar{Wu2025MPHSIR,Rui2024PLRD}
& 25.636 & 0.6391 & \underline{0.1584}
& 26.252 & 0.7288 & 0.2007
& 29.428 & 0.7796 & 0.2689 \\
MP-HSIR$\rightarrow$RPNN \citeyearpar{Wu2025MPHSIR,Guarino2024RPNN}
& 23.604 & 0.6267 & 0.1788
& 24.176 & 0.7050 & 0.2078
& 27.216 & 0.7523 & 0.2663 \\
PLRD$\rightarrow$SERT \citeyearpar{Rui2024PLRD,Li2023SERT}
& 22.363 & 0.6568 & 0.2488
& 23.121 & 0.7375 & 0.2990
& 25.862 & 0.7652 & 0.3533 \\
PLRD$\rightarrow$MP-HSIR \citeyearpar{Rui2024PLRD,Wu2025MPHSIR}
& 22.265 & 0.6555 & 0.2592
& 22.919 & 0.7349 & 0.3173
& 25.732 & 0.7598 & 0.3549 \\
RPNN$\rightarrow$SERT \citeyearpar{Guarino2024RPNN,Li2023SERT}
& 22.660 & 0.4641 & 0.2998
& 23.665 & 0.6245 & 0.2968
& 26.824 & 0.7260 & 0.3321 \\
RPNN$\rightarrow$MP-HSIR \citeyearpar{Guarino2024RPNN,Wu2025MPHSIR}
& 21.705 & 0.4029 & 0.3228
& 22.664 & 0.5712 & 0.3316
& 26.489 & 0.6968 & 0.3516 \\
DDS2M \citeyearpar{Miao2023DDS2M}
& 24.771 & 0.6376 & 0.2431
& 22.764 & 0.5426 & 0.4844
& 26.166 & 0.6366 & 0.5060 \\
Hipandas \citeyearpar{Xu2025Hipandas}
& \underline{26.934} & \underline{0.7403} & 0.1780
& \underline{27.437} & \underline{0.8037} & 0.2206
& 29.721 & \underline{0.7935} & 0.3180 \\
UCL \citeyearpar{Xiao2026UCL}
& 25.352 & 0.7273 & 0.2171
& 24.663 & 0.7638 & 0.2930
& 27.248 & 0.7831 & 0.3726 \\
\midrule
Ours
& \textbf{29.139} & \textbf{0.8080} & \textbf{0.1193}
& \textbf{28.398} & \textbf{0.8074} & \textbf{0.1711}
& \textbf{31.393} & \textbf{0.8161} & \underline{0.2602} \\
\bottomrule
\end{tabular*}
}
\end{table}

\subsection{Ablation Results}
Table~\ref{tab:ablation} shows that each proposed module contributes to the overall restoration capability, while their combination leads to consistently improved performance across different tasks. Specifically, the two-factor noise model provides a more faithful characterization of heterogeneous corruption, thereby enabling reliability-aware observation conditioning and reducing the impact of unreliable measurements during reverse diffusion. Building on this, the Tucker representation and temporal coupling exploit the intrinsic spatial--spectral structure of HSIs and the dependencies across reverse steps, which further stabilizes clean-endpoint estimation. Consistently, Table~\ref{tab:loss-ablation} shows that the introduced loss terms provide complementary regularization for endpoint estimation.

\begin{figure}[H]
\centering
\small
\setlength{\parskip}{0pt}
\includegraphics[width=.92\textwidth]{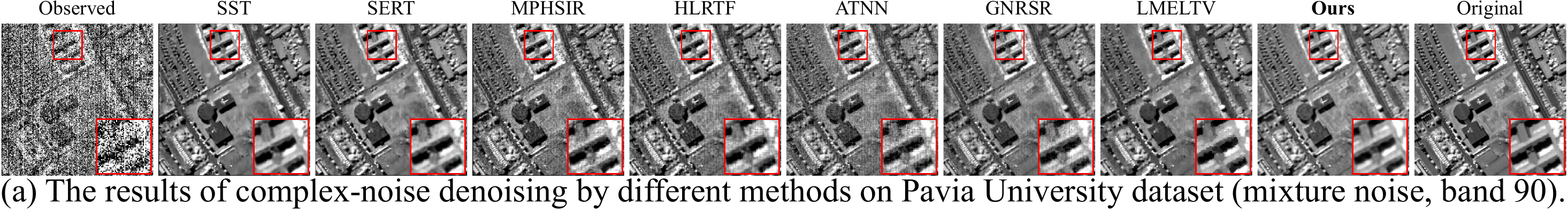}\par\vspace{1pt}
\includegraphics[width=.92\textwidth]{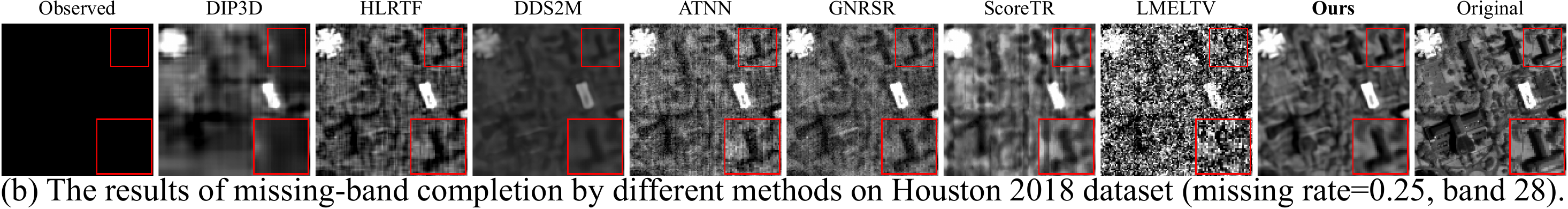}\par\vspace{1pt}
\includegraphics[width=.92\textwidth]{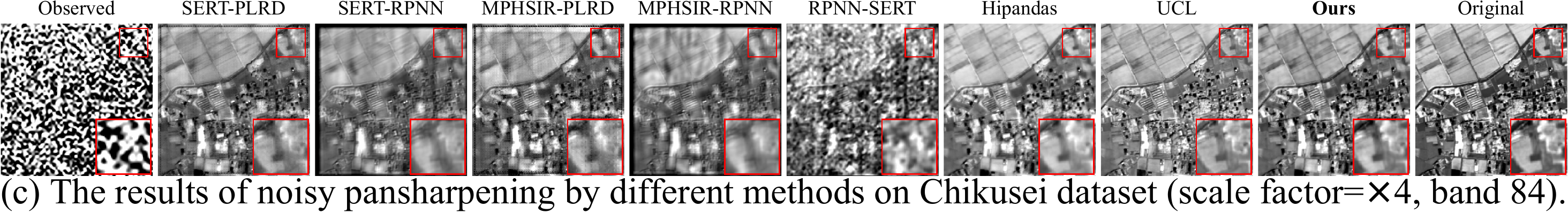}
\caption{Visual comparisons on three representative HSI restoration tasks.}
\label{fig:qualitative-results}
\end{figure}

\begin{figure}[H]
\centering
\setlength{\parskip}{0pt}
\includegraphics[width=.92\textwidth]{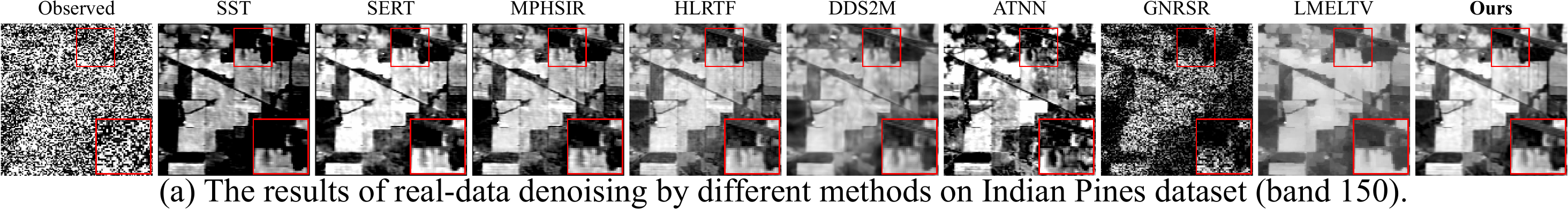}\par\vspace{1pt}
\includegraphics[width=.92\textwidth]{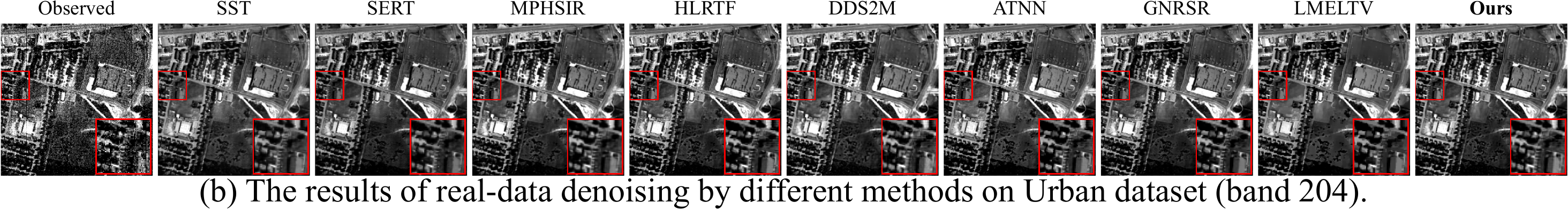}
\caption{Visual comparison for real HSI restoration. }
\label{fig:noref-real-denoise}
\end{figure}

\begin{table*}[h]
\centering

\caption{Ablation study of key components, with results averaged over three datasets.
``Ours w/ DIP'' retains the full model but replaces the diffusion-based recovery process
with Deep Image Prior (DIP).
}
\label{tab:ablation}

\small
\setlength{\tabcolsep}{3.6pt}
\renewcommand{\arraystretch}{0.88}

\resizebox{\textwidth}{!}{%
\begin{tabular}{lcccc@{\hspace{7pt}}ccc@{\hspace{7pt}}ccc@{\hspace{7pt}}ccc}
\toprule
& \multicolumn{4}{c}{Model configuration}
& \multicolumn{3}{c}{Denoising}
& \multicolumn{3}{c}{Band missing}
& \multicolumn{3}{c}{Pansharpening} \\
\cmidrule(lr){2-5}
\cmidrule(lr){6-8}
\cmidrule(lr){9-11}
\cmidrule(lr){12-14}

Variant
& Two-factor noise
& Tucker
& Temporal
& Recovery
& PSNR $\uparrow$ & SSIM $\uparrow$ & SAM $\downarrow$
& PSNR $\uparrow$ & SSIM $\uparrow$ & SAM $\downarrow$
& PSNR $\uparrow$ & SSIM $\uparrow$ & SAM $\downarrow$ \\
\midrule

Baseline (DDS2M)
& -- & -- & -- & Diffusion
& 29.170 & 0.8099 & 0.2426
& 27.131 & 0.7351 & 0.2954
& 24.567 & 0.6056 & 0.4111 \\

Ours w/o Tucker
& \checkmark & -- & -- & Diffusion
& 32.340 & 0.8735 & 0.1053
& 31.610 & 0.8550 & 0.1067
& 28.773 & 0.7839 & 0.2002 \\

Ours w/o Temporal Coupling
& \checkmark & \checkmark & -- & Diffusion
& \underline{32.784} & \underline{0.8835} & \underline{0.0966}
& \underline{32.426} & \underline{0.8754} & \underline{0.1027}
& \underline{29.034} & \underline{0.7971} & \underline{0.1994} \\

Ours w/ DIP
& \checkmark & \checkmark & \checkmark & DIP
& 32.438 & 0.8824 & 0.1095
& 28.528 & 0.6863 & 0.2305
& 28.394 & 0.7627 & 0.2230 \\

Ours
& \checkmark & \checkmark & \checkmark & Diffusion
& \textbf{33.138} & \textbf{0.8911} & \textbf{0.0957}
& \textbf{32.584} & \textbf{0.8770} & \textbf{0.0996}
& \textbf{29.643} & \textbf{0.8105} & \textbf{0.1836} \\

\bottomrule
\end{tabular}%
}

\vspace{3pt}

\caption{Ablation study of loss terms, with results averaged over three datasets.}
\label{tab:loss-ablation}

\setlength{\tabcolsep}{1.5pt}
\renewcommand{\arraystretch}{0.88}
\setlength{\aboverulesep}{1.0pt}
\setlength{\belowrulesep}{1.5pt}

\resizebox{.7\textwidth}{!}{%
\begin{tabular}{@{}cccc*{9}{r}@{}}
\toprule
\multicolumn{4}{c}{Loss terms}
& \multicolumn{3}{c}{Denoising}
& \multicolumn{3}{c}{Band missing}
& \multicolumn{3}{c}{Pansharpening} \\
\cmidrule(lr){1-4}
\cmidrule(lr){5-7}
\cmidrule(lr){8-10}
\cmidrule(lr){11-13}

$\mathcal L_{\mathrm{diff}}$
& $\mathcal L_{\mathrm{spec}}$
& $\mathcal L_{\mathrm{rel}}$
& $\mathcal L_{\mathrm{traj}}$
& PSNR $\uparrow$ & SSIM $\uparrow$ & SAM $\downarrow$
& PSNR $\uparrow$ & SSIM $\uparrow$ & SAM $\downarrow$
& PSNR $\uparrow$ & SSIM $\uparrow$ & SAM $\downarrow$ \\
\midrule

\checkmark &            &            &
& 31.939 & 0.8740 & 0.1431
& 29.386 & 0.7731 & 0.2165
& 28.174 & 0.7779 & 0.2434 \\

\checkmark & \checkmark &            &
& 32.068 & 0.8779 & 0.1385
& 29.878 & 0.8058 & 0.1929
& 28.487 & 0.7800 & 0.2315 \\

\checkmark & \checkmark & \checkmark &
& 32.571 & 0.8824 & 0.1010
& 32.426 & 0.8753 & 0.1030
& 28.489 & 0.8069 & 0.1897 \\

\checkmark & \checkmark & \checkmark & \checkmark
& \textbf{33.138} & \textbf{0.8911} & \textbf{0.0957}
& \textbf{32.584} & \textbf{0.8770} & \textbf{0.0996}
& \textbf{29.643} & \textbf{0.8105} & \textbf{0.1836} \\

\bottomrule
\end{tabular}%
}

\renewcommand{\arraystretch}{1.0}

\end{table*}

\endgroup
\section{Conclusion}
In this work, we proposed VITTA, a self-supervised variational diffusion framework for HSI restoration under complex degradations. VITTA models band-dependent dense noise and sparse heavy-tailed corruption through variational inference, and converts the inferred uncertainty into reliability-aware Gaussian observation channels for conditional diffusion sampling. Meanwhile, the proposed Temporal Tucker Prior Module exploits spatial, spectral, and reverse-time dependencies to provide scene-specific clean-endpoint estimation throughout the restoration trajectory. Our analysis further shows that Gaussian projection preserves the dominant second-order information used by diffusion sampling while controlling the remaining approximation error, and explains how reliability-guided sampling and endpoint fitting jointly drive progressive restoration. Extensive experiments on multiple restoration tasks demonstrate the effectiveness of the proposed framework.

\clearpage
\subsection*{AI use statement}

The authors conducted the literature review, developed the research ideas, algorithmic design and mathematical reasoning, prepared the manuscript outline and portions of the text, and created the figures. Generative AI tools were used to implement the proposed method and to assist with mathematical reasoning and the verification of derivations. Additionally, AI tools supported manuscript refinement. The authors reviewed the AI-assisted implementation, mathematical arguments, and text for correctness and consistency with the proposed framework. The authors take full responsibility for the final content of this work, including its text, claims, results, figures, and accompanying code.

\subsection*{Ethics statement}

This work focuses on the methodological and empirical study of hyperspectral image restoration using established research datasets. We have identified no specific ethical concerns arising from the research described in this paper.

\subsection*{Reproducibility statement}

The main paper and appendix provide the methodological and experimental details needed to reproduce our results. Specifically, Section~\ref{sec:method} presents the proposed algorithm and theoretical results, with detailed derivations, assumptions, and proofs provided in Appendices~\ref{app:diffusion-elbo}--\ref{app:recovery}. Section~\ref{sec:experiments} describes the evaluation tasks, datasets, and metrics, while Appendices~\ref{app:protocol} and~\ref{app:implementation} document data preprocessing, degradation synthesis, hyperparameters, optimization schedules, and random seeds. We submitted the implementation as supplementary material with the \href{https://openreview.net/forum?id=EjgiqKhfDt}{ICLR 2027 submission} to support independent reproduction and verification of the reported results.

\clearpage
\bibliographystyle{iclr2027_conference}
\bibliography{vitta}

\clearpage
\appendix

\section{Related Work}
\label{app:related-work}

\subsection{Diffusion Models for Image Restoration}
Diffusion models support image restoration through task-specific conditional generation and measurement-conditioned sampling with generative priors \citep{Ho2020,Song2021DDIM,Song2021SDE,Saharia2023SR3,Lugmayr2022RePaint}. For linear inverse problems, SNIPS, DDRM, and DDNM incorporate observations through analytical transitions or subspace-based conditioning \citep{Kawar2021SNIPS,Kawar2022DDRM,Wang2022DDNM}. Building on this connection between generative modeling and measurement consistency, DPS and DPG develop posterior guidance for more general likelihoods \citep{Chung2023DPS,Tang2024DPG}.

A complementary line of work adapts the observation model to complex corruption. ScoreDVI combines score priors with variational inference and a non-i.i.d.\ Gaussian mixture noise model \citep{Cheng2023ScoreDVI}, while DiffusionVI estimates noise precision during reverse diffusion \citep{Cheng2024DiffusionVI}. Other methods learn non-Gaussian or structured likelihoods from noise data \citep{Legin2023SLIC,Stevens2025StructuredNoise}. Together, these approaches establish observation modeling as an important component of diffusion-based restoration. VITTA develops this component for hyperspectral measurements: its two-factor variational model estimates band-dependent dense noise and sparse heavy-tailed corruption from the observed scene, and its moment-matched Gaussian projection supplies channel-wise reliability to the conditional reverse transition.

\subsection{Hyperspectral Image Restoration}
HSI restoration combines spatial reconstruction with preservation of spectral signatures. Model-based approaches encode this structure through low-rank, total-variation, and related regularizers \citep{Zhang2014LRMR,Fan2017LRTR,Wang2018LRTDTV,Xiong2019LRTFL0,Peng2020E3DTV,Luo2022HLRTF}. Supervised CNN and transformer models learn restoration mappings from training data \citep{Li2023SST,Li2023SERT,Wu2025MPHSIR,Cheng2026PromptHSI}. DSTrans models spatial and spectral attention in dual streams, while VolFormer captures volumetric cube interactions \citep{Yu2023DSTrans,Yu2025VolFormer}. For spectral reconstruction, combinatorial cross-channel embedding and semi-supervised metamerism-aware learning further address spectral fidelity \citep{Yang2024Combinatorial,Yang2025Metameric}. In parallel, self-supervised and untrained methods fit scene-specific representations directly to degraded observations, using network structure as an image prior \citep{Ulyanov2018DIP,Sidorov2019DHP,Miao2022DSSDP}.

Diffusion-based HSI methods further combine iterative sampling with spatial--spectral modeling. DDS2M performs scene-specific restoration with spatial--spectral networks \citep{Miao2023DDS2M}; HIR-Diff transfers a pretrained diffusion prior through a low-rank spectral representation \citep{Pang2024HIRDiff}; and Diff-Unmix combines spectral unmixing with self-supervised diffusion for denoising \citep{Zeng2024Unmixing}. Latent diffusion has also been combined with a rectangle Transformer for HSI restoration \citep{Li2025LatentDiffusion}. For complex-noise HSI denoising, DMWAN constructs pseudo-supervised pairs from degraded observations to support self-supervised conditional diffusion \citep{Cheng2026DMWAN}.

VITTA brings scene-specific corruption inference and endpoint modeling into the same reverse process. On the observation side, variational state and scale estimates determine the reliability of each Gaussian channel. On the prior side, TTPM couples spatial generators, shared spectral factors, and a low-dimensional temporal core trajectory. The conditional sampler then combines these two sources of information, yielding a shared restoration mechanism for denoising, missing-band completion, and pansharpening.

\section{Complete Algorithmic Flow}
\label{app:algorithm}

Following Section~\ref{sec:method}, Algorithm \ref{alg:vitta} summarizes the full restoration procedure.

\begin{algorithm}[t]
\caption{VITTA for self-supervised HSI restoration}
\label{alg:vitta}
\begin{algorithmic}[1]
\Require Degraded observation $y$, degradation operator $H$,
optional PAN observation, selected reverse grid
$1\leq \tau_1<\cdots<\tau_K\leq T$ with $K\geq 3$,
TTPM ranks, and prescribed inference, optimization, and averaging settings.
\Ensure Restored HSI $\widehat X$.

\State Initialize the TTPM parameters, fixed spatial inputs, and
the temporal dictionary for $K$ fitting stages; initialize any
task-specific parameters.
\State Initialize the running endpoint average from an
observation-based reconstruction and initialize $u_{\tau_K}$
using the task-specific observation-conditioned initialization.
\State Initialize the corruption statistics from the acquired
measurements, and construct the initial projected precisions,
confidence weights, and Gaussian observation channels.

\For{$j=K,K-1,\ldots,1$}
    \State Set the TTPM temporal coordinate and scheduled loss
    weights for stage $j$.

    \If{$j<K$ and stage $j$ is scheduled for observation refresh}
        \State Obtain a detached radiometric reference
        $\widetilde x_{\tau_j}$ from a provisional TTPM update.
        \State Update the variational corruption distribution
        and nuisance parameters from $y-H\widetilde x_{\tau_j}$
        using Eq.~\eqref{eq:local-updates} and
        Appendix~\ref{app:vem}.
        \State Compute the projected variances
        $S_{i,\tau_j}^{\mathrm G}$ and precisions
        $\Lambda_{i,\tau_j}=(S_{i,\tau_j}^{\mathrm G})^{-1}$
        using Eq.~\eqref{eq:information}.
        \State Compute the detached confidence
        $R_{i,\tau_j}=\Lambda_{i,\tau_j}/\tau_{b(i)}$
        and its image-grid weights as described in
        Appendix~\ref{app:tucker-details}.
        \State Refresh the Gaussian observation channels from
        $y$, $H$, and $\Lambda_{\tau_j}$ using
        Eq.~\eqref{eq:weighted-svd}.
    \Else
        \State Reuse the most recent corruption statistics,
        confidence weights, and Gaussian observation channels.
    \EndIf

    \For{each prescribed endpoint-fitting update at stage $j$}
        \State Take an optimization step for
        Eq.~\eqref{eq:scene-objective}, keeping $u_{\tau_j}$
        and the inferred corruption statistics fixed,
        and evaluate the fitted endpoint $\widehat u_{\tau_j}$.
        \State Update the running endpoint average
        $\overline u_{\tau_j}$ using $\widehat u_{\tau_j}$
        as described in Appendix~\ref{app:tucker-details}.
    \EndFor

    \If{$j>1$}
        \State Sample $u_{\tau_{j-1}}$ using
        $\overline u_{\tau_j}$ and the current Gaussian
        observation channels according to
        Eq.~\eqref{eq:reliability-transition},
        with target variance $\sigma_{\tau_{j-1}}^2$.
    \EndIf
\EndFor

\State Return $\widehat X$ by clipping
$(\overline u_{\tau_1}+\ones_n)/2$ to $[0,1]$
and reshaping it to the HSI tensor.
\end{algorithmic}
\end{algorithm}

\section{Conditional Diffusion ELBO and Endpoint Estimation}
\label{app:diffusion-elbo}

Following Section~\ref{sec:background}, this section derives the conditional-path ELBO and connects Gaussian endpoint substitution to the fitting loss in Eq.~\eqref{eq:diff-loss}. We first establish the path factorization and then describe how the current diffusion state supplies the endpoint-fitting signal.

\subsection{Forward Coordinates and Conditional Path Densities}
Throughout the appendix, $x_0=\vecop(X_0)$ denotes the radiometric image, $u_0=2x_0-\ones_n$ its normalized clean endpoint, and $u_t$ the diffusion state at timestep $t$. Thus Eq.~\eqref{eq:forward-step} gives
\begin{equation}
 u_t=\sqrt{\bar\alpha_t}\,u_0+\sqrt{1-\bar\alpha_t}\,\epsilon,
 \qquad \epsilon\sim\Normal(0,I_n).
 \label{eq:app-forward-coordinates}
\end{equation}
It is convenient to express the same state on the clean-image scale:
\begin{equation}
 v_t:=\frac{u_t}{\sqrt{\bar\alpha_t}},\qquad
 \sigma_t^2:=\frac{1-\bar\alpha_t}{\bar\alpha_t},\qquad
 v_t\mid u_0\sim\Normal(u_0,\sigma_t^2I_n)
 \quad\text{under }q^{\mathrm{fwd}}.
 \label{eq:denoised-scale}
\end{equation}
The reverse process proceeds from $t=T$ to $t=1$. In these coordinates, the endpoint loss becomes
$\mathcal L_{\mathrm{diff},t}=\|v_t-\widehat u_t(\Theta)\|^2/(n\sigma_t^2)$.

For fixed $y,H$ and an observation-model snapshot, the reference and generative path densities factor as
\begin{align}
 q(u_{1:T}\mid u_0,y,H)
 &=q_T(u_T\mid u_0,y,H)
   \prod_{t=2}^{T}q_t(u_{t-1}\mid u_t,u_0,y,H),\\
 p_\Theta(u_0,u_{1:T}\mid y,H)
 &=p_T(u_T\mid y,H)
   \prod_{t=2}^{T}p_{\Theta,t}(u_{t-1}\mid u_t,y,H)
   p_{\Theta,0}(u_0\mid u_1,y,H).
 \label{eq:app-generative-paths}
\end{align}
Here $p_{\Theta,0}$ is a normalized reconstruction density. For example, a Gaussian decoder with mean $F_{\Theta,0}(u_1,y)$ and covariance $\epsilon_{\mathrm{dec}}^2I_n$, $\epsilon_{\mathrm{dec}}>0$, provides such a density. The restoration output is the final averaged endpoint, as detailed in Appendix~\ref{app:terminal-output}.

Assuming common support for the change of measure and existence of the displayed expectations, Jensen's inequality yields
\begin{align}
 \log p_\Theta(u_0\mid y,H)
 &=\log\mathbb E_q
   \frac{p_\Theta(u_0,u_{1:T}\mid y,H)}
        {q(u_{1:T}\mid u_0,y,H)}\notag\\
 &\geq\mathbb E_q\log
   \frac{p_\Theta(u_0,u_{1:T}\mid y,H)}
        {q(u_{1:T}\mid u_0,y,H)}
 =\mathcal E_{\mathrm{diff}}(\Theta,q).
 \label{eq:app-jensen-elbo}
\end{align}
Substituting Eq.~\eqref{eq:app-generative-paths} gives
\begin{equation}
 \begin{split}
 \mathcal E_{\mathrm{diff}}(\Theta,q)
 ={}&\mathbb E_q\log p_{\Theta,0}(u_0\mid u_1,y,H)
      -D_{\mathrm{KL}}(q_T\Vert p_T)\\
 &-\sum_{t=2}^{T}\mathbb E_q
       D_{\mathrm{KL}}(q_t\Vert p_{\Theta,t}),
 \end{split}
 \label{eq:app-elbo-expanded}
\end{equation}
which recovers Eq.~\eqref{eq:conditional-elbo}. The expectations in the sum are taken over the reference conditioning states. Moreover, the exact gap is
\[
 \log p_\Theta(u_0\mid y,H)-\mathcal E_{\mathrm{diff}}(\Theta,q)
 =D_{\mathrm{KL}}\!\left(
 q(u_{1:T}\mid u_0,y,H)
 \Vert p_\Theta(u_{1:T}\mid u_0,y,H)\right).
\]
Consequently, with $q$ and $p_T$ fixed, the parameter-dependent terms comprise the reconstruction likelihood and the transition discrepancies. The same factorization extends to a selected time grid. For adaptive updates, the conditioning variable additionally contains the preceding reverse history, as formalized in Appendix~\ref{app:alternating-proof}.

\subsection{Endpoint Substitution and the Observable Fitting Loss}
DDS2M places a scene-specific clean-endpoint estimate in its conditional transitions~\citep{Miao2023DDS2M}. At a fixed conditioning state, consider the Gaussian pair
\[
 q_t=\Normal(\mathsf B_tu_0+\bm d_t,\mathsf C_t),\qquad
 p_{\Theta,t}=\Normal(\mathsf B_t\widehat u_t(\Theta)+\bm d_t,\mathsf C_t),
 \qquad \mathsf C_t\succ0.
\]
The symbols $\mathsf B_t$, $\bm d_t$, and $\mathsf C_t$ denote the endpoint map, common offset, and transition covariance, respectively. In particular, $\mathsf C_t$ is distinct from the singular-value matrix $\Sigma_t$ in Eq.~\eqref{eq:weighted-svd}. The Gaussian KL formula gives
\begin{equation}
 D_{\mathrm{KL}}(q_t\Vert p_{\Theta,t})
 =\tfrac12(\widehat u_t-u_0)^\top
 \mathsf B_t^\top\mathsf C_t^{-1}\mathsf B_t
 (\widehat u_t-u_0).
 \label{eq:app-elbo-endpoint-metric}
\end{equation}
Thus the transition objective measures endpoint error in the directions weighted by the conditional kernel.

For scene-specific fitting, the current diffusion state supplies an observable target. For a candidate endpoint $F$, the forward Gaussian density satisfies
\begin{equation}
 -\frac2n\log q^{\mathrm{fwd}}(u_t\mid F)
 =\frac{\|u_t-\sqrt{\bar\alpha_t}F\|^2}{n(1-\bar\alpha_t)}
  +\log\!\left(2\pi(1-\bar\alpha_t)\right).
 \label{eq:app-forward-nll}
\end{equation}
Since the final term is constant in $F$, this scaled negative log density yields the observable surrogate $\mathcal L_{\mathrm{diff},t}$ in Eq.~\eqref{eq:diff-loss}. Adding the structural and physical regularizers gives the endpoint objective $\mathcal J_t$ in Eq.~\eqref{eq:scene-objective}.

The relation to clean-endpoint accuracy can also be expressed directly. For a fixed candidate $F$ and a reference draw $v=u_0+\sigma\epsilon$, $\epsilon\sim\Normal(0,I_n)$,
\[
 \mathbb E\frac{\|v-F\|^2}{n\sigma^2}
 =1+\frac{\|F-u_0\|^2}{n\sigma^2}.
\]
For a fitted map $F(v)$, expansion of the same square gives
\begin{equation}
 \mathbb E\frac{\|v-F(v)\|^2}{n\sigma^2}
 =1+\frac{\mathbb E\|F(v)-u_0\|^2}{n\sigma^2}
   -\frac{2\mathbb E[\epsilon^\top(F(v)-u_0)]}{n\sigma}.
 \label{eq:app-adaptive-risk}
\end{equation}
The final term quantifies the interaction between the sampled state and its fitted endpoint. Accordingly, Appendix~\ref{app:fitting-proof} derives the objective induced by the conditional sampler, and Appendix~\ref{app:recovery} tracks the endpoint produced by finite, adaptive fitting.

\section{Likelihood Step: Variational Updates and Gaussian Projection}
\label{app:vem}

This section expands the likelihood step in Section~\ref{sec:likelihood}. We first derive the latent coordinate updates, then give the conjugate parameter means and the moments used by Gaussian projection. Each inference block conditions on the detached radiometric reference $\widetilde x_t$. Gamma distributions use shape--rate parameters, and $\InvGamma(a,b)$ has density proportional to $v^{-a-1}\exp(-b/v)$.

\subsection{Latent Posterior and Variational Objective}
Let $e_{i,t}^{\mathrm{obs}}=y_i-h_i^\top\widetilde x_t$ and $b=b(i)$, as in the main text. Conditional on the sparse state,
\[
 p(y_i,s_i,\omega_i,c_i=s\mid H\widetilde x_t,\psi)
 =\pi_s\Normal(e_{i,t}^{\mathrm{obs}}\mid s_i,\tau_b^{-1})
       \Normal(s_i\mid0,v_b/\omega_i)
       \GammaDist(\omega_i\mid\nu/2,\nu/2).
\]
The ordinary state contributes $\pi_n\Normal(e_{i,t}^{\mathrm{obs}}\mid0,\tau_b^{-1})$ with $s_i=0$. Integrating out the prior scale gives a Student-$t$ sparse amplitude with degrees of freedom $\nu$ and scale $\sqrt{v_b}$. The variational family factorizes across measurements and, within the sparse state, as
\[
 q(s_i,\omega_i\mid c_i=s)
 =q(s_i\mid c_i=s)q(\omega_i\mid c_i=s).
\]
The ordinary-state amplitude is represented by its point mass at zero.

Bayes' rule yields
\begin{equation}
 \begin{split}
 \log p_\psi(y\mid H\widetilde x_t)+\log p(\psi)
 ={}&\mathcal L_{\mathrm{obs}}(q,\psi;\widetilde x_t)\\
 &+D_{\mathrm{KL}}\!\left(q(\zeta)\Vert
 p_\psi(\zeta\mid y,H\widetilde x_t)\right).
 \end{split}
 \label{eq:observation-identity}
\end{equation}
Therefore, for fixed $\psi$ and $\widetilde x_t$, the posterior-KL objective in Eq.~\eqref{eq:latent-original-objective} is equivalent to maximizing
\begin{equation}
 \mathcal L_{\mathrm{obs}}
 =\sum_i\sum_{j\in\{n,s\}}r_{ij}
   (\log\pi_j+A_{ij}-\log r_{ij})+\log p(\psi),
 \label{eq:expanded-observation-elbo}
\end{equation}
where $r_{in}=1-r_{is}$ and the state evidences $A_{ij}$ are specified below. A prescribed sequence of coordinate updates produces the stagewise approximation $q_t^{\mathrm{obs}}$.

\subsection{Amplitude, Scale, and State Updates}
With the complementary factors fixed, the amplitude-dependent expected log density is
\[
 -\tfrac{\tau_b}{2}(e_{i,t}^{\mathrm{obs}}-s_i)^2
 -\tfrac{\bar\omega_i}{2v_b}s_i^2+\mathrm{const}.
\]
Completing the square gives
\[
 q(s_i\mid c_i=s)=\Normal(m_i,V_i),\qquad
 V_i=(\tau_b+\bar\omega_i/v_b)^{-1},\qquad
 m_i=V_i\tau_be_{i,t}^{\mathrm{obs}}.
\]
Similarly, the scale-dependent terms are
\[
 \left(\frac{\nu+1}{2}-1\right)\log\omega_i
 -\frac12\left(\nu+\frac{m_i^2+V_i}{v_b}\right)\omega_i,
\]
which yield
\[
 q(\omega_i\mid c_i=s)=\GammaDist(a_\omega,b_{\omega i}),\qquad
 a_\omega=(\nu+1)/2,\qquad
 b_{\omega i}=\tfrac12\{\nu+(m_i^2+V_i)/v_b\}.
\]
The corresponding scale mean is $\bar\omega_i=a_\omega/b_{\omega i}$.

For the state update, define
\begin{align}
 A_{in}&=\tfrac12(\log\tau_b-\log2\pi)
          -\tfrac{\tau_b}{2}(e_{i,t}^{\mathrm{obs}})^2,\\
 A_{is}&=\mathbb E\log p(y_i\mid s_i)
       +\mathbb E\log p(s_i\mid\omega_i)
       +\mathbb E\log p(\omega_i)
       +\mathcal H(q(s_i))+\mathcal H(q(\omega_i)).
 \label{eq:state-evidence}
\end{align}
All sparse-state expectations and entropies use the conditional variational factors. Writing $\ell_i^\omega=\operatorname{digamma}(a_\omega)-\log b_{\omega i}$, the terms are
\begin{align*}
 \mathbb E\log p(y_i\mid s_i)
 &=\tfrac12(\log\tau_b-\log2\pi)
   -\tfrac{\tau_b}{2}[(e_{i,t}^{\mathrm{obs}}-m_i)^2+V_i],\\
 \mathbb E\log p(s_i\mid\omega_i)
 &=\tfrac12[\ell_i^\omega-\log(2\pi v_b)]
   -\frac{\bar\omega_i(m_i^2+V_i)}{2v_b},\\
 \mathbb E\log p(\omega_i)
 &=\tfrac\nu2\log(\nu/2)-\log\Gamma(\nu/2)
   +(\nu/2-1)\ell_i^\omega-\tfrac\nu2\bar\omega_i,\\
 \mathcal H(q(s_i))&=\tfrac12\log(2\pi eV_i),\\
 \mathcal H(q(\omega_i))
 &=a_\omega-\log b_{\omega i}+\log\Gamma(a_\omega)
   +(1-a_\omega)\operatorname{digamma}(a_\omega).
\end{align*}
Maximization over the probability simplex gives
$r_{ij}=\softmax_j(\log\pi_j+A_{ij})$, completing the derivation of Eq.~\eqref{eq:local-updates}. Each analytical latent update maximizes its own block; hence their sequential application increases or preserves the fixed-reference, fixed-parameter observation ELBO.

\subsection{Conjugate Parameter Means}
The parameter priors are
\[
 \pi\sim\operatorname{Dirichlet}(\kappa_0\pi_0),\qquad
 \tau_b\sim\GammaDist(a_0,b_0),\qquad
 v_b\sim\InvGamma(a_0,b_0),
\]
where $a_0>1$, $b_0>0$, $\kappa_0>0$, and $\pi_0$ has positive entries. Exponentiating the expected complete log density together with each log prior gives an auxiliary conjugate density. Its mean supplies the point parameter used in subsequent latent updates. With
\[
 D_i=(1-r_{is})(e_{i,t}^{\mathrm{obs}})^2
     +r_{is}[(e_{i,t}^{\mathrm{obs}}-m_i)^2+V_i],
\]
the updates are
\begin{align}
 \pi_j&\leftarrow\frac{\kappa_0\pi_{0j}+\sum_i r_{ij}}{\kappa_0+m},\\
 \tau_b&\leftarrow\frac{a_0+n_b/2}
 {b_0+\tfrac12\sum_{i\in\mathcal I_b}D_i},\\
 a_{v_b}&=a_0+\tfrac12\sum_{i\in\mathcal I_b}r_{is},\\
 b_{v_b}&=b_0+\tfrac12\sum_{i\in\mathcal I_b}
 r_{is}\bar\omega_i(m_i^2+V_i),\\
 v_b&\leftarrow b_{v_b}/(a_{v_b}-1).
 \label{eq:nuisance-means}
\end{align}
Here $\mathcal I_b=\{i:b(i)=b\}$, $n_b=|\mathcal I_b|$, and $m$ is the number of acquired scalar measurements. These conjugate means combine prior information with the inferred sufficient statistics. Accordingly, the inference block alternates latent coordinate optimization with prior-regularized parameter estimation.

\subsection{Moments Used by Projection and Endpoint Fitting}
The inverse-scale moment needed by the Gaussian projection is
\begin{equation}
 \mathbb E_q[\omega_i^{-1}]
 =\frac{b_{\omega i}}{a_\omega-1},\qquad a_\omega>1.
 \label{eq:inverse-scale-moment}
\end{equation}
Since $a_\omega=(\nu+1)/2$, the condition $\nu>1$ ensures a finite auxiliary residual variance. For comparison, the original Student-$t$ prior has finite variance for $\nu>2$.

The sparse-amplitude posterior also provides
\begin{equation}
 \mu_i^s=r_{is}m_i,\qquad
 (\sigma_i^s)^2=r_{is}(V_i+m_i^2)-(r_{is}m_i)^2.
 \label{eq:sparse-posterior-moments}
\end{equation}
These moments summarize the amplitude inferred for the acquired observation. In particular, $\mu_i^s$ supplies the sparse correction in the auxiliary LR fitting loss of Appendix~\ref{app:physical-losses}. Complementarily, the Gaussian observation channel uses the zero-centered residual model defined next.

\subsection{Auxiliary Residual Distribution and Gaussian Projection}
\label{app:gaussian-projection}
At timestep $t$, the density $f_{i,t}^q$ in Eq.~\eqref{eq:residual-reference} averages the zero-centered conditional noise model over the inferred state and scale. Equivalently, its analytical construction draws a state from $q(c_i)$, a scale from $q(\omega_i\mid c_i=s)$ in the sparse state, and a residual from the corresponding Gaussian component. The implementation evaluates the required moments in closed form. For $E_i\sim f_{i,t}^q$,
\begin{equation}
 \mathbb E E_i=0,\qquad
 \operatorname{Var}(E_i)
 =(1-r_{is})s_{n,i}+r_{is}\mathbb E_qs_i(\omega)
 =S_{i,t}^{\mathrm G},
 \label{eq:residual-moments}
\end{equation}
where $s_{n,i}=\tau_{b(i)}^{-1}$ and
$s_i(\omega)=s_{n,i}+v_{b(i)}/\omega$. Thus the inferred state and scale adapt the observation uncertainty while preserving the zero-centered corruption model.

Under finite positive scales and $\nu>1$, the density is bounded above because $s_i(\omega)\geq s_{n,i}>0$. Its entropy is bounded above by the entropy of the variance-matched Gaussian and below by the density bound. Consequently, its entropy and its KL divergence to that Gaussian are finite.

\begin{proof}[Derivation of the Gaussian projection in Eq.~\eqref{eq:information}]
For $S>0$ and $\mu\in\mathbb R$,
\[
 -\mathbb E\log\Normal(E_i\mid\mu,S)
 =\tfrac12\log(2\pi S)+\frac{S_{i,t}^{\mathrm G}+\mu^2}{2S}.
\]
Subtracting the value at $(\mu,S)=(0,S_{i,t}^{\mathrm G})$ yields
\begin{equation}
 \begin{split}
 D_{\mathrm{KL}}(f_{i,t}^q\Vert\Normal(\mu,S))
 ={}&\varepsilon_{i,t}
 +\tfrac12\left[\log\frac{S}{S_{i,t}^{\mathrm G}}
                 +\frac{S_{i,t}^{\mathrm G}+\mu^2}{S}-1\right],\\
 \varepsilon_{i,t}:={}&D_{\mathrm{KL}}\!\left(
 f_{i,t}^q\Vert\Normal(0,S_{i,t}^{\mathrm G})\right).
 \end{split}
 \label{eq:projection-pythagoras}
\end{equation}
The second term equals
$D_{\mathrm{KL}}(\Normal(0,S_{i,t}^{\mathrm G})\Vert\Normal(\mu,S))$.
It vanishes uniquely at $\mu=0$ and $S=S_{i,t}^{\mathrm G}$. Therefore the unique optimum has precision $\Lambda_{i,t}=(S_{i,t}^{\mathrm G})^{-1}$, as stated in Eq.~\eqref{eq:information}.
\end{proof}

For the factorized residual law $F_t^q=\prod_i f_{i,t}^q$, define
$\mathsf D_t=\diagop(S_{i,t}^{\mathrm G})$. Its optimal multivariate Gaussian is
$G_t^q=\Normal(0,\mathsf D_t)=\prod_i\Normal(0,S_{i,t}^{\mathrm G})$, and
\[
 D_{\mathrm{KL}}(F_t^q\Vert G_t^q)=\sum_i\varepsilon_{i,t},\qquad
 \varepsilon_{i,t}=\tfrac12\log(2\pi eS_{i,t}^{\mathrm G})-\mathcal H(f_{i,t}^q).
\]
This projection preserves the full mean and covariance of the factorized residual model. After radiometric normalization, it supplies the whitening weight
$\mathsf W_t=\mathsf D_t^{-1}/4$ in Eq.~\eqref{eq:weighted-svd}.
Appendix~\ref{app:information-proof} establishes the resulting moment, discrepancy, and diffusion-attenuation guarantees in the order used by Section~\ref{sec:path-recovery}.

\section{Prior Step: Temporal Tucker Endpoint Modeling}
\label{app:tucker-details}
\label{app:tucker-proof}

Following Section~\ref{sec:tucker}, this section develops the temporal core representation, defines the structural and physical penalties, and describes endpoint averaging. The same TTPM representation supports all three restoration tasks; the observation geometry determines the confidence maps and physical constraints.

\subsection{Temporal Coordinates and the Cosine Dictionary}
At a fixed parameter snapshot, the endpoint matrices follow Eq.~\eqref{eq:reconstruction}. Define the constant cosine column by $T_{t0}=1$ and use Eq.~\eqref{eq:temporal-core} for the remaining columns. For $1\leq R_{\mathrm{temp}}\leq T$, finite cosine orthogonality gives
\[
 \sum_{t=1}^{T}T_{t\ell}T_{tj}
 =T\,\ind\{\ell=j\},\qquad
 0\leq\ell,j<R_{\mathrm{temp}}.
\]
This identity follows from the product-to-sum formula and equally spaced finite cosine sums. Hence the retained columns are linearly independent.

To relate this dictionary to the terminal-centered parameterization, write an ordinary truncated expansion as
$G_t=C_0^{\mathrm{core}}+\sum_{\ell=1}^{R_{\mathrm{temp}}-1}T_{t\ell}C_\ell^{\mathrm{core}}$.
Its terminal coordinates are
\[
 G_{\mathrm{term}}=C_0^{\mathrm{core}}
   +\sum_{\ell=1}^{R_{\mathrm{temp}}-1}T_{1,\ell}C_\ell^{\mathrm{core}},
 \qquad \Delta G_\ell=C_\ell^{\mathrm{core}}.
\]
Conversely,
$C_0^{\mathrm{core}}=G_{\mathrm{term}}-\sum_{\ell=1}^{R_{\mathrm{temp}}-1}T_{1,\ell}\Delta G_\ell$.
Terminal re-centering is therefore an invertible coordinate change that preserves the temporal subspace. Moreover, $\phi_{\ell,1}=0$ gives $G_1=G_{\mathrm{term}}$ at every parameter snapshot.

For $2\leq t\leq T-1$, the interior second difference satisfies
\[
 T_{t+1,\ell}-2T_{t\ell}+T_{t-1,\ell}
 =-4\sin^2\!\left(\frac{\ell\pi}{2T}\right)T_{t\ell}.
\]
The terminal shift leaves this second difference unchanged. Consequently, low-frequency truncation controls the available temporal frequencies, while the curvature penalty below controls their amplitude. The complete core sequence uses $R_{\mathrm{temp}}R_sR_\lambda$ parameters, and setting all $\Delta G_\ell=0$ recovers the static-core model. During restoration, warm-started optimization adapts the shared spatial, spectral, and core parameters; Appendix~\ref{app:recovery} incorporates this parameter movement into the endpoint-fitting analysis.

\subsection{Structural Penalties and Confidence Weights}
For $T\geq3$ and $B\geq3$, let $D_2$ denote the spectral second-difference operator. For each acquired measurement, define the detached dimensionless confidence
\[
 R_{i,t}=\frac{\Lambda_{i,t}}{\tau_{b(i)}}
 =\frac{\tau_{b(i)}^{-1}}{S_{i,t}^{\mathrm G}}
 =\left(1+\tau_{b(i)}r_{is}v_{b(i)}
                 \mathbb E_q[\omega_i^{-1}]\right)^{-1}.
\]
Since $S_{i,t}^{\mathrm G}\geq\tau_{b(i)}^{-1}>0$, this confidence satisfies $0<R_{i,t}\leq1$. Let $\overline R_{p,b,t}$ be its image-grid representation, with spatial index $p$. Define
\[
 w_{p,b,t}=1-\tfrac13\bigl(
 \overline R_{p,b,t}+\overline R_{p,b+1,t}+\overline R_{p,b+2,t}\bigr),
 \qquad 1\leq b\leq B-2.
\]
Then the structural penalties in Eq.~\eqref{eq:scene-objective} are
\begin{align}
 \mathcal L_{\mathrm{spec}}
 &=\frac{\|D_2C\|_F^2}{(B-2)R_\lambda}
   +\chi_{\mathrm b}\frac{\|D_2\bm b\|^2}{B-2},\\
 \mathcal L_{\mathrm{rel},t}
 &=\frac{\sum_{p,b}w_{p,b,t}
               [\Delta_\lambda^2\widehat X_t^{\mathrm{mat}}(p,b)]^2}
         {\max(\sum_{p,b}w_{p,b,t},1)},\\
 \mathcal L_{\mathrm{traj}}
 &=\frac1{(T-2)R_sR_\lambda}
   \sum_{j=2}^{T-1}
   \|(T-1)^2(G_{j+1}-2G_j+G_{j-1})\|_F^2.
 \label{eq:tucker-regularizers}
\end{align}
Here
$\Delta_\lambda^2\widehat X_t^{\mathrm{mat}}(p,b)
=\widehat X_t^{\mathrm{mat}}(p,b+2)-2\widehat X_t^{\mathrm{mat}}(p,b+1)+\widehat X_t^{\mathrm{mat}}(p,b)$.
The reference normalization uses $\chi_{\mathrm b}=1$; the configured multiplier changes the bias-smoothness summand. All cores in $\mathcal L_{\mathrm{traj}}$ are evaluated with the same current parameters. For fewer than three spectral bands, the spectral second-difference penalties are set to zero. The temporal implementation requires at least three fitting stages; its curvature penalty vanishes for temporal rank one.

Let $p_t=(T-t)/(T-1)$ denote reverse progress for $T>1$. The scheduled weight is
$\lambda_{\mathrm{rel},t}=\lambda_{\mathrm{rel},0}p_t^{q_{\mathrm{rel}}}$,
with nonnegative coefficient and the configured exponent. Thus the aggregate regularizer used in the analysis is
\[
 \mathcal P_t(\Theta):=\mathcal J_t-\mathcal L_{\mathrm{diff},t}
 =\lambda_{\mathrm{spec}}\mathcal L_{\mathrm{spec}}
  +\lambda_{\mathrm{rel},t}\mathcal L_{\mathrm{rel},t}
  +\lambda_{\mathrm{traj}}\mathcal L_{\mathrm{traj}}
  +\mathcal L_{\mathrm{phys},t}.
\]
For denoising, measurement confidence is reshaped directly to the image grid. Missing-band restoration inserts zero confidence in the missing bands, while pansharpening upsamples LR confidence to the HR grid by nearest-neighbor interpolation. These operations preserve $[0,1]$, so $0\leq w_{p,b,t}\leq1$. As a result, the reliability-weighted penalty places stronger spectral regularization on less reliable regions. The dimensionless confidence controls regularization strength, whereas $\Lambda_{i,t}$ controls the observation covariance.

\subsection{Curvature Normalization and Efficient Evaluation}
For a matrix path $G\in C^4([0,1])$ and $h=1/(T-1)$, Taylor expansion yields
\begin{equation}
 \left\|\frac{G(p+h)-2G(p)+G(p-h)}{h^2}-G''(p)\right\|_F
 \leq\frac{h^2}{12}
       \sup_{s\in[p-h,p+h]}\|G^{(4)}(s)\|_F.
 \label{eq:curvature-consistency}
\end{equation}
The discrete cosine sequence admits the interpolant
\[
 \begin{split}
 G^{(T)}(p)=G_{\mathrm{term}}+\sqrt2\sum_{\ell=1}^{R_{\mathrm{temp}}-1}
 \biggl[&\cos\!\left(\frac{((T-1)p+1/2)\ell\pi}{T}\right)\\
        &-\cos\!\left(\frac{(T-1/2)\ell\pi}{T}\right)\biggr]\Delta G_\ell,
 \end{split}
\]
which equals $G_t$ at $p=p_t$. For a fixed smooth path, or a family with uniformly bounded derivatives, finite-difference consistency and a Riemann-sum approximation give
\[
 \mathcal L_{\mathrm{traj}}
 =\frac1{R_sR_\lambda}\int_0^1\|G''(p)\|_F^2\,dp+\mathcal O(h).
\]
Thus the $(T-1)^2$ normalization expresses curvature on the common progress interval $[0,1]$.

At a fixed parameter snapshot, the shared spatial factor $A$ and spectral factor $C$ further give
\[
 \|\Delta_t^2\widehat X_t^{\mathrm{mat}}\|_F
 \leq\|A\|_2\|C\|_2\|\Delta_t^2G_t\|_F.
\]
For efficient evaluation, define the fixed curvature dictionary and its Gram matrix by
\begin{equation}
 \begin{gathered}
 B^{\mathrm{curv}}_{j\ell}
 =-4(T-1)^2\sin^2\!\left(\frac{\ell\pi}{2T}\right)T_{j\ell},
 \quad 2\leq j\leq T-1,\quad 1\leq\ell<R_{\mathrm{temp}},\\
 Q^{\mathrm{curv}}=\frac{(B^{\mathrm{curv}})^\top B^{\mathrm{curv}}}{T-2},\qquad
 \mathcal L_{\mathrm{traj}}
 =\frac{1}{R_sR_\lambda}
   \sum_{\ell,j=1}^{R_{\mathrm{temp}}-1}Q^{\mathrm{curv}}_{\ell j}
        \langle\Delta G_\ell,\Delta G_j\rangle_F.
 \end{gathered}
 \label{eq:temporal-curvature-gram}
\end{equation}
This expression is algebraically equivalent to Eq.~\eqref{eq:tucker-regularizers} and retains all cross-mode terms. The dictionary and Gram matrix are precomputed in double precision and stored at the floating-point precision of the model parameters. Analytical cosine differences provide stable curvature evaluation on long schedules. For $R_{\mathrm{temp}}=1$, the empty sum gives zero temporal curvature. Measurements and the remaining structural terms complement this regularizer by constraining constant-core directions, as formalized in Appendix~\ref{app:recovery}.

\subsection{Task-Specific Physical Constraints}
\label{app:physical-losses}
Denoising and missing-band restoration use $\mathcal L_{\mathrm{phys},t}=0$. For pansharpening, the LR HSI and PAN image provide complementary physical constraints. The conditional sampler uses the acquired LR observation as its center, while the auxiliary LR fitting term uses the sparse-corrected target
\[
 \widetilde y_{\mathrm{LR},t}=y_{\mathrm{LR}}-\mu_t^s,
 \qquad \mu_{i,t}^s=r_{is}m_i.
\]
Let $W_t^{\mathrm{LR}}$ be detached nonnegative weights derived from the LR measurement precision $\Lambda_t$ and let $\widehat x_t=(\widehat u_t+\ones_n)/2$. The LR term is
\begin{equation}
 \mathcal L_{\mathrm{LR},t}
 =\frac{\sum_i W_{i,t}^{\mathrm{LR}}
             [H\widehat x_t-\widetilde y_{\mathrm{LR},t}]_i^2}
         {\max(\sum_i W_{i,t}^{\mathrm{LR}},1)}.
 \label{eq:app-lr-loss}
\end{equation}
When more than sixteen positive precision entries are available, the weighting routine caps them at a configured quantile, divides by the median positive capped value, and clips the weights to $[0,8]$. Smaller sets use median normalization and clipping. These dimensionless weights balance the LR fitting residuals. The conditional sampler uses $\mathsf W_t=\diagop(\Lambda_t)/4$ in Eq.~\eqref{eq:weighted-svd}.

For the PAN image $\bm p$, let $R_{\bm\rho}$ combine spectral bands with nonnegative response weights $\rho_b$ satisfying $\sum_b\rho_b=1$. The prediction is
$\widehat{\bm p}_t=gR_{\bm\rho}\widehat x_t+c\ones$, with learned gain $g>0$ and offset $c$. A softmax parameterization enforces the response constraint. Let $\varphi_\epsilon(r)=\sqrt{r^2+\epsilon^2}$ with $\epsilon=10^{-3}$. Using positive detached normalization scales $S_I,S_G$, define
\begin{align}
 \mathcal L_{I,t}
 &=\operatorname{mean}\varphi_\epsilon((\widehat{\bm p}_t-\bm p)/S_I),\\
 \mathcal L_{G,t}
 &=\tfrac12\operatorname{mean}\varphi_\epsilon(
       (\nabla_x\widehat{\bm p}_t-\nabla_x\bm p)/S_G)\notag\\
 &\quad+\tfrac12\operatorname{mean}\varphi_\epsilon(
       (\nabla_y\widehat{\bm p}_t-\nabla_y\bm p)/S_G),\\
 \mathcal L_{\mathrm{phys},t}
 &=\lambda_{\mathrm{LR}}\mathcal L_{\mathrm{LR},t}
   +p_t^{q_{\mathrm{PAN}}}
      (\lambda_I\mathcal L_{I,t}+\lambda_G\mathcal L_{G,t}
                            +\lambda_\rho\mathcal L_{\mathrm{resp},t}).
 \label{eq:pansharpening-physical-loss}
\end{align}
For $B\geq3$, the response regularizer is
\[
 \mathcal L_{\mathrm{resp},t}
 =\frac{\|D_2\bm\rho\|^2}{B-2}
  +10^{-4}\left[
     \left(\frac{g-g_{\mathrm{init}}}{\max(|g_{\mathrm{init}}|,10^{-6})}\right)^2
     +\left(\frac{c-c_{\mathrm{init}}}{S_I}\right)^2\right].
\]
For fewer than three bands, the response-curvature term is set to zero. Initialization estimates the response and calibration from the LR HSI and the downsampled PAN image. Accordingly, the PAN intensity and gradient terms transfer spatial information, while response smoothness stabilizes the learned spectral combination.

The intensity scale is the larger of a Gaussian-scaled median absolute deviation and one quarter of the 95th-to-5th percentile range of the PAN values. The gradient scale uses the larger of a Gaussian-scaled median absolute deviation and one quarter of the 90th percentile of the absolute pooled gradients. Machine-precision-dependent positive floors keep both scales finite and positive. These normalization quantities remain fixed during endpoint fitting.

\subsection{Endpoint Averaging}
TTPM returns the fitted endpoint $\widehat u_t$, and the conditional sampler uses its running average $\overline u_t$. In radiometric coordinates, a single averaging call is
\[
 \overline x\leftarrow\beta_{\mathrm{EMA}}\overline x
 +(1-\beta_{\mathrm{EMA}})\widehat x,
 \qquad 0\leq\beta_{\mathrm{EMA}}<1.
\]
After clipping, the EMA reconstruction is mapped back by
$\overline u_t=2\overline x_t-\ones_n$.
For Pavia University pansharpening only, its matrix form $Z$
is first replaced by
$Z(I_B+0.5p_j^{\mathrm{grid}}D_2^\top D_2)^{-1}$
before this mapping. Averaging carries information across neighboring reverse stages, and Appendix~\ref{app:recovery} accounts for multiple EMA calls, clipping,
and task-specific spectral proximal processing through the stagewise
averaging weight and aggregate output correction.

\section{Sampling Step: Reliability-Guided Conditional Diffusion}
\label{app:bridge-proof}

This section develops the sampler in Section~\ref{sec:conditioning}. We first express the channel-wise transition in matrix form, then prove its variance-completion rule and instantiate the observation operator for each task. The projection analysis in Appendix~\ref{app:information-proof} subsequently uses this same transition to quantify moment preservation and attenuation of distributional discrepancy.

\subsection{Gaussian Channels and the Compact Transition}
The normalized measurement is $y^u=2y-H\ones_n=Hu_0+2z$. For the projected covariance $\mathsf D_t=\diagop(S_{i,t}^{\mathrm G})$, the weight $\mathsf W_t=\mathsf D_t^{-1}/4$ gives the weighted SVD in Eq.~\eqref{eq:weighted-svd}. Under the projected model, each positive singular value yields the independent Gaussian channel
\[
 \check y_{j,t}^{\dagger}=(V_t^\top u_0)_j+\delta_{j,t}\epsilon_j,
 \qquad \delta_{j,t}=s_{j,t}^{-1}.
\]
Under the auxiliary law $F_t^q$, the same transform preserves the channel means and covariances and carries the joint residual dependence into the transformed law.

For $t\geq2$, define the active directions exactly as in the main text:
$\mathcal A_t=\{j:s_{j,t}>0,\ \delta_{j,t}<\sigma_{t-1}\}$.
Using the singular vectors indexed by $\mathcal A_t$, set
\begin{equation}
 \begin{gathered}
 \mathsf A_t^{\mathrm{obs}}
 =V_{t,\mathcal A_t}\diagop(\delta_{j,t})
   U_{t,\mathcal A_t}^\top\mathsf W_t^{1/2},\\
 O_t=V_{t,\mathcal A_t}V_{t,\mathcal A_t}^\top,
 \qquad M_t=I_n-O_t,\qquad
 u_t^{\mathrm{data}}=\mathsf A_t^{\mathrm{obs}}y^u,\\
 \mathsf R_t^{\mathrm{obs}}
 =V_{t,\mathcal A_t}\diagop(\delta_{j,t}^2)V_{t,\mathcal A_t}^\top,
 \qquad \Gamma_t=\sigma_{t-1}^2I_n-\mathsf R_t^{\mathrm{obs}}.
 \end{gathered}
 \label{eq:channel-matrices}
\end{equation}
An empty active set gives zero observation matrices. The SVD identities yield
$\mathsf A_t^{\mathrm{obs}}H=O_t$,
$u_t^{\mathrm{data}}\in\operatorname{range}(O_t)$, and $O_tM_t=0$.
Consequently, Eq.~\eqref{eq:reliability-transition} is equivalent in conditional distribution to
\begin{equation}
 v_{t-1}=M_t\overline u_t+u_t^{\mathrm{data}}
                 +\Gamma_t^{1/2}\xi_t,
 \qquad \xi_t\sim\Normal(0,I_n).
 \label{eq:compact-transition}
\end{equation}
The strict active criterion ensures
$0\prec\Gamma_t\preceq\sigma_{t-1}^2I_n$ at every positive target scale. In the complementary directions, the innovation covariance is exactly $\sigma_{t-1}^2I$.

The transition mean also equals
$\overline u_t+\mathsf A_t^{\mathrm{obs}}(y^u-H\overline u_t)$,
which makes the measurement correction explicit. Moreover, because each active inverse singular value is smaller than $\sigma_{t-1}$,
\[
 \|\mathsf A_t^{\mathrm{obs}}r\|
 \leq\sigma_{t-1}\|\mathsf W_t^{1/2}r\|.
\]
Thus reliability selection controls the stagewise amplification of a whitened measurement perturbation.

\subsection{Variance Completion and Conditional Sampling Risk}
\begin{proof}[Proof of Proposition~\ref{prop:variance-completion}]
For $T=Y+\sqrt c\,\xi$, averaging over the Gaussian observation $Y=u+\delta Z$ gives $T\sim\Normal(u,\delta^2+c)$. Let $\varphi(a)=a-1-\log a$ for $a>0$. Its KL divergence to $\Normal(u,\sigma^2)$ is
$\varphi((\delta^2+c)/\sigma^2)/2$.
The function decreases up to one and increases thereafter, so the minimum over $c\geq0$ is attained at
$c=(\sigma^2-\delta^2)_+$.
It equals zero when $\delta\leq\sigma$. At a zero-variance boundary, the KL is interpreted by its infinite limit, which leaves the optimizer unchanged. For a fixed endpoint mean $m$,
\[
 D_{\mathrm{KL}}(\Normal(m,c)\Vert\Normal(u,\sigma^2))
 =\tfrac12\left[\frac{c+(m-u)^2}{\sigma^2}-1+\log\frac{\sigma^2}{c}\right].
\]
Differentiating with respect to $c>0$ gives the unique optimum $c=\sigma^2$, with minimum $(m-u)^2/(2\sigma^2)$.
\end{proof}

The proposition establishes the optimal added variance within each transition family. The implemented strict rule assigns equality cases $\delta_{j,t}=\sigma_{t-1}$ to the endpoint-centered branch, preserving a positive conditional covariance for the stochastic path analysis.

For a fixed endpoint candidate $m$ and fixed model statistics, replace the normalized observation by $Hu_0+2E$, where $E\sim F_t^q$. The resulting auxiliary transition output $V_f$ has
\begin{equation}
 \mathbb EV_f=u_0+M_t(m-u_0),\qquad
 \operatorname{Cov}(V_f)=\mathsf R_t^{\mathrm{obs}}+\Gamma_t
                         =\sigma_{t-1}^2I_n.
 \label{eq:regenerated-bridge-moments}
\end{equation}
Its Gaussian-projection counterpart $V_g$ is Gaussian with the same moments. Therefore, for a fixed affine reconstruction $D(v)=Sv+b$,
\begin{equation}
 \begin{split}
 \mathbb E\|D(V_f)-u_0\|^2
 &=\mathbb E\|D(V_g)-u_0\|^2\\
 &=\|S[u_0+M_t(m-u_0)]+b-u_0\|^2
   +\sigma_{t-1}^2\tr(SS^\top).
 \end{split}
 \label{eq:bridge-fit-risk-equivalence}
\end{equation}

For the acquired observation, define
$e_t=\overline u_t-u_0$ and
$n_t=\mathsf A_t^{\mathrm{obs}}(y^u-Hu_0)$.
Conditioning on all quantities available before the fresh innovation gives
\[
 v_{t-1}=u_0+M_te_t+n_t+\Gamma_t^{1/2}\xi_t.
\]
The mean-error terms lie in orthogonal subspaces, so
\begin{equation}
 \mathbb E_{\xi_t}\|v_{t-1}-u_0\|^2
 =\|M_te_t\|^2+\|n_t\|^2+\tr\Gamma_t.
 \label{eq:actual-state-risk}
\end{equation}
Furthermore,
$\|n_t\|\leq\sigma_{t-1}\|\diagop(\Lambda_t)^{1/2}z\|$.
This conditional identity retains the realized measurement error and remains valid when the observation statistics are functions of the preceding reverse history.

\subsection{Task-Specific Observation Channels}
\label{app:tasks}
All tasks use Eq.~\eqref{eq:reliability-transition}. Their forward operators specify the measured singular directions, while the physical losses in Appendix~\ref{app:physical-losses} complement endpoint fitting.

\subsubsection{Denoising and missing-band Restoration}
For denoising, $H=I_n$, and the weighted SVD reduces to a coordinatewise construction. Each positive projected precision gives
\[
 s_{i,t}=\sqrt{\Lambda_{i,t}}/2,\qquad
 \delta_{i,t}=2/\sqrt{\Lambda_{i,t}},\qquad
 \check y_{i,t}^{\dagger}=2y_i-1.
\]
For an acquired band set $\Omega_{\mathrm{obs}}$, band-major vectorization gives
$H=P_{\Omega_{\mathrm{obs}}}\otimes I_N$.
Inference and projection operate on the acquired rows. Missing bands lie in the image-space null space and are reconstructed through the endpoint-centered branch, with zero confidence on their padded image-grid entries.

\subsubsection{Weighted Channels for Pansharpening}
Let $D$ denote the spatial blur and downsampling operator for one band. The LR observation is
$y_{\mathrm{LR}}=Hx_0+z_{\mathrm{LR}}$, with $H=I_B\otimes D$
in band-major coordinates. Band-dependent operators use the corresponding $D_b$ in each block. The normalized measurement is
\[
 y_b^u=2y_{\mathrm{LR},b}-D\ones_N,
\]
which incorporates the actual boundary response of the spatial operator.

For each band and fixed projected precision, define
$Q_{b,t}=\diagop(\sqrt{\Lambda_{b,t}})/2$
and $A_{b,t}=Q_{b,t}D$. Retaining the positive singular values, compute
\begin{equation}
 A_{b,t}A_{b,t}^\top=Q_{b,t}DD^\top Q_{b,t}
 =U_{b,t}\Sigma_{b,t}^2U_{b,t}^\top,\qquad
 C_{b,t}=Q_{b,t}U_{b,t}\Sigma_{b,t}^{-1}.
 \label{eq:weighted-gram-pansharpening}
\end{equation}
The corresponding right singular vectors have the implicit actions
\begin{equation}
 \begin{gathered}
 V_{b,t}^\top x=C_{b,t}^\top Dx,\qquad
 V_{b,t}z=D^\top C_{b,t}z,\\
 \check y_{b,t}^{\dagger}=C_{b,t}^\top y_b^u,\qquad
 \delta_{j,b,t}=s_{j,b,t}^{-1}.
 \end{gathered}
 \label{eq:implicit-weighted-svd}
\end{equation}
Indeed, $V_{b,t}=D^\top Q_{b,t}U_{b,t}\Sigma_{b,t}^{-1}$ and
$V_{b,t}^\top V_{b,t}=I$. Under the projected Gaussian covariance, the channel noise covariance is exactly $\Sigma_{b,t}^{-2}$. Hence the weighted eigendecomposition retains the full operator coupling, including spatially varying precision, while the implicit representation applies the HR basis through $D$ and its adjoint.

Zero-weighted rows are omitted before decomposition, and their associated image directions are handled through the null space of the weighted operator. The numerical rank convention treats Gram eigenvalues below $10^{-12}$ times the largest eigenvalue as zero. Together with the declared floating-point tolerances, this specifies the implemented weighted Gaussian channels.

The spatial Gram matrix $DD^\top$ is constructed once from the forward operator and its exact adjoint. The weighted eigensystem is refreshed with the projected precision and reused between updates. For $m_b$ LR pixels, a dense per-band eigendecomposition has cubic arithmetic cost and quadratic LR storage. Spectral chunking and host-memory caching control storage of these factors while preserving the defining weighted operator.

\subsection{Terminal Output}
\label{app:terminal-output}
The stochastic transition in Eq.~\eqref{eq:reliability-transition}
is applied between consecutive positive-noise fitting stages.
At the final fitting stage, we retain the term ``sampling'' for
consistency with the unified likelihood--prior--sampling workflow,
but this terminal sampling is deterministic: no additional Gaussian
innovation is introduced, and the averaged endpoint is emitted directly.

For the full-grid formulation, after fitting at $t=1$, the terminal
sampling step gives
\[
u_{\mathrm{out}}=\overline u_1,
\]
and the restored image is
\[
\widehat x_{\mathrm{out}}
=
\operatorname{clip}\!\left(
\frac{u_{\mathrm{out}}+\ones_n}{2},\,0,\,1
\right).
\]
A selected reverse grid follows the same convention at its final
fitting stage $\tau_1$, with
$u_{\mathrm{out}}=\overline u_{\tau_1}$.
Thus, the final sampling block should be understood as deterministic
terminal emission.

\section{Analysis of Gaussian Projection and Diffusion Attenuation}
\label{app:information-proof}

This section follows the approximation analysis in Section~\ref{sec:path-recovery}: it first proves second-order invariance, then bounds the projection discrepancy, and finally establishes its attenuation by diffusion. Each comparison conditions on a fixed scene reference and fixed inferred statistics. This stagewise analysis is complemented by the history-dependent recovery results in Appendix~\ref{app:recovery}.

\subsection{Propagation of the Matched Moments}
\begin{proof}[Proof of Proposition~\ref{prop:second-order-invariance}]
By Eq.~\eqref{eq:residual-moments}, the residuals
$E\sim F_t^q$ and $E_{\mathrm G}\sim G_t^q$ have mean zero and covariance
$\mathsf D_t=\diagop(S_{i,t}^{\mathrm G})$.
Let $\xi$ be an independent standard Gaussian. For the fixed affine map in the proposition, define
$Z_f=a+LE+C\xi$ and $Z_g=a+LE_{\mathrm G}+C\xi$.
Both outputs have mean $a$ and covariance $L\mathsf D_tL^\top+CC^\top$. Therefore, for any fixed target $u$ and symmetric $Q\succeq0$,
\begin{equation}
 \begin{split}
 \mathbb E[(Z_f-u)^\top Q(Z_f-u)]
 &=(a-u)^\top Q(a-u)+\tr\{Q(L\mathsf D_tL^\top+CC^\top)\}\\
 &=\mathbb E[(Z_g-u)^\top Q(Z_g-u)].
 \end{split}
 \label{eq:quadratic-risk-invariance}
\end{equation}
Setting $Q=I_n$ proves Eq.~\eqref{eq:second-order-invariance}. Composition with another fixed affine reconstruction map preserves the identity.
\end{proof}

Since the two residual models share their covariance, they produce the same whitening matrix, singular values, active directions, and innovation covariance. Thus the conditional transition preserves their first- and second-order information at the fixed inference snapshot.

The same reasoning extends to repeated affine updates that reuse a measurement residual. For deterministic coefficients, a deterministic initial state $a_T$, and independent Gaussian innovations, consider
\[
 a_{t-1}=L_ta_t+B_tE+c_t+C_t\xi_t.
\]
Repeated substitution expresses every subsequent state as an affine function of the shared $E$ and the innovations. Replacing $E$ by its moment-matched Gaussian therefore preserves means, covariances, and quadratic risks, including the correlations induced by measurement reuse.

For a nonlinear reconstruction map $D(z)=Sz+b+r(z)$, the affine contribution remains explicit. Define
$R_{\mathrm{aff}}=\mathbb E\|SZ_f+b-u_0\|^2$,
$\zeta_f=(\mathbb E\|r(Z_f)\|^2)^{1/2}$, and
$\zeta_g=(\mathbb E\|r(Z_g)\|^2)^{1/2}$.
Expanding the squared errors and applying Cauchy--Schwarz gives
\begin{equation}
 \begin{split}
 \left|\mathbb E\|D(Z_f)-u_0\|^2
       -\mathbb E\|D(Z_g)-u_0\|^2\right|
 \leq 2\sqrt{R_{\mathrm{aff}}}(\zeta_f+\zeta_g)
       +\zeta_f^2+\zeta_g^2.
 \end{split}
 \label{eq:nonlinear-shape-remainder}
\end{equation}
Hence controlled nonlinear remainders translate the affine invariance into a quantitative reconstruction-risk comparison.

\subsection{Bound on the Projection Discrepancy}
\begin{proof}[Proof of Proposition~\ref{prop:projection-bound}]
Let the random conditional variance $\mathsf S_i$ equal $s_{n,i}$ in the ordinary state and $s_i(\omega)$ in the sparse state. Since
$\mathbb E\mathsf S_i=S_{i,t}^{\mathrm G}$, convexity of KL under mixing gives
\begin{equation}
 \begin{split}
 0\leq\varepsilon_{i,t}
 &\leq\mathbb E D_{\mathrm{KL}}\!\left(
       \Normal(0,\mathsf S_i)\Vert\Normal(0,S_{i,t}^{\mathrm G})\right)\\
 &=\tfrac12[\log S_{i,t}^{\mathrm G}-\mathbb E\log\mathsf S_i]
 =\mathcal B_{i,t},\\
 \mathcal B_{i,t}
 &=\tfrac12\left[\log S_{i,t}^{\mathrm G}
 -(1-r_{is})\log s_{n,i}
 -r_{is}\mathbb E_q\log s_i(\omega)\right].
 \end{split}
 \label{eq:gaussian-shape-bound}
\end{equation}
The Gaussian variance terms cancel after averaging over the mixture. Additivity of KL for product laws then gives
$D_{\mathrm{KL}}(F_t^q\Vert G_t^q)=\sum_i\varepsilon_{i,t}
\leq\sum_i\mathcal B_{i,t}$, proving Eq.~\eqref{eq:projection-error-bound}.
\end{proof}

The remaining one-dimensional log-scale expectation can be evaluated numerically under the inferred Gamma law. To interpret the bound, set
$\bar s_{s,i}=\mathbb E_qs_i(\omega)$ and
$\kappa_i=\bar s_{s,i}/s_{n,i}$. Then
\begin{equation}
 \begin{split}
 2\mathcal B_{i,t}
 ={}&\log(1-r_{is}+r_{is}\kappa_i)-r_{is}\log\kappa_i\\
 &+r_{is}\{\log\bar s_{s,i}-\mathbb E_q\log s_i(\omega)\}.
 \end{split}
 \label{eq:shape-bound-decomposition}
\end{equation}
The first line measures between-state variance contrast. It approaches zero when the variances coincide or when a state assignment becomes certain with bounded variance contrast. The second line measures scale dispersion within the sparse state. Together, the terms identify how state uncertainty and conditional scale variability contribute to the projection discrepancy.

For $q(\omega)=\GammaDist(a,b)$ with $a>1$, the within-state gap obeys
\begin{equation}
 0\leq\log\bar s_s-\mathbb E_q\log s(\omega)
 \leq\operatorname{digamma}(a)-\log(a-1).
 \label{eq:scale-gap-bound}
\end{equation}
To establish the upper bound, let $X=1/\omega$ and differentiate
$\log(c+v\mathbb EX)-\mathbb E\log(c+vX)$ with respect to $c\geq0$.
Convexity of the reciprocal makes the derivative nonpositive. At $c=0$, the gap equals
$\log\mathbb EX-\mathbb E\log X=\operatorname{digamma}(a)-\log(a-1)$.
Thus a larger dense-noise variance relative to the sparse contribution reduces the scale gap. For the inferred Gamma law, $a_\omega$ specifies the shape component of this bound, while $b_{\omega i}$ adapts the scale. Small state-variance contrast and controlled scale dispersion provide explicit regimes of small projection discrepancy.

The optimality of full-mixture moment matching can also be quantified relative to pooling statewise precisions. Define
\[
 \Lambda_{i,t}^{\mathrm{pool}}
 =(1-r_{is})/s_{n,i}+r_{is}/\bar s_{s,i}.
\]
Equation~\eqref{eq:projection-pythagoras} yields the excess KL
\begin{equation}
 \begin{gathered}
 D_{\mathrm{KL}}(f_{i,t}^q\Vert\Normal(0,1/\Lambda_{i,t}^{\mathrm{pool}}))
 -\varepsilon_{i,t}=\tfrac12(C_{i,t}^{\mathrm{pool}}-1-\log C_{i,t}^{\mathrm{pool}}),\\
 C_{i,t}^{\mathrm{pool}}=\Lambda_{i,t}^{\mathrm{pool}}S_{i,t}^{\mathrm G}
 =1+r_{is}(1-r_{is})\frac{(\kappa_i-1)^2}{\kappa_i}\geq1.
 \end{gathered}
 \label{eq:pool-excess}
\end{equation}
Accordingly, the full-mixture projection minimizes this Gaussian approximation error while retaining the aggregate variance.

\subsection{Diffusion Attenuation of Residual Shape}
\label{app:shape-proof}
\begin{proof}[Proof of Proposition~\ref{prop:shape-attenuation}]
For $0<\delta^2<\sigma^2$ and finite
$\varepsilon_{\mathrm{in}}=D_{\mathrm{KL}}(\mathcal L(E)\Vert\Normal(0,\delta^2))$,
the scalar entropy power is
\[
 N(E)=(2\pi e)^{-1}\exp(2\mathcal H(E))
      =\delta^2\exp(-2\varepsilon_{\mathrm{in}}).
\]
For an independent standard Gaussian $\xi$, the entropy-power inequality\footnote{S. Verd\'u and D. Guo, ``A Simple Proof of the Entropy-Power Inequality,'' \emph{IEEE Transactions on Information Theory}, 52(5), pp. 2165--2166, 2006. DOI \url{https://doi.org/10.1109/TIT.2006.872978}.} gives
\[
 N(E+\sqrt{\sigma^2-\delta^2}\,\xi)
 \geq\delta^2e^{-2\varepsilon_{\mathrm{in}}}+\sigma^2-\delta^2.
\]
The output variance is $\sigma^2$. Writing $a=\delta^2/\sigma^2\in(0,1)$, its Gaussian entropy deficit satisfies
\begin{equation}
 \begin{split}
 \varepsilon_{\mathrm{out}}
 &\leq-\tfrac12\log(1-a+ae^{-2\varepsilon_{\mathrm{in}}})\\
 &\leq a\varepsilon_{\mathrm{in}}
 =\frac{\delta^2}{\sigma^2}\varepsilon_{\mathrm{in}}.
 \end{split}
 \label{eq:entropy-contraction-sharp}
\end{equation}
The second inequality follows from
$1-a+ae^{-2\varepsilon_{\mathrm{in}}}\geq e^{-2a\varepsilon_{\mathrm{in}}}$.
This proves Eq.~\eqref{eq:shape-attenuation}. The zero-variance case reduces to an exactly Gaussian output.
\end{proof}

Consequently, each active scalar channel contracts its residual shape discrepancy by a factor bounded by $\delta_{j,t}^2/\sigma_{t-1}^2$. The reduction strengthens as the observation variance becomes smaller relative to the target diffusion variance. Endpoint-centered directions propagate the estimated endpoint with Gaussian innovation, while the history-dependent analysis in Appendix~\ref{app:recovery} tracks their inherited error across refreshed inference snapshots.

A joint comparison additionally retains dependence among transformed residual coordinates. Let $B_{m,t}^q$ and $B_{m,t}^{\mathrm G}$ be the auxiliary transition laws formed from $F_t^q$ and $G_t^q$, respectively, with the same fixed endpoint $m$ and the moment-matched channel construction. Data processing through the shared affine-plus-Gaussian kernel gives
\begin{equation}
 \varepsilon_t^{\mathrm{bridge}}
 :=D_{\mathrm{KL}}(B_{m,t}^q\Vert B_{m,t}^{\mathrm G})
 \leq\sum_i\varepsilon_{i,t}\leq\sum_i\mathcal B_{i,t}.
 \label{eq:bridge-shape-bound}
\end{equation}
Their shared mean and covariance from Eq.~\eqref{eq:regenerated-bridge-moments} also imply
\begin{equation}
 D_{\mathrm{KL}}(B_{m,t}^q\Vert\Normal(u_0,\sigma_{t-1}^2I_n))
 =\varepsilon_t^{\mathrm{bridge}}
   +\frac{\|M_t(m-u_0)\|^2}{2\sigma_{t-1}^2}.
 \label{eq:joint-bridge-bound}
\end{equation}
This identity follows by subtracting the Gaussian log densities and using the matched moments. It separates the residual-shape contribution from the endpoint-mean contribution.

For a common fixed reconstruction map $D$ with output in $[-1,1]^n$, define
$\ell(v)=n^{-1}\|D(v)-u_0\|^2\in[0,4]$.
Pinsker's inequality gives
\begin{equation}
 \left|\mathbb E_{B_{m,t}^q}\ell
       -\mathbb E_{B_{m,t}^{\mathrm G}}\ell\right|
 \leq4\min\left\{1,\sqrt{\varepsilon_t^{\mathrm{bridge}}/2}\right\}.
 \label{eq:bounded-restoration-comparison}
\end{equation}
Thus the joint discrepancy controls normalized reconstruction-risk differences for both affine and nonlinear maps in this fixed-snapshot comparison. In radiometric coordinates $[0,1]^n$, the factor four becomes one.

\subsection{Latent Inference and Fixed-Observation Likelihood Comparisons}
Let $\varepsilon_t^{\mathrm{VI}}$ denote the latent KL in Eq.~\eqref{eq:observation-identity}. Marginalize the exact latent posterior and its variational approximation to their state and scale variables, then apply the same residual-generation kernel. Denote the resulting laws by $F_t^{\mathrm{post}}$ and $F_t^q$. Data processing, the triangle inequality for total variation, and Pinsker's inequality yield
\begin{equation}
 \begin{gathered}
 D_{\mathrm{KL}}(F_t^q\Vert F_t^{\mathrm{post}})\leq\varepsilon_t^{\mathrm{VI}},\\
 \operatorname{TV}(F_t^{\mathrm{post}},G_t^q)
 \leq\sqrt{\varepsilon_t^{\mathrm{VI}}/2}
       +\sqrt{\tfrac12\sum_i\varepsilon_{i,t}}.
 \end{gathered}
 \label{eq:vi-plus-projection}
\end{equation}
All laws use the same reference and parameter values. Hence this bound separates the contribution of latent approximation from that of Gaussian projection.

The original observation model has residual density
\[
 f_i^{\mathrm{obs}}(e)
 =(1-\pi_s)\Normal(e\mid0,s_{n,i})
 +\pi_s\mathbb E_{\omega\sim\GammaDist(\nu/2,\nu/2)}
                  \Normal(e\mid0,s_i(\omega)).
\]
With $g_{i,t}=\Normal(0,S_{i,t}^{\mathrm G})$ and $\nu>2$, mixture convexity gives
\[
 D_{\mathrm{KL}}(f_i^{\mathrm{obs}}\Vert g_{i,t})
 \leq\frac{1-\pi_s}{2}\varphi(\Lambda_{i,t}s_{n,i})
   +\frac{\pi_s}{2}\mathbb E_{p(\omega)}
      \varphi(\Lambda_{i,t}s_i(\omega)),
 \qquad \varphi(a)=a-1-\log a.
\]
The condition $\nu>2$ ensures the prior residual variance used in this comparison is finite.

For a fixed observed image, a likelihood-ratio certificate provides a complementary characterization. On a compact feasible set $\mathcal U$, use a common proper scene prior and fix either residual likelihood $f$ above together with the projected likelihood $g$. Define
\[
 L_y(u)=\sum_i\log
 \frac{f_i(y_i-h_i^\top(u+\ones_n)/2)}
      {g_i(y_i-h_i^\top(u+\ones_n)/2)},\qquad
 \epsilon_y=\sup_{u\in\mathcal U}L_y(u)-\inf_{u\in\mathcal U}L_y(u).
\]
When $\epsilon_y$ is finite, the corresponding normalized scene distributions $\Pi_f$ and $\Pi_g$ satisfy
\begin{equation}
 e^{-\epsilon_y}\leq\frac{d\Pi_f}{d\Pi_g}\leq e^{\epsilon_y},\qquad
 \max\{D_{\mathrm{KL}}(\Pi_f\Vert\Pi_g),
        D_{\mathrm{KL}}(\Pi_g\Vert\Pi_f)\}\leq\epsilon_y.
 \label{eq:fixed-y-certificate}
\end{equation}
Indeed,
$d\Pi_f/d\Pi_g=e^{L_y}/\mathbb E_{\Pi_g}e^{L_y}$,
and the denominator lies between the minimum and maximum of $e^{L_y}$. This certificate quantifies the effect of the frozen likelihood choice at the acquired observation. The implemented sampler is characterized directly by the conditional identities in Appendix~\ref{app:bridge-proof} and the adaptive-path identity in Appendix~\ref{app:alternating-proof}.

\section{Analysis of the Sampled Endpoint-Fitting Objective}
\label{app:fitting-proof}

We next follow the restoration-mechanism analysis in Section~\ref{sec:path-recovery}. The conditional transition supplies a fitting target with two complementary components: measurement consistency in active directions and endpoint continuity in the remaining directions. Structural and physical penalties then regularize the fitted scene.

\subsection{Expected Objective Induced by the Conditional Transition}
Multiplying Eq.~\eqref{eq:scene-objective} at timestep $t-1$ by
$\lambda_{t-1}^{\mathrm{fit}}=n\sigma_{t-1}^2/2$ gives the equivalent minimization objective
\begin{equation}
 \mathcal F_{t-1}(\Theta,v)
 =\tfrac12\|\widehat u_{t-1}(\Theta)-v\|^2
  +\lambda_{t-1}^{\mathrm{fit}}\mathcal P_{t-1}(\Theta).
 \label{eq:scaled-fit}
\end{equation}
This positive rescaling exposes the data-fitting geometry. Numerical optimization uses the original scale of $\mathcal J_{t-1}$.

\begin{proof}[Proof of Proposition~\ref{prop:fitting-decomposition}]
Fix the candidate $F=\widehat u_{t-1}(\Theta)$ and the penalty coefficients before drawing $\xi_t$. In the basis $V_t$, the active coordinates of $v_{t-1}$ have mean $\check y_{j,t}^{\dagger}$ and variance $\sigma_{t-1}^2-\delta_{j,t}^2$. The complementary coordinates have mean $\overline u_{j,t}^V$ and variance $\sigma_{t-1}^2$. Applying
$\mathbb E(a-Z)^2=(a-\mathbb EZ)^2+\operatorname{Var}(Z)$
coordinatewise gives Eq.~\eqref{eq:observable-objective}. Equivalently, Eq.~\eqref{eq:compact-transition} yields
\begin{equation}
 \begin{split}
 \mathbb E_{\xi_t}\mathcal F_{t-1}(\Theta,v_{t-1})
 ={}&\tfrac12\|O_tF-u_t^{\mathrm{data}}\|^2
     +\tfrac12\|M_t(F-\overline u_t)\|^2\\
 &+\lambda_{t-1}^{\mathrm{fit}}\mathcal P_{t-1}(\Theta)
     +\tfrac12\tr\Gamma_t.
 \end{split}
 \label{eq:app-observable-objective}
\end{equation}
The orthogonal decomposition $O_t+M_t=I_n$ separates measurement consistency from endpoint continuity, and the trace term collects the sampling variance.
\end{proof}

The expected objective therefore identifies how each source of information enters fitting. For a realized sampled loss, the innovation remains part of the fitting target. Appendix~\ref{app:recovery} carries that innovation through the local response and includes subsequent confidence refreshes and parameter updates in the finite-fitting discrepancy.

\subsection{Stochastic Proximal Interpretation on an Affine Model}
Consider a fixed affine representation $F(a)=c+Za$ with $Z^\top Z=I_d$, and suppose $\overline u_t=c+Za_t$. Let the penalty restricted to these coordinates, $\mathcal P_{t-1}(a)$, be proper, closed, and convex. Define
\[
 \ell_t(a)=\tfrac12\|O_t(c+Za)-u_t^{\mathrm{data}}\|^2,
 \qquad \zeta_t=Z^\top\Gamma_t^{1/2}\xi_t.
\]
Completing the square shows that the exact minimizer of the sampled objective is
\begin{equation}
 a_{t-1}^{\mathrm{prox}}
 =\operatorname{prox}_{\lambda_{t-1}^{\mathrm{fit}}\mathcal P_{t-1}}
  (a_t-\nabla\ell_t(a_t)+\zeta_t).
 \label{eq:stochastic-prox}
\end{equation}
Indeed,
$Z^\top(v_{t-1}-c)=a_t-\nabla\ell_t(a_t)+\zeta_t$.
Moreover, $\nabla^2\ell_t=Z^\top O_tZ\preceq I_d$, so the zero-innovation specialization is a unit-step proximal-gradient update. This affine formulation exposes the stochastic correction underlying sampled fitting. The next section extends the analysis to the endpoint returned by finite nonlinear optimization through an explicit local-fit certificate.

\section{Recovery of the Computed Endpoints}
\label{app:recovery}

This section derives the endpoint-error recurrence in Eq.~\eqref{eq:endpoint-error-recurrence} and its finite-horizon consequence. The argument proceeds from a local regularized response to a certificate for the computed nonlinear fit, then combines measurement--regularizer complementarity with endpoint averaging. Finally, an adaptive-path identity connects endpoint accuracy to conditional transition accuracy.

\subsection{Local Regularized Response and Noise Filtering}
At a regular fixed-rank snapshot, the tangent space of a centered rank-$r$ matrix in $\mathbb R^{N\times B}$ has dimension $r(N+B-r)$. A free spectral bias adds at most $B$ directions. Thus a local orthonormal image basis $Z_t\in\mathbb R^{n\times d_t}$ can be chosen with
\[
 d_t\leq\min\{n,r(N+B-r)+B\},\qquad
 r\leq\min(R_s,R_\lambda).
\]
A regular fixed-rank chart provides this dimension reduction. At a rank-changing point, the same response analysis applies with a larger comparison subspace, including the full image space.

Before drawing $\xi_t$, fix an affine comparison chart $c_t+Z_ta$, with $Z_t^\top Z_t=I_{d_t}$, and a quadratic comparison penalty
$a^\top\Omega_ta/2+\bm\ell_t^\top a$, where $\Omega_t\succeq0$.
For $\lambda=\lambda_{t-1}^{\mathrm{fit}}>0$, define
\begin{equation}
 \begin{gathered}
 \mathsf K_t=I_{d_t}+\lambda\Omega_t,\qquad
 \mathsf S_t=Z_t\mathsf K_t^{-1}Z_t^\top,\\
 D_t^{\mathrm{lin}}(v)
 =c_t+Z_t\mathsf K_t^{-1}
       [Z_t^\top(v-c_t)-\lambda\bm\ell_t].
 \end{gathered}
 \label{eq:local-fit}
\end{equation}
This is the unique fitted output for the chosen local quadratic model. Its effective noise dimension is
$d_{\mathrm{eff},t}=\tr(\mathsf S_t^2)=\tr(\mathsf K_t^{-2})\leq d_t$.

For fixed $h$ and independent centered noise with covariance $\Sigma$, direct expansion gives
\begin{equation}
 \begin{split}
 \mathbb E\|D_t^{\mathrm{lin}}(u_0+h+\epsilon)-u_0\|^2
 &=\|\mathsf S_th+b_t^{\mathrm{mod}}\|^2
   +\tr(\mathsf S_t\Sigma\mathsf S_t),\\
 b_t^{\mathrm{mod}}&=D_t^{\mathrm{lin}}(u_0)-u_0.
 \end{split}
 \label{eq:local-noise-risk}
\end{equation}
When $\Sigma\preceq\sigma^2I_n$, the fresh-noise contribution is bounded by
$\sigma^2d_{\mathrm{eff},t}$. In particular, a lower-dimensional regularized response filters the innovation energy. If
$u_0=c_t+Z_ta_t^{\mathrm{clean}}+r_t^0$ with $Z_t^\top r_t^0=0$, then
\[
 b_t^{\mathrm{mod}}
 =-r_t^0-\lambda Z_t\mathsf K_t^{-1}
                   (\Omega_ta_t^{\mathrm{clean}}+\bm\ell_t).
\]
The two terms explicitly identify representation error and regularization bias.

\subsection{A Certificate for Finite Nonlinear Fitting}
For the endpoint $\widehat u_{t-1}$ returned by the actual optimizer, define
\[
 \begin{gathered}
 \widehat a=Z_t^\top(\widehat u_{t-1}-c_t),\qquad
 r^\perp=(I_n-Z_tZ_t^\top)(\widehat u_{t-1}-c_t),\\
 s^{\mathrm{fit}}
 =\mathsf K_t\widehat a-Z_t^\top(v_{t-1}-c_t)+\lambda\bm\ell_t.
 \end{gathered}
\]
Subtracting the comparison normal equation yields
\begin{equation}
 \begin{gathered}
 \widehat u_{t-1}=D_t^{\mathrm{lin}}(v_{t-1})
                     +\varepsilon_{t-1}^{\mathrm{fit}},\qquad
 \varepsilon_{t-1}^{\mathrm{fit}}
 =r^\perp+Z_t\mathsf K_t^{-1}s^{\mathrm{fit}},\\
 \|\varepsilon_{t-1}^{\mathrm{fit}}\|^2
 =\|r^\perp\|^2+\|\mathsf K_t^{-1}s^{\mathrm{fit}}\|^2.
 \end{gathered}
 \label{eq:fit-certificate}
\end{equation}
This identity characterizes every returned endpoint relative to the selected local response. The orthogonal component records movement beyond the comparison subspace, while the normal-equation residual records the discrepancy within it. Both quantities are evaluable from the output and the chosen comparison model.

Sufficient conditions for a small certificate can be stated through a smooth normal-graph chart
$F(a)=c_t+Z_ta+r(a)$ with
$Z_t^\top r(a)=0$, $r(0)=Dr(0)=0$, and $\|D^2r\|\leq L_F$.
Then $\|r(a)\|\leq L_F\|a\|^2/2$. Suppose the restricted penalty satisfies
$\|\nabla\mathcal P(a)-(\Omega_ta+\bm\ell_t)\|
\leq L_R\|a\|^2/2$.
If $g$ is the attained gradient of the scaled fitting objective in these coordinates, differentiation gives
\[
 \|s^{\mathrm{fit}}\|
 \leq\|g\|+L_F\|a\|\,\|F(a)-v_{t-1}\|
                  +\tfrac{\lambda L_R}{2}\|a\|^2.
\]
Thus controlled chart displacement, bounded curvature, and a small attained gradient provide a quantitative route to a small finite-fitting discrepancy.

\subsection{Complementarity of Measurements and Regularization}
Let $\mathsf G_t=Z_t^\top O_tZ_t$ and
$q_t^{\mathrm c}=\|\mathsf S_tM_t\|_2$.
Since $M_t$ is an orthogonal projector,
\begin{equation}
 (q_t^{\mathrm c})^2
 =\lambda_{\max}\!\left\{
 \mathsf K_t^{-1}(I_{d_t}-\mathsf G_t)\mathsf K_t^{-1}\right\}
 \leq1.
 \label{eq:local-contraction}
\end{equation}
For $\lambda>0$, equality occurs precisely when a nonzero vector is preserved by both contractions
$\mathsf K_t^{-1}$ and $(I_{d_t}-\mathsf G_t)^{1/2}$.
Such a vector lies in $\ker(\Omega_t)\cap\ker(\mathsf G_t)$, and every vector in that common kernel attains norm one. Finite-dimensional compactness therefore gives
\begin{equation}
 q_t^{\mathrm c}<1
 \quad\Longleftrightarrow\quad
 \ker(Z_t^\top O_tZ_t)\cap\ker(\Omega_t)=\{0\}.
 \label{eq:complementarity}
\end{equation}
For $\lambda=0$, the corresponding condition is $\mathsf G_t\succ0$.
The complementarity condition states that each local error direction is constrained by active measurements, regularization, or both. In particular, measurements can constrain constant temporal modes that the curvature penalty preserves.

At a fixed snapshot, consider the regularized observed-data objective
\[
 \Phi_t(a)=\tfrac12\|O_t(c_t+Z_ta)-u_t^{\mathrm{data}}\|^2
       +\lambda(\tfrac12a^\top\Omega_ta+\bm\ell_t^\top a).
\]
Under complementarity, $\mathsf G_t+\lambda\Omega_t\succ0$, and its unique minimizer is
\begin{equation}
 a^\dagger=(\mathsf G_t+\lambda\Omega_t)^{-1}
              (b_t^{\mathrm{data}}-\lambda\bm\ell_t),\qquad
 b_t^{\mathrm{data}}=Z_t^\top(u_t^{\mathrm{data}}-O_tc_t).
 \label{eq:local-target}
\end{equation}
For repeated exact affine fits with this fixed snapshot, fixed covariance $\Gamma$, and fixed averaging weight $\gamma\in(0,1]$, let $a^{(j)}$ denote the averaged coefficient after $j$ fits. Then
\[
 \begin{split}
 a^{(j+1)}-a^\dagger
 ={}&[(1-\gamma)I_{d_t}
       +\gamma\mathsf K_t^{-1}(I_{d_t}-\mathsf G_t)]
       (a^{(j)}-a^\dagger)\\
 &+\gamma\mathsf K_t^{-1}Z_t^\top\Gamma^{1/2}\xi^{(j)}.
 \end{split}
\]
The linear response has norm at most
$\rho=1-\gamma+\gamma q_t^{\mathrm c}<1$.
Independence and zero mean of the fresh innovations therefore yield
\[
 \begin{split}
 \mathbb E\|a^{(L)}-a^\dagger\|^2
 \leq{}&\rho^{2L}\mathbb E\|a^{(0)}-a^\dagger\|^2\\
 &+\gamma^2\tr(\mathsf K_t^{-1}Z_t^\top\Gamma Z_t\mathsf K_t^{-1})
  \frac{1-\rho^{2L}}{1-\rho^2}.
 \end{split}
\]
If $u_0=c_t+Z_ta_t^{\mathrm{clean}}$ and
$u_t^{\mathrm{data}}=O_tu_0+n_t$, the regularized target has bias
\begin{equation}
 a^\dagger-a_t^{\mathrm{clean}}
 =(\mathsf G_t+\lambda\Omega_t)^{-1}
 [Z_t^\top n_t-\lambda(\Omega_ta_t^{\mathrm{clean}}+\bm\ell_t)].
 \label{eq:target-bias}
\end{equation}
Together, these equations quantify contraction toward the regularized data target and the measurement and regularization terms governing its distance to the clean image.

\subsection{Adaptive Endpoints and the Finite-Horizon Bound}
Let $h_t$ collect the reverse history, optimizer state, inferred
statistics, and endpoint-averaging state available before the fresh
draw $\xi_t$. Choose the comparison quantities above from this history.
Let $J_{t-1}\geq1$ be the scheduled number of EMA calls at stage $t-1$,
known from $h_t$, and set
$\gamma_t=1-\beta_{\mathrm{EMA}}^{J_{t-1}}\in(0,1]$.
Write $\widehat u_{t-1}$ for the final fitted endpoint and define the
aggregate output correction by
\[
 c_{t-1}^{\mathrm{out}}
 :=\overline u_{t-1}-(1-\gamma_t)\overline u_t
   -\gamma_t\widehat u_{t-1}.
\]
This correction includes the contribution of intermediate fitted
endpoints in multiple EMA calls, all clipping operations, and any
task-specific spectral proximal processing in
Appendix~\ref{app:tucker-details}. It also accounts for any difference
between the stored EMA state and the emitted endpoint. Define
\[
 \varepsilon_{t-1}:=\varepsilon_{t-1}^{\mathrm{fit}}
                   +c_{t-1}^{\mathrm{out}}/\gamma_t.
\]
Combining this definition with Eqs.~\eqref{eq:compact-transition}
and~\eqref{eq:fit-certificate} gives the exact error identity
\begin{equation}
 \begin{split}
 e_{t-1}={}&[(1-\gamma_t)I_n+\gamma_t\mathsf S_tM_t]e_t
       +\gamma_t(\mathsf S_tn_t+b_t^{\mathrm{mod}})\\
 &+\gamma_t\mathsf S_t\Gamma_t^{1/2}\xi_t
       +\gamma_t\varepsilon_{t-1},
 \qquad e_t=\overline u_t-u_0.
 \end{split}
 \label{eq:computed-error-identity}
\end{equation}
The discrepancy $\varepsilon_{t-1}$ incorporates the realized nonlinear
fit, refreshed confidence weights, and the aggregate output correction
above; it need not be independent of $\xi_t$. Define
$\zeta_t=(\mathbb E[\|\varepsilon_{t-1}\|^2\mid h_t])^{1/2}$.
Conditional Minkowski and the covariance bound give
\begin{equation}
 \begin{split}
 (\mathbb E[\|e_{t-1}\|^2\mid h_t])^{1/2}
 \leq{}&(1-\gamma_t+\gamma_tq_t^{\mathrm c})\|e_t\|\\
 &+\gamma_t\bigl(\|\mathsf S_tn_t\|+\|b_t^{\mathrm{mod}}\|
        +\sigma_{t-1}\sqrt{d_{\mathrm{eff},t}}+\zeta_t\bigr).
 \end{split}
 \label{eq:computed-error-bound}
\end{equation}
This conditional bound retains the joint dependence of fitting and sampling through $\zeta_t$.

\begin{proposition}[Finite-horizon recovery of the computed endpoints]
\label{prop:computed-recovery}
Assume that the comparison quantities are measurable from $h_t$ and that the displayed second moments are finite. Let deterministic $\rho_t\in[0,1]$ satisfy
$1-\gamma_t+\gamma_tq_t^{\mathrm c}\leq\rho_t$ almost surely, and choose deterministic $\eta_t\geq0$ such that
\begin{equation}
 \eta_t\geq
 \left\|\gamma_t\bigl(\|\mathsf S_tn_t\|+\|b_t^{\mathrm{mod}}\|
       +\sigma_{t-1}\sqrt{d_{\mathrm{eff},t}}+\zeta_t\bigr)\right\|_{L^2(P)}.
 \label{eq:perturbation-budget}
\end{equation}
Then the root-mean-square endpoint error from the main text,
$\mathcal E_t=(\mathbb E\|\overline u_t-u_0\|^2)^{1/2}$, satisfies
\[
 \mathcal E_{t-1}\leq\rho_t\mathcal E_t+\eta_t.
\]
For a full-grid trajectory from $T$ to $r$, where $1\leq r<T$,
\begin{equation}
 \mathcal E_r\leq
 \left(\prod_{j=r+1}^{T}\rho_j\right)\mathcal E_T
 +\sum_{i=r+1}^{T}
       \left(\prod_{j=r+1}^{i-1}\rho_j\right)\eta_i,
 \label{eq:app-finite-recovery}
\end{equation}
with empty products equal to one.
\end{proposition}
\begin{proof}
Taking total $L^2$ norms in Eq.~\eqref{eq:computed-error-bound}, applying the deterministic coefficient bound, and using Minkowski yields the one-step recurrence in Eq.~\eqref{eq:endpoint-error-recurrence}. Iterating it in reverse-time order gives Eq.~\eqref{eq:app-finite-recovery}.
\end{proof}

A uniform complementarity margin supplies a deterministic strict contraction factor. Specifically,
$q_t^{\mathrm c}\leq\overline q_t<1$ and
$\gamma_t\geq\underline\gamma_t>0$ imply
$\rho_t=1-\underline\gamma_t(1-\overline q_t)<1$.
Under $\rho_t\leq\rho<1$ and $\eta_t\leq\eta$, the finite-horizon bound becomes
\begin{equation}
 \mathcal E_{T-L}
 \leq\rho^L\mathcal E_T+\frac{1-\rho^L}{1-\rho}\eta,
 \qquad 1\leq L\leq T-1.
 \label{eq:uniform-recovery}
\end{equation}
Thus repeated sampling and fitting suppress inherited endpoint error geometrically, while the explicit perturbation budget controls the accumulated measurement, model, innovation, and finite-fitting contributions. Across an asymptotic sequence of fitting cycles with the same uniform contraction and perturbations tending to zero, the recurrence yields mean-square endpoint convergence.

The recurrence also covers a nonexpansive tail. If its stages satisfy $\rho_t\leq1$, then for $r<r_0$,
\[
 \mathcal E_r\leq\mathcal E_{r_0}+\sum_{t=r+1}^{r_0}\eta_t.
\]
This form controls the tail by its entering error and remaining perturbation budget, including stages governed primarily by the endpoint prior. Returning to radiometric coordinates scales squared endpoint error by $1/4$. Projection onto $[0,1]^n$ further preserves or reduces Euclidean error to $x_0$.

\subsection{Endpoint Error Along the Adaptive Sampling Path}
\label{app:alternating-proof}
Fix the acquired observation $y$ and use $u_0$ as the clean reference. At a common history $h_t$, let $\kappa_t$ be the implemented Gaussian kernel in Eq.~\eqref{eq:compact-transition}, and let $\kappa_t^\star$ replace its endpoint $\overline u_t$ by $u_0$. The paired kernels share the observation basis, active set, and innovation covariance. This comparison isolates endpoint substitution while retaining the observation-inference and channel-construction rules.

Let $\chi$ collect initialization and auxiliary optimizer randomness, and let $\mu$ be the common initial law of $(\chi,v_T)$. For a positive-noise prefix ending at $r\geq1$, define
\begin{equation}
 \begin{split}
 P_{r:T}(d\chi,dv_{r:T})
 &=\mu(d\chi,dv_T)\prod_{t=r+1}^{T}\kappa_t(dv_{t-1}\mid h_t),\\
 P_{r:T}^\star(d\chi,dv_{r:T})
 &=\mu(d\chi,dv_T)\prod_{t=r+1}^{T}\kappa_t^\star(dv_{t-1}\mid h_t).
 \end{split}
 \label{eq:app-path-laws}
\end{equation}
The products are evaluated in reverse-time order, and each process applies the same update rules to its own history.

\begin{proposition}[Endpoint error in the adaptive path]
\label{prop:adaptive-transition}
For measurable finite endpoints on a positive-noise prefix,
\begin{equation}
 \begin{gathered}
 D_{\mathrm{KL}}(\kappa_t\Vert\kappa_t^\star)
 =\frac{\|M_t(\overline u_t-u_0)\|^2}{2\sigma_{t-1}^2},\\
 \mathcal D_{r:T}:=D_{\mathrm{KL}}(P_{r:T}\Vert P_{r:T}^\star)
 =\sum_{t=r+1}^{T}\mathbb E_P
   \frac{\|M_t(\overline u_t-u_0)\|^2}{2\sigma_{t-1}^2}.
 \end{gathered}
 \label{eq:adaptive-path-kl}
\end{equation}
The identities hold in the extended nonnegative sense, and finite weighted moments give finite path KL.
\end{proposition}
\begin{proof}
The paired kernels coincide on the observation-centered subspace. On its orthogonal complement, their means differ by $M_te_t$ and their shared covariance is $\sigma_{t-1}^2I$. The equal-covariance Gaussian KL formula gives the first identity. Taking the log likelihood ratio of Eq.~\eqref{eq:app-path-laws} and its expectation under $P$ gives the second by the conditional KL chain rule.
\end{proof}

In particular, the endpoint-error bounds above give
\[
 \mathcal D_{r:T}\leq\sum_{t=r+1}^{T}
                   \frac{\mathcal E_t^2}{2\sigma_{t-1}^2}.
\]
Thus the noise-scaled endpoint-error budget directly controls path accuracy. A vanishing sum gives vanishing path KL; at an individual shrinking-noise step,
$\mathbb E\|M_te_t\|^2=o(\sigma_{t-1}^2)$ is a sufficient rate. The deterministic terminal comparison is characterized by endpoint distance: conditional on the history, $W_2^2(\delta_{\overline u_1},\delta_{u_0})=\|\overline u_1-u_0\|^2$ in normalized coordinates, where $\delta_a$ denotes a point mass at $a$.

\section{Datasets and Degradation Protocol}
\label{app:protocol}

Following the experimental setup in Section~\ref{sec:experiments}, this section specifies preprocessing, complex-noise synthesis, and task-specific observations. The same realized degradation is supplied to every competing method within each experiment.

\subsection{Datasets and Preprocessing}
The evaluation uses central crops of $256\times256$ for Chikusei and Pavia University and $128\times128$ for Houston 2018~\citep{Yokoya2016Chikusei,Huang2009Pavia,Xu2019Houston}. Each HSI is linearly normalized to $[0,1]$. For pansharpening, bands in the $350$--$1035$ nm range are retained to match the support of the PAN spectral response.

\subsection{Complex-Noise Synthesis}
Let $X_{0,b}$ denote clean band $b$ and let
$P_b=N^{-1}\|X_{0,b}\|_F^2$ be its signal power, where $N=N_hN_w$.
The dense component is sampled as
$\epsilon_b^{\mathrm{syn}}\sim\Normal(0,\sigma_b^2I_N)$, with
$\mathrm{SNR}_b\sim\mathcal U(1,1.2)$ dB and
$\sigma_b^2=P_b/10^{\mathrm{SNR}_b/10}$.
A random permutation of the interior bands assigns approximately $30\%$ to stripe corruption, $30\%$ to dead lines, and $30\%$ to impulse corruption. The remaining bands contain the dense component.

For a stripe-corrupted band, $10+\lceil20U\rceil$ sampled columns receive offsets drawn uniformly from $[-0.25,0.25]$. For a dead-line band, $5+\lceil10U\rceil$ sampled columns are set to zero. Each count uses a draw $U\sim\mathcal U(0,1)$. For impulse corruption, a fraction drawn from $\mathcal U(0.1,0.3)$ is replaced by zeros and ones with equal probability. The degradation-generation seed is 2025. These perturbations combine dense noise with spatially structured and impulsive defects. The two-factor model in Section~\ref{sec:likelihood} adapts to their local amplitudes and scales through its inferred sparse-state probabilities and scale distributions.

Using this complex-noise process, we construct the
task-specific observations as follows.

Denoising applies the complex-noise process to the complete HSI. Missing-band restoration removes a uniformly sampled subset of $\lceil0.25B\rceil$ distinct bands and applies complex noise to the acquired bands. The resulting observation operators are given in Appendix~\ref{app:tasks}.

For blind noisy pansharpening, the PAN image is generated by interpolating the IKONOS response at the retained wavelengths, clipping negative response values, and normalizing the weights. The LR HSI is generated with a bandwise $41\times41$ MTF filter using $G_{\mathrm{Nyq}}=0.3$, followed by bicubic downsampling by a factor of four. Complex noise is then added to the LR observation~\citep{Wald1997,Yokoya2017Fusion}. The generating PAN response is reserved for observation synthesis. During restoration, the spatial blur and downsampling operator is known, while the PAN response and its calibration are estimated from the observed LR--PAN pair through the physical constraints in Appendix~\ref{app:physical-losses}.

\section{Implementation Details and Reproducibility}
\label{app:implementation}

This section specifies the numerical settings and parameters used in the restoration experiments. All tasks share the terminal-centered cosine model, variational observation
inference, and Gaussian-channel transition. The ranks, loss coefficients, and optimization schedules used in each experiment are listed below.

\subsection{Reference Settings and Reverse-Grid Indexing}
The reference forward process uses $T=3000$ steps with linearly spaced variances from $10^{-4}$ to $5\times10^{-3}$. The corruption model uses Student-$t$ degrees of freedom $\nu=4$, default mixture-prior center $\pi_0=(0.94,0.06)$, default concentration $\kappa_0=64$, and noise-prior parameters $a_0=2$, $b_0=10^{-4}$. The reference scene-optimization learning rate is $5\times10^{-4}$, and the reference ranks are
$(R_s,R_\lambda,R_{\mathrm{temp}})=(16,6,3)$.
Sampling follows the fully stochastic two-branch transition in Eq.~\eqref{eq:reliability-transition}. The released Pavia University denoising and Houston 2018
missing-band examples set $\kappa_0=N_hN_wB$, giving
$256\times256\times103$ and $128\times128\times48$,
respectively, where $B$ denotes the full spectral band count
before band removal.

The derivations above use the full-grid order $t=T,\ldots,1$. For a selected reverse grid, write its diffusion timesteps as
$1\leq\tau_1<\cdots<\tau_K\leq T$; execution proceeds from $\tau_K$ to $\tau_1$.
At stage $j\geq2$, the transition maps $u_{\tau_j}$ to $u_{\tau_{j-1}}$ and uses target scale $\sigma_{\tau_{j-1}}$. The temporal dictionary uses the actual number of fitting stages $K$: Eq.~\eqref{eq:temporal-core} is evaluated with $(T,t)$ replaced by $(K,j)$. Similarly, the stage-based progress is
$p_j^{\mathrm{grid}}=(K-j)/(K-1)$ for $K>1$.
This convention ties the diffusion variance to the selected diffusion time and the temporal prior to the executed fitting grid.

Uniform reverse grids are constructed either with the requested number of stages or with an integer stride. For integer-stride sampling, $K$ denotes the number of selected timesteps. The implementation uses zero-based diffusion-array indices, so array index $\tau_j-1$ corresponds to diffusion timestep $\tau_j$.

\subsection{Projected Precision and Measurement Confidence}
At each observation-refresh stage, the variational state and scale moments determine the precision of acquired measurement $i$:
\[
 \Lambda_{i,t}
 =\left(
   \tau_{b(i)}^{-1}
   +r_{is}v_{b(i)}\frac{b_{\omega i}}{a_\omega-1}
  \right)^{-1},
 \qquad a_\omega=(\nu+1)/2>1.
\]
The conditional sampler uses $\mathsf W_t=\diagop(\Lambda_t)/4$ to construct the Gaussian observation channels in Eq.~\eqref{eq:weighted-svd}. Endpoint fitting uses the dimensionless confidence $R_{i,t}=\Lambda_{i,t}/\tau_{b(i)}$ defined in Appendix~\ref{app:tucker-details}. The inferred moments and confidence are detached during endpoint optimization, and the observation statistics and channels are reused between scheduled refreshes. For missing-band restoration, inference is restricted to acquired measurements, and image-grid precision and confidence arrays contain zeros at missing bands.

Numerical evaluation bounds the mixture variance, dense-noise precision, and positive observation precisions to $[\epsilon,\epsilon^{-1}]$, with $\epsilon=10^{-6}$. The sparse-scale variance has a lower bound of $10^{-5}$, and the evaluated confidence ratios are restricted to $[0,1]$.

\subsection{Parameter Settings}
\label{app:parameter-settings}

Tables~\ref{tab:model-parameter-settings} and
\ref{tab:loss-parameter-settings} list the main parameters used
for the three restoration tasks.  Here ``stride'' and ``exact''
refer to the two reverse-grid constructions defined above. For the loss ablation in Table~\ref{tab:loss-ablation}, only the four displayed loss terms are varied. The task-specific physical constraint $\mathcal L_{\mathrm{phys},t}$ is retained for all pansharpening variants, while it is identically zero for denoising and missing-band restoration, as defined in Appendix~\ref{app:physical-losses}.

\begin{table*}[t]
\centering
\small
\setlength{\tabcolsep}{4pt}
\renewcommand{\arraystretch}{1.05}
\caption{Main model and sampling parameters.
The rank tuple denotes
$(R_s,R_\lambda,R_{\mathrm{temp}})$;
$m$ is the interval between variational-inference updates.}
\label{tab:model-parameter-settings}
\begin{tabular}{llcrcrr}
\toprule
Task & Dataset & Grid & $K$
& $(R_s,R_\lambda,R_{\mathrm{temp}})$
& $\beta_{\mathrm{EMA}}$ & $m$ \\
\midrule
Denoising
& Chikusei & stride & 1000 & $(40,16,2)$ & 0.985 & 200 \\
& Pavia University & exact & 1000 & $(32,12,4)$ & 0.985 & 210 \\
& Houston 2018 & exact & 900 & $(32,12,4)$ & 0.988 & 90 \\
\midrule
Band missing
& Chikusei & stride & 1000 & $(32,8,2)$ & 0.985 & 200 \\
& Pavia University & exact & 980 & $(24,8,3)$ & 0.98 & 200 \\
& Houston 2018 & exact & 1000 & $(24,8,4)$ & 0.99 & 150 \\
\midrule
Pansharpening
& Chikusei & exact & 581 & $(40,12,4)$ & 0.96 & 20 \\
& Pavia University & exact & 969 & $(32,12,2)$ & 0.95 & 20 \\
& Houston 2018 & exact & 1000 & $(32,12,4)$ & 0.97 & 20 \\
\bottomrule
\end{tabular}
\renewcommand{\arraystretch}{1.0}
\end{table*}

\begin{table*}[t]
\centering
\small
\setlength{\tabcolsep}{3pt}
\renewcommand{\arraystretch}{1.05}
\caption{Main objective-function parameters.
The LR consistency weight is used only for pansharpening.}
\label{tab:loss-parameter-settings}
\begin{tabular}{llrrrrrr}
\toprule
Task & Dataset
& $\lambda_{\mathrm{spec}}$
& $\lambda_{\mathrm{rel},0}$
& $q_{\mathrm{rel}}$
& $\chi_{\mathrm b}$
& $\lambda_{\mathrm{traj}}$
& $\lambda_{\mathrm{LR}}$ \\
\midrule
Denoising
& Chikusei & 0.022 & 33.95 & 4 & 4 & 0 & -- \\
& Pavia University & 0.05 & 5.55 & 1.7 & 1 & 0.01 & -- \\
& Houston 2018 & 0.08 & 7.125 & 2 & 0 & 0.012 & -- \\
\midrule
Band missing
& Chikusei & 0.05 & 60.6 & 4 & 4 & 0.005 & -- \\
& Pavia University & 0.1075 & 89.925 & 2 & 1 & 0.003 & -- \\
& Houston 2018 & 0.1 & 10 & 2 & 0 & 0.01 & -- \\
\midrule
Pansharpening
& Chikusei & 0.05 & 90 & 4 & 4 & 0.01 & 3.0 \\
& Pavia University & 0.05 & 1.51125 & 2 & 1 & 0.01 & 2.32 \\
& Houston 2018 & 0.05 & 3.75 & 2 & 0 & 0.01 & 0.5 \\
\bottomrule
\end{tabular}
\renewcommand{\arraystretch}{1.0}
\end{table*}

All experiments use restoration seed 3407.
The mixture-prior concentration is set to
$\kappa_0=N_hN_wB$ for denoising and band-missing restoration
and to $\kappa_0=64$ for pansharpening.
Endpoint fitting uses one update per stage and two updates
during the final $20\%$ of reverse progress. For Houston 2018, $\pi_0=(0.995,0.005)$ for denoising
and $(0.96,0.04)$ for pansharpening.

\subsection{Implementation Sources of Competing Methods}
\label{app:competing-impl}

We evaluate the competing methods using their author-released
implementations. Code sources are provided in the footnotes below.
For supervised denoisers and pretrained diffusion priors,
we use publicly released weights without retraining or
fine-tuning them on the evaluation scenes.
Methods requiring scene-specific optimization are run separately
on each observed cube.

\paragraph{Supervised denoisers.}
SST~\citep{Li2023SST}\footnote{
\url{https://github.com/MyuLi/SST}} and
SERT~\citep{Li2023SERT}\footnote{
\url{https://github.com/MyuLi/SERT}}
use the author-released complex-noise checkpoints
(\texttt{model\_complex.pth}).
MP-HSIR~\citep{Wu2025MPHSIR}\footnote{
\url{https://github.com/ZhehuiWu/MP-HSIR}}
uses \texttt{Natural\_scene.ckpt} together with the
CLIP ViT-B/32 encoder required by its implementation.\footnote{
\url{https://github.com/openai/CLIP}}

\paragraph{Optimization-based and self-supervised methods.}
NGMeet~\citep{He2019NGMeet}\footnote{
\url{https://github.com/quanmingyao/NGMeet}},
HLRTF~\citep{Luo2022HLRTF}\footnote{
\url{https://github.com/YisiLuo/HLRTF}},
DDS2M~\citep{Miao2023DDS2M}\footnote{
\url{https://github.com/miaoyuchun/DDS2M}},
ATNN~\citep{Peng2025ATNN}\footnote{
\url{https://github.com/andrew-pengjj/adaptive_tensor_nuclear_norm}},
and GNRSR~\citep{Tan2025GNRSR}\footnote{
\url{https://github.com/wangzhi-swu/GNRSR}}
are run using their official solvers or scene-specific
optimization procedures, without external restoration checkpoints.
DDS2M uses the authors' implementation for denoising and
missing-band completion. For pansharpening, we use the
DDS2M-based spatial--spectral adaptation reported as the
baseline in Table~\ref{tab:ablation}, with variational
corruption inference disabled. This adaptation is evaluated
on the same saved noisy LR-HSI and PAN observations as Hipandas.

For missing-band restoration, DIP2D and DIP3D use the
Deep Hyperspectral Prior implementation~\citep{Sidorov2019DHP}
\footnote{\url{https://github.com/acecreamu/deep-hs-prior}}.
SHARE~\citep{Xie2026SHARE}\footnote{
\url{https://github.com/xuwayyy/SHARE}},
ScoreTR~\citep{Cheng2026ScoreTR}\footnote{
\url{https://github.com/CZY-Code/ScoreTR}},
3DeepRep~\citep{Li2026ThreeDeepRep}\footnote{\url{https://github.com/Kendradra/3DeepRep}},
and LMELTV~\citep{Hu2026LMELTV}\footnote{\url{https://github.com/wangzhi-swu/LMELTV}}
are likewise optimized on each observed cube. LMELTV is also evaluated for denoising.

\paragraph{Pretrained diffusion priors.}
HIR-Diff~\citep{Pang2024HIRDiff}\footnote{
\url{https://github.com/LiPang/HIRDiff}}
and PLRD~\citep{Rui2024PLRD}\footnote{
\url{https://github.com/earth-insights/PLRDiff}}
use the pretrained diffusion checkpoint
\texttt{I190000\_E97\_gen.pth} distributed through
DDPM-CD,\footnote{\url{https://github.com/wgcban/ddpm-cd}}
following the respective implementation instructions.
The pretrained diffusion weights remain fixed, while any
required scene-specific guidance modules follow the
corresponding method's optimization procedure.

\paragraph{Pansharpening methods and pipelines.}
RPNN~\citep{Guarino2024RPNN}\footnote{
\url{https://github.com/giu-guarino/R-PNN}}
uses the official implementation and author-released sensor
weights.
Hipandas~\citep{Xu2025Hipandas}\footnote{
\url{https://github.com/shuangxu96/Hipandas}}
uses its official zero-shot optimization procedure without
an external HSI checkpoint.
The two-stage baselines combine SERT or MP-HSIR with PLRD or
RPNN in the order indicated in Table~\ref{tab:pansharpening},
using the same component implementations and pretrained weights.
Hipandas and UCL~\citep{Xiao2026UCL}\footnote{
\url{https://github.com/Jin-liangXiao/UCL}} are evaluated as joint restoration methods.

\section{Additional Main Results}
\label{app:additional_results}

\subsection{Full Visual Comparisons}
\label{app:full-visual-comparisons}
\begin{figure}[t]
\centering
\small
\setlength{\parskip}{0pt}
\includegraphics[width=\textwidth]{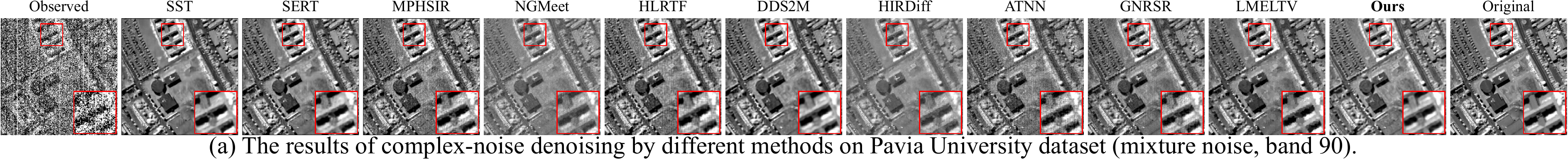}\par\vspace{1pt}
\includegraphics[width=\textwidth]{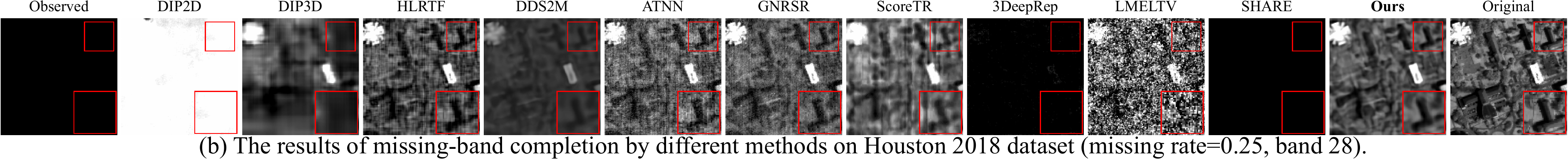}\par\vspace{1pt}
\includegraphics[width=\textwidth]{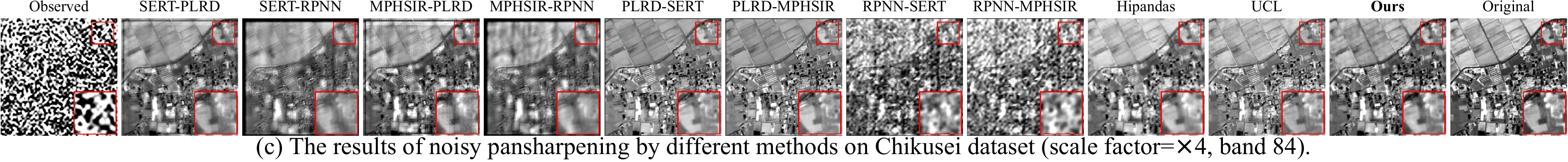}
\caption{Full visual comparisons for denoising, missing-band completion, and pansharpening.}
\label{fig:qualitative-results-full}
\end{figure}

\begin{figure}[t]
\centering
\small
\setlength{\parskip}{0pt}
\includegraphics[width=\textwidth]{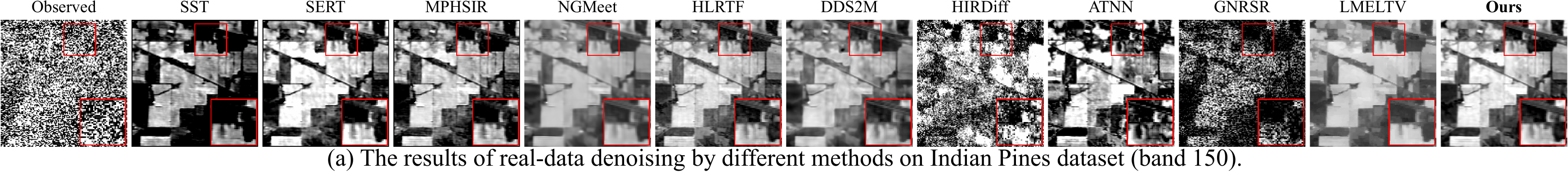}\par\vspace{1pt}
\includegraphics[width=\textwidth]{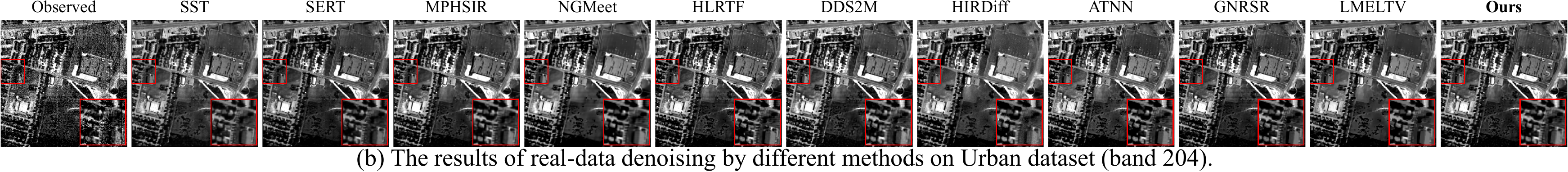}
\caption{Full visual comparisons on Indian Pines and Urban.}
\label{fig:noref-real-denoise-full}
\end{figure}

Figures~\ref{fig:qualitative-results-full}
and~\ref{fig:noref-real-denoise-full} present the full visual
comparisons on synthetic and real HSI data.

\FloatBarrier

\subsection{Spectral Profile Comparisons}

\begin{figure*}[!t]
    \centering
    \includegraphics[width=\textwidth]{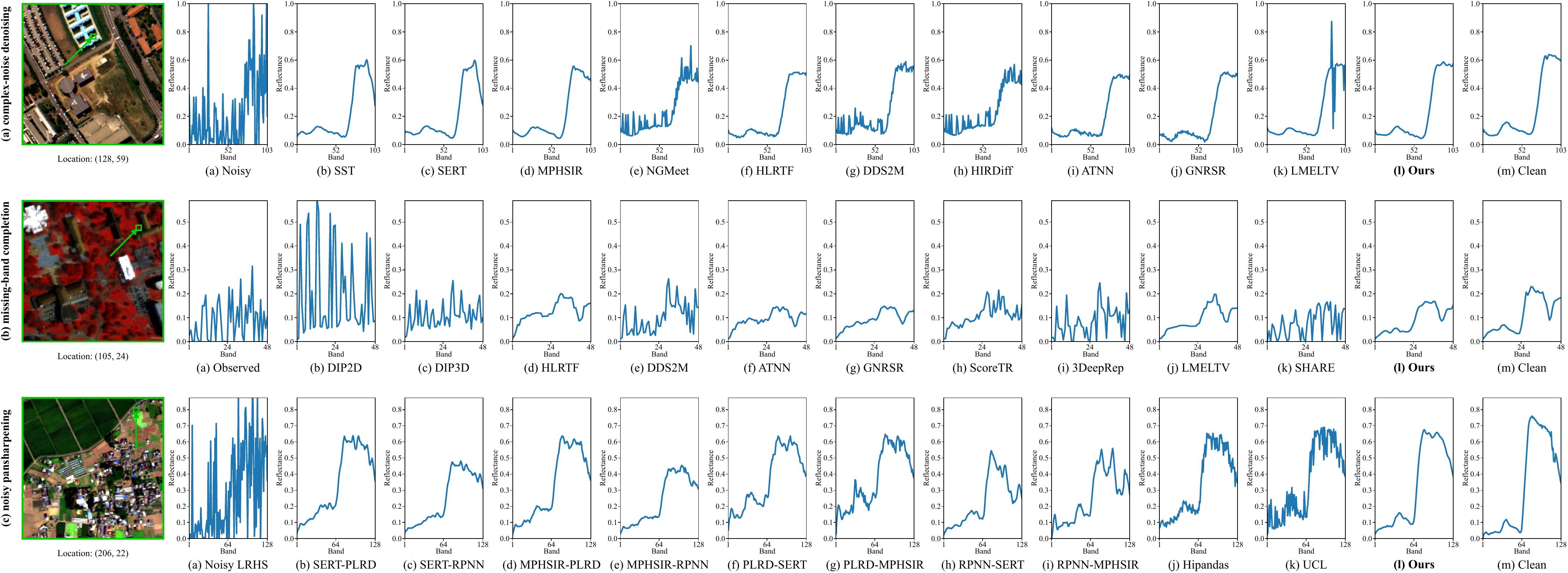}
    \caption{Spectral profile comparisons for denoising (top),
missing-band completion (middle), and pansharpening (bottom).}
    \label{fig:spectral-profile}
\end{figure*}
Figure~\ref{fig:spectral-profile} reports pixel-wise spectral profiles at the
locations used in the main visual comparisons. From top to bottom, the examples correspond to Pavia University
denoising, Houston 2018 missing-band completion, and Chikusei
pansharpening.
Each spectrum is extracted at the pixel marked as
\textit{Location} in the corresponding RGB image.
The restored spectrum of VITTA follows the clean signature more closely than
competing methods on all three tasks, which is consistent with the quantitative
gains in the main tables.
\subsection{Real No-Reference Restoration}
\label{app:real-denoising}

Table~\ref{tab:noref_real_denoise} complements the real-data visual comparisons in Figure~\ref{fig:noref-real-denoise}. VITTA achieves the lowest composite rank on both Indian Pines and Urban. The NIQE and spectral-roughness statistics provide complementary no-reference indicators for interpreting the spatial appearance and spectral regularity of the restored images. Rough.\ denotes spectral roughness.
The composite rank averages the NIQE and roughness ranks
within each dataset.
Lower values are preferred for all three measures.
The best and second-best values are shown in bold and
underlined, respectively.
For a restored HSI $\widehat X\in[0,1]^{H\times W\times B}$,
we define spectral roughness as
\begin{equation}
\operatorname{Rough}(\widehat X)
=\operatorname*{median}_{h,w,\,b=2,\ldots,B-1}
\frac{
\left|\widehat X_{h,w,b+1}-2\widehat X_{h,w,b}
+\widehat X_{h,w,b-1}\right|
}{
\max\{Q_{0.99}(\widehat X_{h,w,:})
-Q_{0.01}(\widehat X_{h,w,:}),10^{-6}\}
},
\end{equation}
where $Q_q$ denotes the $q$-quantile. The median is taken
across spatial pixels and internal spectral bands.

NIQE is evaluated on five bands at the 10\%, 30\%, 50\%,
70\%, and 90\% spectral positions, with zero-based indices
$\operatorname{rint}(q(B-1))$, where
$q\in\{0.1,0.3,0.5,0.7,0.9\}$.
Each restored band is linearly scaled using the corresponding
noisy observation's spatial 1st and 99th percentiles and
clipped to $[0,1]$. Its grayscale image is replicated into
three channels for evaluation with PyIQA NIQE.
The reported HSI-level NIQE is the median of the valid
selected-band scores. The same observation-derived scaling
is used for all methods.

\begin{table}[!htbp]
\centering
\small
\caption{No-reference restoration results on Indian Pines and Urban.}
\label{tab:noref_real_denoise}
\renewcommand{\arraystretch}{1.05}
\setlength{\tabcolsep}{4pt}
\begin{tabular}{lccc ccc}
\toprule
& \multicolumn{3}{c}{Indian Pines} & \multicolumn{3}{c}{Urban} \\
\cmidrule(lr){2-4} \cmidrule(lr){5-7}
Method & NIQE $\downarrow$ & Rough. $\downarrow$ & Rank $\downarrow$ & NIQE $\downarrow$ & Rough. $\downarrow$ & Rank $\downarrow$ \\
\midrule
SST & 9.4364 & 0.0193 & 6.0 & 5.7098 & 0.0189 & 8.5 \\
SERT & 9.9584 & 0.0251 & 8.0 & 5.8877 & 0.0190 & 9.5 \\
MP-HSIR & 8.4385 & \underline{0.0176} & \underline{3.5} & 5.2343 & 0.0186 & 6.0 \\
NGMeet & 9.3532 & 0.0265 & 8.5 & 6.7942 & 0.0089 & 7.0 \\
HLRTF & 8.1061 & 0.0221 & 4.75 & 5.5377 & 0.0092 & 5.0 \\
DDS2M & 8.6076 & 0.0277 & 8.5 & \underline{4.9792} & 0.0095 & \underline{4.0} \\
HIRDiff & 10.6082 & 0.0264 & 9.5 & 6.4521 & 0.0122 & 8.5 \\
ATNN & \underline{7.7500} & 0.0221 & 3.75 & 5.4668 & 0.0091 & \underline{4.0} \\
GNRSR & 7.8253 & 0.0252 & 5.5 & 5.5524 & 0.0104 & 6.5 \\
LMELTV & 12.1515 & \textbf{0.0165} & 6.0 & 6.4801 & \textbf{0.0051} & 5.5 \\
\midrule
Ours & \textbf{7.7490} & 0.0179 & \textbf{2.0} & \textbf{4.5037} & \underline{0.0056} & \textbf{1.5} \\
\bottomrule
\end{tabular}
\renewcommand{\arraystretch}{1.0}
\end{table}

\subsection{Computational Complexity and Runtime}
\label{app:efficiency}

\paragraph{Computational complexity.}
Let $H$ and $W$ denote the restored spatial dimensions,
$N=HW$ the number of spatial pixels, and $B$ the number of bands.
The spatial, spectral, and temporal Tucker ranks are
$R_s$, $R_\lambda$, and $R_{\mathrm{temp}}$, respectively.
Let $K$ denote the actual number of reverse stages,
$Q$ the total number of endpoint-optimization calls,
including provisional reference-fitting updates, and
$N_{\mathrm{VI}}$ the number of variational-inference calls.
The effective local variational-update budget is denoted by
$L_{\mathrm{vem}}$.

Let $F_{\mathrm{skip}}(H,W)$ be the cost of one skip-network
forward and backward pass.
Ignoring fixed architectural constants, the principal arithmetic
cost of an endpoint update is
\[
\begin{aligned}
\mathcal F_{\mathrm{upd}}
={}&R_sF_{\mathrm{skip}}(H,W)
   +NR_sR_\lambda+NR_\lambda B\\
 &+R_sR_\lambda B
   +R_{\mathrm{temp}}^2R_sR_\lambda+NB.
\end{aligned}
\]
The reconstruction is evaluated again after the optimizer step,
adding a forward pass without changing this asymptotic order.
The temporal dictionary and curvature Gram are precomputed
once in $\mathcal O(KR_{\mathrm{temp}}^2)$ time.
Consequently, curvature evaluation within an update depends
on the temporal rank rather than on reconstruction of the
complete $K$-stage core sequence.

For denoising and missing-band restoration, let $B_{\mathrm{obs}}$
denote the number of acquired bands, with $B_{\mathrm{obs}}=B$
for denoising.
The principal computational cost is
\[
\mathcal C_{\mathrm{direct}}
=
\mathcal O\!\left(
KR_{\mathrm{temp}}^2
+Q\mathcal F_{\mathrm{upd}}
+N_{\mathrm{VI}}L_{\mathrm{vem}}NB_{\mathrm{obs}}
+KNB
\right)
+\mathcal C_{\mathrm{stat}},
\]
where $\mathcal C_{\mathrm{stat}}$ collects robust initialization,
median/MAD, quantile, and diagnostic-statistic costs that are
not represented by the pointwise variational-update term.
The reconstruction and sampling still operate on all $B$ bands
in the missing-band task.

For pansharpening, let $M=H_{\mathrm{LR}}W_{\mathrm{LR}}$ be the
number of LR spatial pixels.
Let $\mathcal D_1$ denote the cost of applying the spatial
forward operator and its adjoint to one band, and let
$\mathcal D_B$ denote the corresponding cost for a $B$-band cube.
Let $E$ be the number of refreshes requiring per-band weighted
eigendecompositions.
In the general dense case, these decompositions cost
$\mathcal O(EBM^3)$, while the modal projections and lifts cost
$\mathcal O(KBM^2)$.
The initial spatial Gram construction and decomposition cost
$\mathcal O(M\mathcal D_1+M^3)$.
With $I_{\mathrm{pan}}$ response-initialization iterations
and $M_{\mathrm{fit}}$ sampled LR spatial points, the leading
cost is
\[
\begin{aligned}
\mathcal C_{\mathrm{pan}}
=\mathcal O\Bigl(
 &KR_{\mathrm{temp}}^2
 +M\mathcal D_1+M^3
 +I_{\mathrm{pan}}M_{\mathrm{fit}}B\\
 &+Q(\mathcal F_{\mathrm{upd}}+\mathcal D_B)
 +N_{\mathrm{VI}}L_{\mathrm{vem}}MB\\
 &+EBM^3
 +K(\mathcal D_B+BM^2)
 \Bigr)
 +\mathcal C_{\mathrm{stat}}.
\end{aligned}
\]
For Pavia University pansharpening, the spectral proximal
correction adds $\mathcal O(Q(B^3+NB^2))$.
Here latent inference is performed on the LR observation.
The per-band factor cache requires $\mathcal O(BM^2)$ storage,
which may reside in host memory.
Shared-factor or orthogonal-row cases can reduce the
weighted-channel construction cost.

A single feed-forward FLOP count does not characterize the
complete restoration workload across these methods.
We therefore report wall-clock measurements alongside the
configuration-dependent stage and optimization budgets.

\paragraph{Measurement protocol and scope.}
Measurements use NVIDIA RTX 4090 and NVIDIA A100 GPUs and an AMD EPYC 7763 CPU,
with Python 3.11, PyTorch 2.5.1+cu121, and four OpenMP/MKL
threads.
Each configuration uses one warmup followed by three independent
timed runs.
The reported time is the median of the three totals.
For multi-stage methods, stage times are summed within each run
before taking the median.
All timed runs are retained.
Ground-truth evaluation and result serialization are excluded.

For VITTA, timing starts with the input resident in host memory
and ends after restoration completes and CUDA execution is synchronized.
The measured interval includes model initialization,
observation setup, PAN-response initialization, spatial-Gram
and bridge construction where applicable, and the complete
reverse process.

For competing methods, the timing boundaries are method-specific.
Pretrained denoisers report patch-based inference after data
and checkpoint loading.
HIR-Diff reports its sampling loop.
DDS2M reports its reverse-diffusion segment, excluding model
initialization and observation setup.
HLRTF, DIP2D/3D, SHARE, and 3DeepRep report per-image optimization.
ATNN, GNRSR, NGMeet, and LMELTV are timed on the CPU.
For Houston18, LMELTV uses the linearly prefilled observation,
consistent with its restoration-quality evaluation.
ScoreTR reports fixed-epoch training after spectral prefilling;
separate reconstruction and evaluation are excluded.
Its epoch budgets are 16, 51, and 101 for Chikusei,
Pavia University, and Houston 2018, respectively.

For pansharpening, PLRD pipeline times include preprocessing
computed from the current observation.
This preprocessing is recomputed for each timed run rather
than reused from an existing cache.
UCL is evaluated on the GPU.
For the MP-HSIR-to-PLRD pipeline on Pavia University,
the configuration uses MP-HSIR with the fixed Pavia University
denoising settings, followed by PLRD with
$\eta_1=2$, $\eta_2=2$, rank three, and 500 accelerated
sampling steps.
Both the reported restoration-quality result and runtime
correspond to this fixed configuration.
The different timing boundaries should be considered when
comparing latencies; loop-only measurements do not represent
complete restoration time.

For VITTA, peak GPU memory and peak RSS are each the maximum
of the three timed runs' individual peaks, excluding warmup.
GPU memory denotes PyTorch-allocated memory during restoration,
before quality evaluation.
RSS denotes process resident-set size and includes host-memory
factor caches.
Memory is reported in GiB, where one GiB equals $2^{30}$ bytes.
Some configurations exhibit substantial variability:
VITTA Houston18 denoising takes 278.8--1003.0 seconds across
the three runs, and Houston18 pansharpening takes
430.9--1400.1 seconds.
The smallest recorded median in each comparison-table column
is shown in bold.

\begin{table*}[t]
\caption{VITTA full restoration time and peak memory.
Times are medians of three timed runs; GPU and RSS values
are maxima of the three per-run peaks.
$Q$ includes provisional reference-fitting updates.
Chikusei and PaviaU use $256\times256$ output grids;
Houston18 uses $128\times128$.}
\label{tab:vitta-runtime}
\centering
\small
\setlength{\tabcolsep}{3pt}
\begin{tabular}{llrrrrrr}
\toprule
Task & Dataset & Bands & $K$ & $Q$
& Time (s)
& \shortstack{GPU peak\\(GiB)}
& \shortstack{RSS peak\\(GiB)} \\
\midrule
Denoising & Chikusei & 128 & 1000 & 1203
& 1268.9 & 12.76 & 1.69 \\
Denoising & PaviaU & 103 & 1000 & 1203
& 1118.2 & 11.93 & 1.64 \\
Denoising & Houston18 & 48 & 900 & 1087
& 567.0 & 4.01 & 1.55 \\
\midrule
Band missing & Chikusei & 128 & 1000 & 1203
& 1071.2 & 12.18 & 1.69 \\
Band missing & PaviaU & 103 & 980 & 1179
& 851.3 & 11.35 & 1.64 \\
Band missing & Houston18 & 48 & 1000 & 1205
& 230.0 & 3.56 & 1.58 \\
\midrule
Pansharpening & Chikusei & 128 & 581 & 721
& 1427.0 & 12.46 & 9.77 \\
Pansharpening & PaviaU & 103 & 969 & 1201
& 1680.8 & 11.76 & 9.74 \\
Pansharpening & Houston18 & 48 & 1000 & 1239
& 470.1 & 4.15 & 1.66 \\
\bottomrule
\end{tabular}
\end{table*}

\begin{table*}[t]
\caption{Recorded median denoising times in seconds.
VITTA includes initialization and restoration; HIR-Diff and
DDS2M report sampling-loop times.
Other method-specific scopes are described in the text.}
\label{tab:runtime-denoise}
\centering
\small
\begin{tabular}{llrrr}
\toprule
Method & Type & Chikusei & PaviaU & Houston18 \\
\midrule
SST & Pretrained network & 29.4 & 19.4 & 5.4 \\
SERT & Pretrained network & 10.8 & 9.0 & 1.9 \\
MP-HSIR & Pretrained network & 32.3 & 24.2 & 11.2 \\
HLRTF & Per-image factorization & 16.0 & 10.1 & 5.8 \\
HIR-Diff & Pretrained diffusion prior
& \textbf{8.9} & \textbf{7.0} & \textbf{1.6} \\
DDS2M & Self-supervised diffusion & 276.9 & 606.6 & 107.9 \\
ATNN & Tensor nuclear norm & 199.8 & 285.2 & 22.1 \\
GNRSR & Low-rank and sparse & 774.4 & 669.8 & 35.4 \\
NGMeet & Nonlocal and low-rank & 411.9 & 411.6 & 188.5 \\
LMELTV & Per-image optimization & 379.9 & 210.5 & 48.3 \\
\midrule
\textbf{VITTA (Ours)} & Self-supervised diffusion
& 1268.9 & 1118.2 & 567.0 \\
\bottomrule
\end{tabular}
\end{table*}

\begin{table*}[t]
\caption{Recorded median missing-band restoration times in seconds.
ScoreTR uses fixed epoch budgets of 16, 51, and 101 for
Chikusei, PaviaU, and Houston18.
VITTA reports full restoration time; method-specific timing
scopes are described in the text.}
\label{tab:runtime-bandmiss}
\centering
\small
\begin{tabular}{llrrr}
\toprule
Method & Type & Chikusei & PaviaU & Houston18 \\
\midrule
3DeepRep & Per-image deep low-rank
& \textbf{5.1} & \textbf{3.0} & \textbf{1.2} \\
DIP2D & Per-image DIP & 11.0 & 10.8 & 6.6 \\
HLRTF & Per-image factorization & 12.2 & 13.7 & 5.9 \\
GNRSR & Low-rank and sparse & 930.5 & 630.3 & 22.3 \\
DDS2M & Self-supervised diffusion & 278.9 & 191.4 & 115.4 \\
DIP3D & Per-image 3D DIP & 430.8 & 451.7 & 50.1 \\
SHARE & Equivariant self-supervision & 418.1 & 435.4 & 94.2 \\
ATNN & Tensor nuclear norm & 102.1 & 85.1 & 17.6 \\
LMELTV & Per-image optimization & 292.8 & 225.5 & 57.0 \\
ScoreTR & Per-image score training
& 4005.5 & 7875.1 & 1731.5 \\
\midrule
\textbf{VITTA (Ours)} & Self-supervised diffusion
& 1071.2 & 851.3 & 230.0 \\
\bottomrule
\end{tabular}
\end{table*}

\begin{table*}[t]
\caption{Recorded median noisy-pansharpening times in seconds.
PLRD pipeline times include per-image preprocessing,
recomputed for each timed run.
RPNN pipelines include per-band fine-tuning, and Hipandas
includes per-image pretraining and training.
UCL is evaluated on the GPU.
VITTA includes all initialization and restoration stages.}
\label{tab:runtime-pansharp}
\centering
\small
\begin{tabular}{llrrr}
\toprule
Method & Processing order & Chikusei & PaviaU & Houston18 \\
\midrule
SERT $\rightarrow$ RPNN & Denoise then pansharpen
& 99.1 & \textbf{79.0} & 84.6 \\
MP-HSIR $\rightarrow$ RPNN & Denoise then pansharpen
& 121.4 & 94.1 & 69.0 \\
SERT $\rightarrow$ PLRD & Denoise then pansharpen
& 104.1 & 109.4 & 42.8 \\
MP-HSIR $\rightarrow$ PLRD & Denoise then pansharpen
& 214.9 & 93.4 & 65.1 \\
\midrule
PLRD $\rightarrow$ SERT & Pansharpen then denoise
& 82.6 & 151.2 & 50.3 \\
PLRD $\rightarrow$ MP-HSIR & Pansharpen then denoise
& 192.6 & 125.6 & 75.7 \\
RPNN $\rightarrow$ SERT & Pansharpen then denoise
& 111.7 & 82.5 & 52.4 \\
RPNN $\rightarrow$ MP-HSIR & Pansharpen then denoise
& 143.8 & 97.8 & 20.8 \\
\midrule
Hipandas & Joint per-image optimization
& 73.7 & 110.5 & 41.2 \\
UCL & Joint restoration
& \textbf{71.6} & 80.6 & \textbf{15.6} \\
\midrule
\textbf{VITTA (Ours)} & Single-trajectory optimization
& 1427.0 & 1680.8 & 470.1 \\
\bottomrule
\end{tabular}
\end{table*}

\begin{figure*}[!htbp]
\centering
\includegraphics[width=\textwidth]
{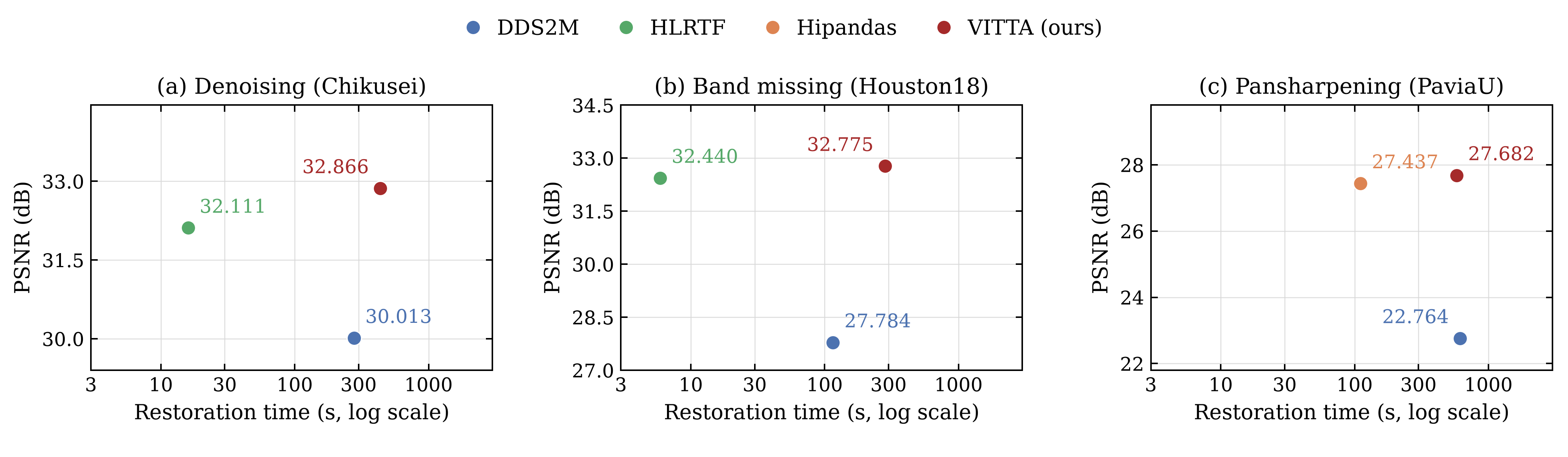}
\caption{PSNR--runtime comparison on three restoration tasks.}
\label{fig:psnr-runtime-summary}
\end{figure*}

\paragraph{Restoration quality and computational budget.}
VITTA incurs additional runtime from iterative scene-specific
optimization, while delivering substantial gains in restoration
quality. For example, it exceeds GNRSR by 1.24 dB on Chikusei
denoising (33.690 versus 32.446 dB; Table~\ref{tab:denoising}).
To assess whether this advantage can be retained with less
computation, we reduce VITTA's computational budget to obtain
runtimes comparable to DDS2M.
As shown in Figure~\ref{fig:psnr-runtime-summary}, VITTA
retains the highest PSNR among the compared methods on all
three representative tasks under this reduced-budget setting,
demonstrating a favorable restoration-quality--runtime tradeoff.

\begin{figure*}[!htbp]
\centering
\includegraphics[width=\textwidth]
{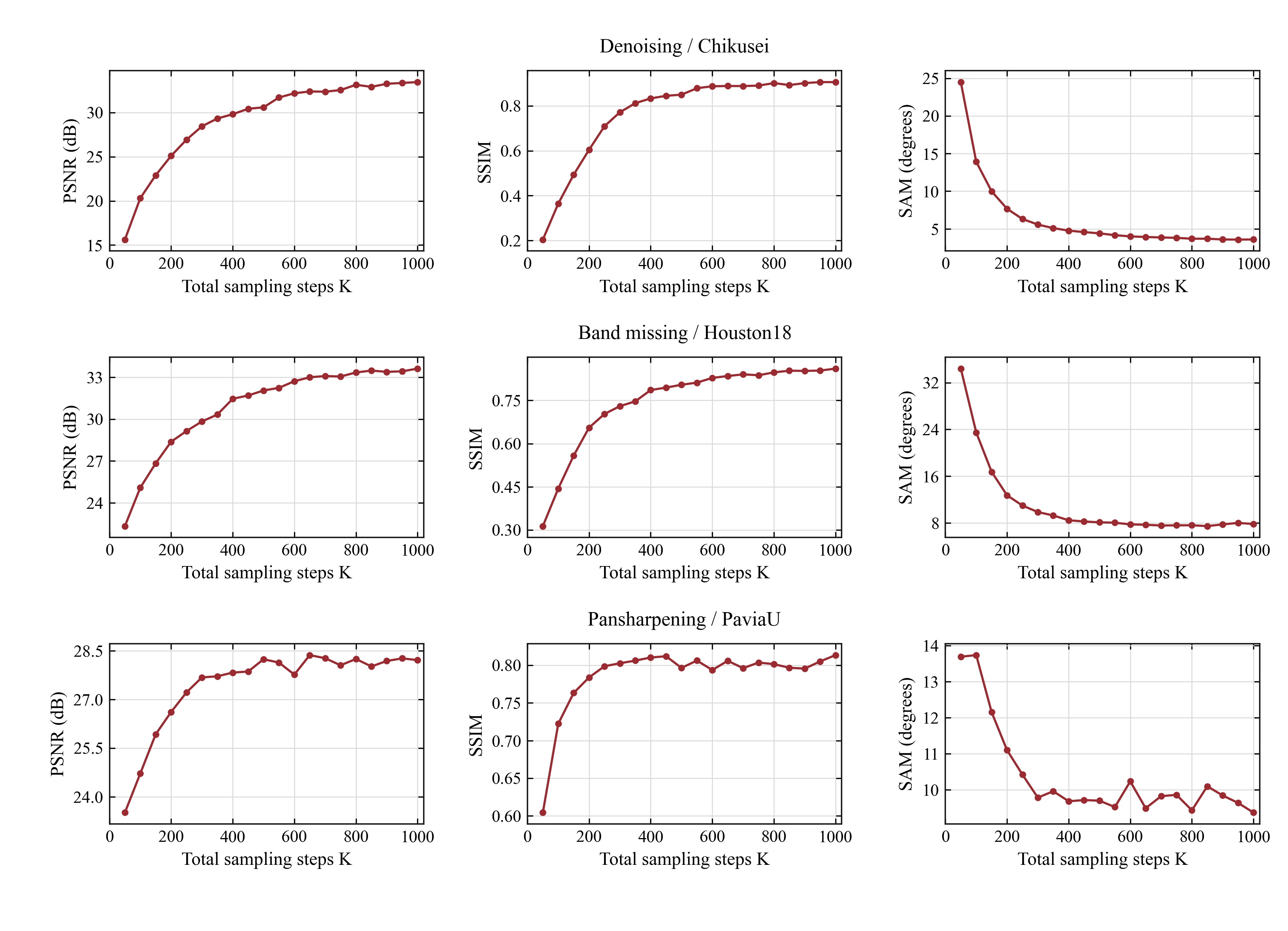}
\caption{Restoration quality versus the total number of
reverse steps. Rows correspond to Chikusei
denoising, Houston 2018 missing-band completion, and
Pavia University pansharpening.}
\label{fig:reverse-step-quality}
\end{figure*}

Figure~\ref{fig:reverse-step-quality} further examines the
effect of the reverse-step budget on PSNR, SSIM, and SAM for
Chikusei denoising, Houston 2018 missing-band completion,
and Pavia University pansharpening.
We vary $K$ from 50 to 1000 in increments of 50, with each
point obtained from an independent complete restoration
using seed 3407. These curves characterize the quality gains
available at different sampling budgets.

\paragraph{Discussion and Limitations.}
The current implementation introduces additional runtime due to iterative endpoint optimization and periodic corruption-statistics updates. This computation supports scene-specific adaptation and reliability-aware restoration across different degradations, while the present design mainly prioritizes restoration quality and modeling flexibility. We leave the development of a more computationally efficient and lightweight implementation to future work.
\FloatBarrier

\subsection{Robustness Across Corruption Protocols and Noise Conditions}
\label{app:protocol-robustness}

To further assess the robustness and generalization of VITTA,
we conducted additional experiments under three corruption-generation
protocols: our original mixed-noise synthesis described in
Appendix~\ref{app:protocol}, and the alternative noise settings
adopted in HLRTF and GNRSR, which include higher-SNR Gaussian noise
and different stripe and impulse corruption configurations.

We evaluated all three restoration tasks on Chikusei,
Pavia University, and Houston 2018. For each dataset,
we selected three fixed spatial crops, specified by their
zero-based top-left coordinates $(r,c)$.
For Chikusei ($2335\times2517$), three $256\times256$ crops
were extracted at $(256,256)$, $(256,2005)$, and $(1823,256)$.
For Pavia University ($610\times340$), three $256\times256$
crops were extracted at $(0,0)$, $(177,84)$, and $(354,0)$.
For Houston 2018 ($954\times210$), three $128\times128$
crops were extracted at $(0,41)$, $(275,41)$, and $(826,41)$.
We selected the three crop regions to minimize spatial overlap
wherever possible.

Each crop was evaluated using three random seeds.
All competing methods were evaluated using identical degraded
observations within each configuration.
We report the mean and standard deviation of PSNR, SSIM,
and SAM aggregated across the three datasets and available
crop--seed evaluations.
Tables~\ref{tab:protocol-denoising}--\ref{tab:protocol-pansharpening}
summarize the results for the three restoration tasks.

\begin{table}[ht]
\centering
\small
\caption{Average denoising performance across three datasets
under different corruption protocols (mean $\pm$ standard deviation).}
\label{tab:protocol-denoising}
\setlength{\tabcolsep}{6pt}
\renewcommand{\arraystretch}{1.05}
\begin{tabular}{llccc}
\toprule
Noise protocol & Method
& PSNR (dB) $\uparrow$
& SSIM $\uparrow$
& SAM (rad) $\downarrow$ \\
\midrule
\multirow{4}{*}{Ours}
& HLRTF & $31.765\pm1.199$ & $0.8339\pm0.0216$ & $0.1056\pm0.0302$ \\
& GNRSR & $31.990\pm1.092$ & $0.8514\pm0.0172$ & $0.1065\pm0.0291$ \\
& LMELTV & $30.909\pm1.507$ & $0.8181\pm0.0288$ & $0.2501\pm0.0789$ \\
& \textbf{VITTA} & $\textbf{32.524}\pm\textbf{1.458}$ & $\textbf{0.8856}\pm\textbf{0.0129}$ & $\textbf{0.0907}\pm\textbf{0.0238}$ \\
\midrule
\multirow{4}{*}{HLRTF}
& HLRTF & $30.121\pm1.506$ & $0.7817\pm0.0383$ & $0.1205\pm0.0323$ \\
& GNRSR & $29.980\pm2.387$ & $0.7894\pm0.0682$ & $0.1491\pm0.0503$ \\
& LMELTV & $29.244\pm1.899$ & $0.7506\pm0.0535$ & $0.2217\pm0.0557$ \\
& \textbf{VITTA} & $\textbf{30.473}\pm\textbf{2.187}$ & $\textbf{0.8438}\pm\textbf{0.0480}$ & $\textbf{0.1124}\pm\textbf{0.0361}$ \\
\midrule
\multirow{4}{*}{GNRSR}
& HLRTF & $28.164\pm1.363$ & $0.7236\pm0.0437$ & $0.1391\pm0.0343$ \\
& GNRSR & $29.470\pm1.976$ & $0.7460\pm0.0611$ & $0.1578\pm0.0491$ \\
& LMELTV & $29.289\pm1.966$ & $0.7143\pm0.0523$ & $0.2931\pm0.0568$ \\
& \textbf{VITTA} & $\textbf{31.856}\pm\textbf{2.161}$ & $\textbf{0.8243}\pm\textbf{0.0392}$ & $\textbf{0.1185}\pm\textbf{0.0312}$ \\
\bottomrule
\end{tabular}
\end{table}

\begin{table}[ht]
\centering
\small
\caption{Average missing-band completion performance across
three datasets under different corruption protocols
(mean $\pm$ standard deviation).}
\label{tab:protocol-completion}
\setlength{\tabcolsep}{6pt}
\renewcommand{\arraystretch}{1.05}
\begin{tabular}{llccc}
\toprule
Noise protocol & Method
& PSNR (dB) $\uparrow$
& SSIM $\uparrow$
& SAM (rad) $\downarrow$ \\
\midrule
\multirow{4}{*}{Ours}
& HLRTF & $30.839\pm1.082$ & $0.8078\pm0.0261$ & $0.1168\pm0.0370$ \\
& GNRSR & $30.680\pm1.081$ & $0.8053\pm0.0243$ & $0.1228\pm0.0356$ \\
& LMELTV & $29.507\pm1.519$ & $0.7678\pm0.0324$ & $0.2548\pm0.1012$ \\
& \textbf{VITTA} & $\textbf{32.219}\pm\textbf{1.427}$ & $\textbf{0.8727}\pm\textbf{0.0147}$ & $\textbf{0.0949}\pm\textbf{0.0281}$ \\
\midrule
\multirow{4}{*}{HLRTF}
& HLRTF & $29.949\pm1.694$ & $0.7712\pm0.0520$ & $0.1325\pm0.0382$ \\
& GNRSR & $29.188\pm1.977$ & $0.7647\pm0.0572$ & $0.1583\pm0.0454$ \\
& LMELTV & $28.787\pm2.281$ & $0.7279\pm0.0699$ & $0.2474\pm0.0723$ \\
& \textbf{VITTA} & $\textbf{30.019}\pm\textbf{2.028}$ & $\textbf{0.8231}\pm\textbf{0.0475}$ & $\textbf{0.1284}\pm\textbf{0.0428}$ \\
\midrule
\multirow{4}{*}{GNRSR}
& HLRTF & $27.976\pm1.476$ & $0.7076\pm0.0513$ & $0.1518\pm0.0396$ \\
& GNRSR & $28.551\pm1.889$ & $0.7112\pm0.0617$ & $0.1722\pm0.0464$ \\
& LMELTV & $28.280\pm2.262$ & $0.6702\pm0.0806$ & $0.3331\pm0.0701$ \\
& \textbf{VITTA} & $\textbf{31.012}\pm\textbf{2.123}$ & $\textbf{0.8041}\pm\textbf{0.0407}$ & $\textbf{0.1331}\pm\textbf{0.0335}$ \\
\bottomrule
\end{tabular}
\end{table}

\begin{table}[ht]
\centering
\small
\caption{Average noisy pansharpening performance across
three datasets under different corruption protocols
(mean $\pm$ standard deviation).}
\label{tab:protocol-pansharpening}
\setlength{\tabcolsep}{6pt}
\renewcommand{\arraystretch}{1.05}
\begin{tabular}{llccc}
\toprule
Noise protocol & Method
& PSNR (dB) $\uparrow$
& SSIM $\uparrow$
& SAM (rad) $\downarrow$ \\
\midrule
\multirow{4}{*}{Ours}
& SERT$\rightarrow$PLRD & $27.794\pm1.838$ & $0.7703\pm0.0568$ & $0.1941\pm0.0353$ \\
& MP-HSIR$\rightarrow$PLRD & $26.714\pm1.844$ & $0.7231\pm0.0670$ & $0.2090\pm0.0436$ \\
& Hipandas & $27.554\pm1.084$ & $0.7794\pm0.0265$ & $0.2373\pm0.0698$ \\
& \textbf{VITTA} & $\textbf{28.761}\pm\textbf{1.543}$ & $\textbf{0.8097}\pm\textbf{0.0289}$ & $\textbf{0.1831}\pm\textbf{0.0531}$ \\
\midrule
\multirow{4}{*}{HLRTF}
& SERT$\rightarrow$PLRD & $26.468\pm1.686$ & $0.7254\pm0.0349$ & $0.3089\pm0.0894$ \\
& MP-HSIR$\rightarrow$PLRD & $24.873\pm1.966$ & $0.6565\pm0.0533$ & $0.3656\pm0.1146$ \\
& Hipandas & $24.659\pm1.078$ & $0.6441\pm0.0816$ & $0.3732\pm0.1136$ \\
& \textbf{VITTA} & $\textbf{27.465}\pm\textbf{2.087}$ & $\textbf{0.7738}\pm\textbf{0.0422}$ & $\textbf{0.2409}\pm\textbf{0.0829}$ \\
\midrule
\multirow{4}{*}{GNRSR}
& SERT$\rightarrow$PLRD & $29.037\pm2.204$ & $0.7981\pm0.0415$ & $0.2274\pm0.0545$ \\
& MP-HSIR$\rightarrow$PLRD & $29.019\pm2.159$ & $0.7838\pm0.0307$ & $0.2218\pm0.0662$ \\
& Hipandas & $27.821\pm1.572$ & $0.7597\pm0.0379$ & $0.2495\pm0.0695$ \\
& \textbf{VITTA} & $\textbf{29.070}\pm\textbf{1.893}$ & $\textbf{0.7992}\pm\textbf{0.0317}$ & $\textbf{0.2007}\pm\textbf{0.0483}$ \\
\bottomrule
\end{tabular}
\end{table}

\FloatBarrier

To further investigate the sensitivity of VITTA to noise intensity
and corruption composition, we considered four additional noise settings.
For weaker and stronger mixed noise, we scaled the complete corruption
residual according to
\begin{equation}
    y_{\alpha}
    = x + \alpha(y_{\mathrm{original}}-x),
\end{equation}
where $x$ denotes the clean HSI in the observation domain
(downsampled for pansharpening),
$y_{\mathrm{original}}$ is the observation generated under
our original mixed-corruption protocol, and $\alpha$ controls
the overall corruption intensity. We considered $\alpha=0.5$
and $\alpha=1.5$ to simulate weaker and stronger mixed noise,
respectively.

We also evaluated Gaussian-only noise with independent Gaussian
perturbations of standard deviation $\sigma=0.1$,
without additional structured or impulsive corruptions.
Furthermore, we considered high-density salt-and-pepper noise
with corruption ratios of $50\%$--$70\%$.

These experiments cover both noise-intensity variations and
corruption distributions beyond the original setting.
VITTA's model capacity and regularization parameters were
selected using the no-reference metrics NIQE and Spectral Roughness,
without accessing the ground truth. For comparison, we report the results of the strongest baseline
method for each task, namely HLRTF for denoising and completion,
and Hipandas for pansharpening.
The quantitative comparisons are reported in
Table~\ref{tab:noise-intensity-robustness}.

\begin{table}[ht]
\centering
\small
\caption{Robustness under four additional noise settings
across three tasks.
Each entry reports PSNR (dB) $\uparrow$ /
SSIM $\uparrow$ / SAM (rad) $\downarrow$.
The best result for each metric is highlighted in bold.}
\label{tab:noise-intensity-robustness}
\setlength{\tabcolsep}{3pt}
\renewcommand{\arraystretch}{1.08}
\begin{tabular}{lcc}
\toprule
Noise setting
& Best baseline (P/S/A)
& VITTA (P/S/A) \\
\midrule

\multicolumn{3}{l}{\textit{Denoising / Chikusei}} \\

Mixed, $\alpha=0.5$
& 36.215/0.9257/0.0479
& \textbf{36.352/0.9510/0.0454} \\

Mixed, $\alpha=1.5$
& 29.855/0.7947/0.0957
& \textbf{31.870/0.8660/0.0750} \\

Gaussian, $\sigma=0.1$
& 36.546/0.9355/0.0468
& \textbf{37.215/0.9564/0.0416} \\

Impulse, $50\%$--$70\%$
& 31.066/0.8105/\textbf{0.0771}
& \textbf{31.876/0.8758}/0.0931 \\

\midrule
\multicolumn{3}{l}{\textit{Completion / Houston18}} \\

Mixed, $\alpha=0.5$
& 35.578/0.9010/0.1166
& \textbf{35.973/0.9126/0.1000} \\

Mixed, $\alpha=1.5$
& 29.344/0.6701/0.2590
& \textbf{31.788/0.8041/0.1679} \\

Gaussian, $\sigma=0.1$
& 34.447/0.8746/0.1222
& \textbf{35.690/0.9075/0.0998} \\

Impulse, $50\%$--$70\%$
& 31.423/0.7678/0.1952
& \textbf{32.509/0.8318/0.1665} \\

\midrule
\multicolumn{3}{l}{\textit{Pansharpening / PaviaU}} \\

Mixed, $\alpha=0.5$
& 28.993/0.8350/0.1666
& \textbf{29.660/0.8381/0.1342} \\

Mixed, $\alpha=1.5$
& 25.955/0.7624/0.2753
& \textbf{26.374/0.7725/0.2136} \\

Gaussian, $\sigma=0.1$
& 29.625/0.8393/0.1481
& \textbf{29.682/0.8403/0.1428} \\

Impulse, $50\%$--$70\%$
& 26.575/\textbf{0.7781}/0.2500
& \textbf{27.506}/0.7355/\textbf{0.2012} \\

\bottomrule
\end{tabular}
\end{table}

\FloatBarrier
\end{document}